\pdfoutput=1
\documentclass[10pt,twocolumn,letterpaper]{article}

\usepackage[pagenumbers]{cvpr}

\usepackage{booktabs}
\usepackage{multirow}
\usepackage{siunitx}

\usepackage{amssymb}

\newcommand{\newplainthm}[2]{%
  \newcounter{#1}%
  \newenvironment{#1}[1][]{%
    \par\medskip\refstepcounter{#1}\noindent
    \textbf{#2~\csname the#1\endcsname}\if\relax\detokenize{##1}\relax\else~(##1)\fi\textbf{.}\ %
  }{\par\medskip}}
\newplainthm{definition}{Definition}
\usepackage{environ}
\makeatletter
\newbox\sd@outbox
\newdimen\sd@rule \sd@rule=1.5pt   %
\newdimen\sd@padx \sd@padx=5pt     %
\newdimen\sd@pady \sd@pady=1.5pt   %
\long\def\sd@emit#1#2#3{%
  \setbox\sd@outbox\vbox{\fboxsep=0pt\noindent
    \colorbox{#1}{\hbox{{\color{#2}\vrule width\sd@rule}\kern\sd@padx
      \vbox{\kern\sd@pady
        \hbox{\parbox{\dimexpr\linewidth-\sd@rule-2\sd@padx\relax}{#3}}%
        \kern\sd@pady}\kern\sd@padx}}}%
  \penalty0\nointerlineskip\box\sd@outbox}
\long\def\sd@loop#1\item#2\sd@end{%
  \sd@do{#1}%
  \def\sd@rest{#2}\ifx\sd@rest\@empty\else\sd@loop#2\sd@end\fi}
\long\def\sd@first#1\item#2\sd@end{\sd@loop#2\sd@end}
\newcommand{\newitembox}[3]{%
  \long\expandafter\def\csname sd@emit@#1\endcsname##1{\sd@emit{#2}{#3}{##1}}%
  \NewEnviron{#1}{\par\addvspace{6pt plus 4pt}%
    \expandafter\let\expandafter\sd@do\csname sd@emit@#1\endcsname
    \expandafter\sd@first\BODY\item\sd@end
    \addvspace{6pt plus 4pt}}}
\makeatother
\newitembox{rqbox}{cvprblue!6}{cvprblue!70}
\newitembox{obsbox}{orange!6}{orange!80!black}
\newitembox{insbox}{green!5}{green!50!black}

\definecolor{cvprblue}{rgb}{0.21,0.49,0.74}
\usepackage[pagebackref,breaklinks,colorlinks,allcolors=cvprblue]{hyperref}

\def\confName{CVPR}
\def\confYear{2027}

\title{How Much Speedup Is Left for Speculative Decoding on MoE Models?}

\author{
Hongyu Li$^{1}$\quad Kuan Liu$^{1}$\quad Hong Huang$^{1}$\quad Huimin Lu$^{1}$ \\ Yuan Chen$^{1}$\quad Xiaoyu Shen$^{2\dagger}$\\[0.5em]
$^{1}$City University of Hong Kong\qquad $^{2}$Eastern Institute of Technology, Ningbo
}

\AtBeginDocument{\addtocontents{toc}{\protect\setcounter{tocdepth}{-1}}}

\renewcommand{\maketitlesupplementary}{%
  \addtocontents{toc}{\protect\setcounter{tocdepth}{2}}%
  \setcounter{table}{0}\setcounter{figure}{0}%
  \renewcommand{\thetable}{S\arabic{table}}%
  \renewcommand{\thefigure}{S\arabic{figure}}%
  \renewcommand{\theHtable}{S\arabic{table}}%
  \renewcommand{\theHfigure}{S\arabic{figure}}%
  \twocolumn[{\centering\Large\textbf{Appendix}\par\vspace{1.0em}}]%
}

\begin{document}

\twocolumn[{%
  \renewcommand\twocolumn[1][]{#1}%
  \maketitle
  \centering
  \includegraphics[width=0.88\linewidth]{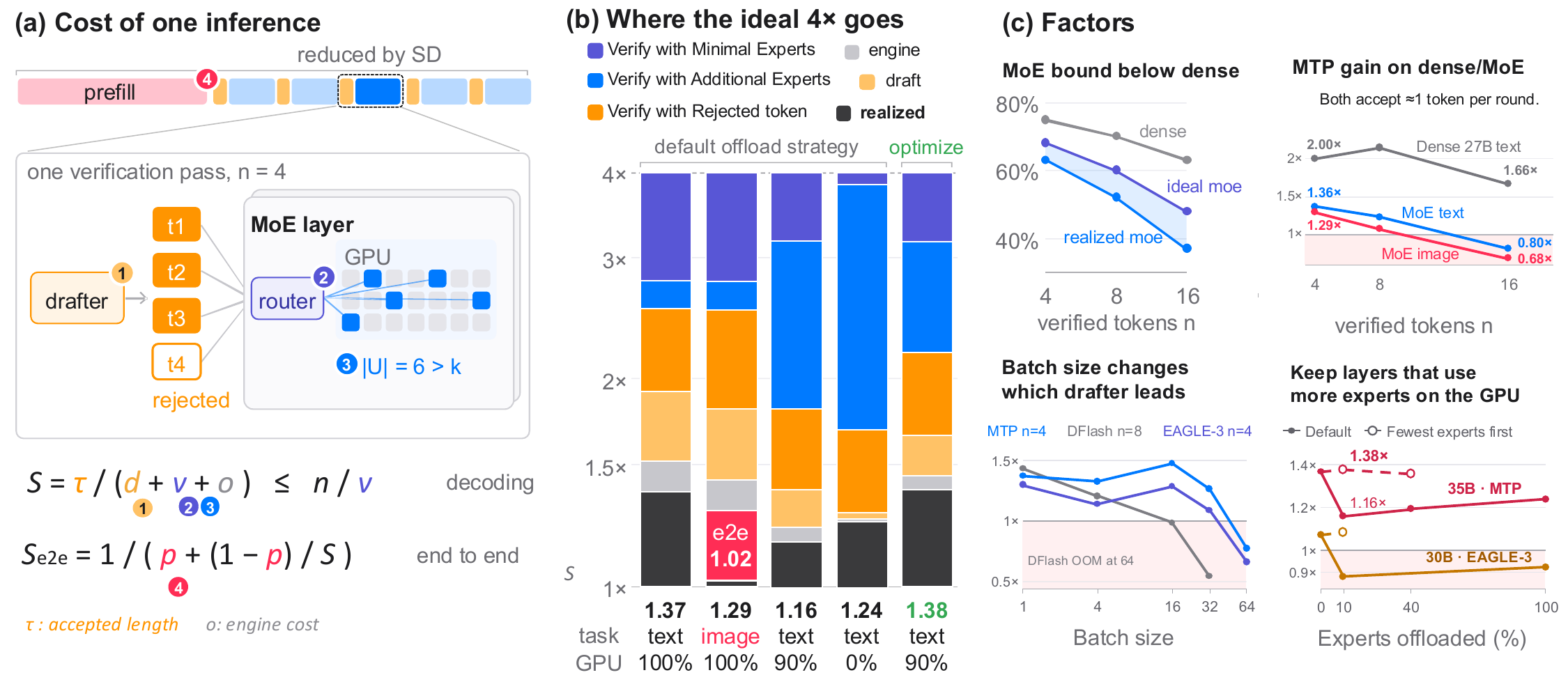}
  \captionof{figure}{\textbf{Speculative decoding on MoE.}
  \textbf{(a)} End-to-end inference time consists of prefill and decoding. Each speculative decoding round contains drafting, verification, and engine overhead.
  \textbf{(b)} With $n=4$ tokens verified per round, each bar shows the gap from the $4\times$ limit to realized speedup $S$. Table~\ref{tab:realized-factors} quantifies the four factors that reduce ideal speedup under perfect expert reuse ($C_k$) to $S$.
  \textbf{(c)} We compare multiple factors that influences the speedup. \textit{(top left)} Even with perfect expert reuse, the MoE reaches only 60\% of the limit, compared with 70--78\% for the dense. \textit{(top right)} Verifying eight tokens instead of four yields about one more accepted token on both targets, yet speedup falls on the MoE and rises on the 27B dense. \textit{(bottom left)} With all experts on the GPU, the fastest drafter changes with batch size. \textit{bottom right} Under partial offloading, both MoE targets benefit from keeping the layers that activate the most distinct experts on the GPU.}
  \label{fig:teaser}
  \vspace{1.2em}}
]

{\let\thefootnote\relax\footnotetext{$^{\dagger}$Corresponding author}}

\begin{abstract}
Speculative decoding (SD) accelerates generation as verifying multiple drafted tokens in parallel reuses the weights one decoding step already loads.
In a Mixture-of-Experts (MoE) target, the sparsity that makes decoding cheap also limits this reuse: verification loads the union of the experts its tokens select, so a longer draft costs more and can erase the gain.
It remains unclear, in any given setting, whether a gain is easier to obtain by predicting more tokens or by making verification cheaper: reported speedups span large gains and outright slowdowns, and the target, the drafter and the deployment differ in almost every study.
Therefore, we compare an ideal speedup with drafting free and every token accepted, against the realized speedup of real drafters across six MoE and four dense targets.
In the ideal setting, our MoE reaches $50\%$ of the linear speedup limit when each token selects its own experts and $60\%$ when all tokens use the same experts, compared with $70-78\%$ for the two dense targets.
With real drafters, verifying twice as many tokens yields about one extra output token per round on both targets, yet realized speedup falls by $10\%$ on the MoE and rises by $7\%$ on the 27B dense.
Adaptively shortening DFlash drafts on the MoE reduces throughput by $5\%$ when all experts are on the GPU but improves it by $45\%$ when all experts are offloaded.
Based on our finding, we recommend tuning the drafter and block length at the batch size when all experts fit on the GPU and, under partial offloading, allocating GPU memory first to the layers that activate the most distinct experts.
Our code is at \href{https://github.com/lihy715/how-much-speedup-sd-moe}{GitHub}.

\end{abstract}
\section{Introduction}
\label{sec:intro}

Speculative decoding (SD) has become a standard way to accelerate generation with large language models~\cite{leviathan2023fast,chen2023accelerating,li2024eagle}.
At small batch sizes, decoding on a dense model is often memory-bound as each step reads the same weights to generate a single token~\cite{pope2023efficiently,rajbhandari2022deepspeed}.
When several tokens are available at once, as in prefill, the model can reuse weights across positions and process the tokens in parallel.
SD exploits this reuse by having a lightweight drafter propose a block of tokens that the target model can often verify in little more time than it takes to decode one token.

In a mixture-of-experts (MoE) model, however, the sparsity that makes decoding cheap also limits what verification can save.
Each token activates only a few experts~\cite{kaplan2020scaling,shazeer2017outrageously,fedus2022switch,jiang2024mixtral}, but verifying a block requires the weights of every expert selected across its tokens (Fig.~\ref{fig:teaser}).
Even a draft token that the target ultimately rejects can require an additional expert.
A longer draft can therefore make generation slower even when the target accepts more tokens per round~\cite{saxena2025utility}.

Recent methods address this problem by adapting the draft length~\cite{saxena2025utility,wang2026hybridspec} or limiting the experts accessed during verification~\cite{xie2026less,cao2026specfit,huang2026s2,mcdanel2026moe,liang2026acceptmoe}.
Yet studies of SD on MoE models~\cite{lan2026speculative,amankulov2026limits} report consistent gains in some settings~\cite{liu2026speculative} and slowdowns in others~\cite{saxena2025utility}.
Even with all experts on GPUs, the batch size at which speedup peaks varies across studies~\cite{huang2026moesd,ranjan2026speculative,xie2026less}.
When models, drafters, and deployments change together, these results offer little guidance on whether to invest in predicting more tokens or in making verification cheaper.

We separate these effects in a study spanning six MoE and four dense models.
To isolate the benefit of parallel verification, we first assume that drafting is free, every token is accepted, and verification is the only cost.
The time to decode a block sequentially divided by the time to verify it in one pass gives the \emph{ideal speedup}.
We then measure the \emph{realized speedup} by comparing the average output per round, or acceptance length, with the cost of that round in ordinary decoding steps.
Replaying the same verification passes with and without forced expert reuse lets us separate the cost of accessing additional experts from losses due to rejected tokens, drafting time, and engine overhead.

In the ideal setting, we vary architecture, expert residency, weight precision, context length, and hardware (GPU or single-socket CPU) one at a time.
Across 90 configurations spanning three block lengths, we compare the model's own routing on random tokens with a control that forces every token to select the same experts.
Three findings explain how much time parallel verification can save.
(1)~\emph{Even perfect expert reuse leaves a gap between MoE and dense models in \texttt{llama.cpp}.}
As blocks grow, matrix multiplication time rises faster in expert layers than in dense layers.
In single-layer tests, vLLM's fused kernels largely close this gap.
(2)~\emph{Expert reuse can reverse the effect of offloading on ideal speedup.}
With perfect reuse, offloading raises speedup because verification spreads each transfer over the entire block.
Under normal routing, the cost of transferring additional experts outweighs those savings, and offloading reduces speedup.
(3)~\emph{Quantization can leave little to gain from reducing expert accesses.}
For short blocks, the quantized GPU kernels in \texttt{llama.cpp} process tokens individually, so verification time depends little on how many distinct experts they select.

With real drafters, these verification costs shape how much speedup survives.
Across five drafters and twelve task categories, three patterns emerge.
(1)~\emph{Similar gains in acceptance length can have opposite effects on speedup.}
On text tasks, verifying eight tokens instead of four with multi-token prediction (MTP) yields about one extra output token per round on each target in \texttt{llama.cpp} and vLLM.
Only the dense target saves enough time to cover the added drafting and verification costs, so its speedup rises while the MoE speedup falls.
(2)~\emph{Expert placement determines whether shorter drafts are worth the lost output.}
With GPU-resident experts, adaptively shortening DFlash drafts saves too little time to offset the loss of accepted tokens.
With all experts offloaded, the same change avoids enough weight transfers to improve throughput.
(3)~\emph{On~image~tasks, the answer limits acceptance while the input limits end-to-end speedup.}
Even without the images, acceptance length remains lower for reference answers to image tasks than for answers to text-only tasks.
Because SD leaves image encoding and prefill untouched~\cite{gagrani2024speculative,kang2026vispec,shen2026mmspec,lee2026vision,li2026multimodal}, a $1.31\times$ decoding speedup on our MoE target yields an end-to-end speedup of $1.02\times$ at 16k visual tokens.

The same distinction between cost and acceptance helps us compare prior results.
We group the 20 studies into 15 categories according to the baseline they report, including one for studies that report no baseline.
When a study reports both acceptance length and speedup over ordinary decoding, dividing the former by the latter gives the cost of a round in ordinary decoding steps.
Our controlled comparisons show why the setting still matters.
Even with all experts on the GPU and block length fixed, moderate batching largely preserves MTP's speedup but reduces the speedup of an $n$-gram drafter.

We also compare seven reimplemented methods against ordinary decoding and find that their rankings vary across deployments.
Taken together, our results suggest that \emph{expert placement should guide the choice of decoding strategy}.
When all experts fit on the GPU, we recommend tuning the drafter and block length at the intended batch size.
Under partial offloading, we recommend optimizing placement first.
With room for $90\%$ of the experts, keeping the layers that activate the most distinct experts on the GPU yields a larger speedup on both tested targets than any lossless method we evaluated with the default placement. A lossless method preserves the target's output distribution by design.

\section{Preliminaries}
\label{sec:prelim}

\subsection{MoE Inference}
\label{sec:prelim_moe}

An MoE layer replaces the feed-forward network with $E$ experts and a router~\cite{shazeer2017outrageously,fedus2022switch}.
At each layer, the router assigns each token to $k \ll E$ experts, so each token activates only a small fraction of the model parameters.
At moderately small batch sizes, decoding is memory bound~\cite{pope2023efficiently}: the time of a forward pass is dominated by the weights it loads from GPU memory.
A pass over $n$ tokens must load, at each layer, the expert union $\mathcal{U}$, i.e.:
\begin{equation}
k \le |\mathcal{U}| \le \min(E, kn).
\label{eq:union}
\end{equation}
As Fig.~\ref{fig:teaser}(a) illustrates, tokens that select the same expert can reuse its weights, while each additional distinct expert contributes another set of weights to load.

\paragraph{Image-to-text generation.}
A multimodal MoE model encodes the input image into $N_v$ visual tokens with a vision encoder and feeds them, with the text prompt, into an MoE backbone~\cite{bai2025qwen3}, which then generates text autoregressively.
The visual tokens are processed only once, during prefill, adding no expert loads, although they enlarge the KV cache at each decoding step.
The image still change SD during decoding, through the acceptance of the drafter~\cite{shen2026mmspec} and through the routing of the generated tokens.

\subsection{Speculative Decoding}
\label{sec:prelim_sd}

\paragraph{Draft and verify.}
In each round, the drafter proposes a sequence of $n-1$ tokens.
The target processes the previous output token and the $n-1$ draft tokens in one forward pass, so $n$ is the number of tokens verified per sequence per round.
The target accepts a prefix of the draft and supplies one additional token, either to replace the first rejected token or to extend a fully accepted draft~\cite{leviathan2023fast,chen2023accelerating}.
In Fig.~\ref{fig:teaser}(a), the target accepts $t_2$ and $t_3$ and replaces $t_4$ with $t'_4$, so a round with $n=4$ produces three output tokens.
We denote the mean number of output tokens per round by $\tau$ and call it the \emph{acceptance length}.

\paragraph{Decoding speedup.}
Let $T(1)$ be the time for one ordinary decoding step and $T(n)$ the time for one target verification pass over $n$ tokens.
In units of $T(1)$, a round incurs verification cost $v(n)=T(n)/T(1)$, drafting cost $d$, and engine overhead $o$, which includes sampling.
Ordinary decoding takes $\tau$ steps on average to produce the output of one speculative round.
Since $\tau\leq n$ and $d,o\geq 0$, the realized decoding speedup satisfies
\begin{equation}
S = \frac{\tau}{v(n)+d+o} \leq \frac{n}{v(n)}.
\label{eq:speedup}
\end{equation}
We write $\kappa=v(n)+d+o=\tau/S$ for the mean cost per round.
On an MoE target, even a rejected draft token can add an expert to $\mathcal{U}$, increasing verification cost without contributing an output token~\cite{saxena2025utility}.

\paragraph{End-to-end speedup.}
Normalize the end-to-end inference time of ordinary decoding to one. Let $p$ be the fraction spent before the first output token, including prompt prefill and, for image inputs, vision encoding. The remaining decoding time is $1-p$.
At the same output length, SD reduces this decoding time to $(1-p)/S$. Neglecting the drafter's additional prefill, the initial phase still takes $p$.
Dividing the baseline time by the resulting SD time gives
\begin{equation}
S_{\mathrm{e2e}} = \frac{1}{p+(1-p)/S}.
\label{eq:e2e}
\end{equation}

\subsection{Ideal Speedup Measurement}
\label{sec:prelim_ideal}

\begin{definition}[Ideal speedup]
\label{def:ceiling}
The ideal speedup is the decoding speedup when all draft tokens are accepted
($\tau=n$), drafting is free ($d=0$), and engine overhead is zero ($o=0$).
Under these assumptions, one verification pass produces $n$ output tokens.
Ordinary decoding takes $nT(1)$ to produce the same number of tokens, while
the verification pass takes $T(n)$. The ideal speedup is therefore
\begin{equation}
C(n) = \frac{nT(1)}{T(n)} = \frac{n}{v(n)}.
\label{eq:ceiling}
\end{equation}
\end{definition}

We measure $T(1)$ and $T(n)$ on the target alone, at the same batch size,
context length, and deployment settings. If verifying $n$ tokens takes as
long as one ordinary decoding step, the ideal speedup reaches $n$.
We report $C(n)/n$ as the fraction of this limit that the target reaches.

For an MoE target, we measure $C(n)$ under the model's own routing.
To isolate the cost of accessing additional experts, we repeat the
measurement on the same input tokens with all $n$ tokens forced to select
the same $k$ experts within each layer. This fixes $|\mathcal{U}|=k$ at
every layer. We denote the ideal speedup under this perfect expert reuse
by $C_k$.
\begin{figure*}[t]
    \centering
    \includegraphics[width=0.98\textwidth]{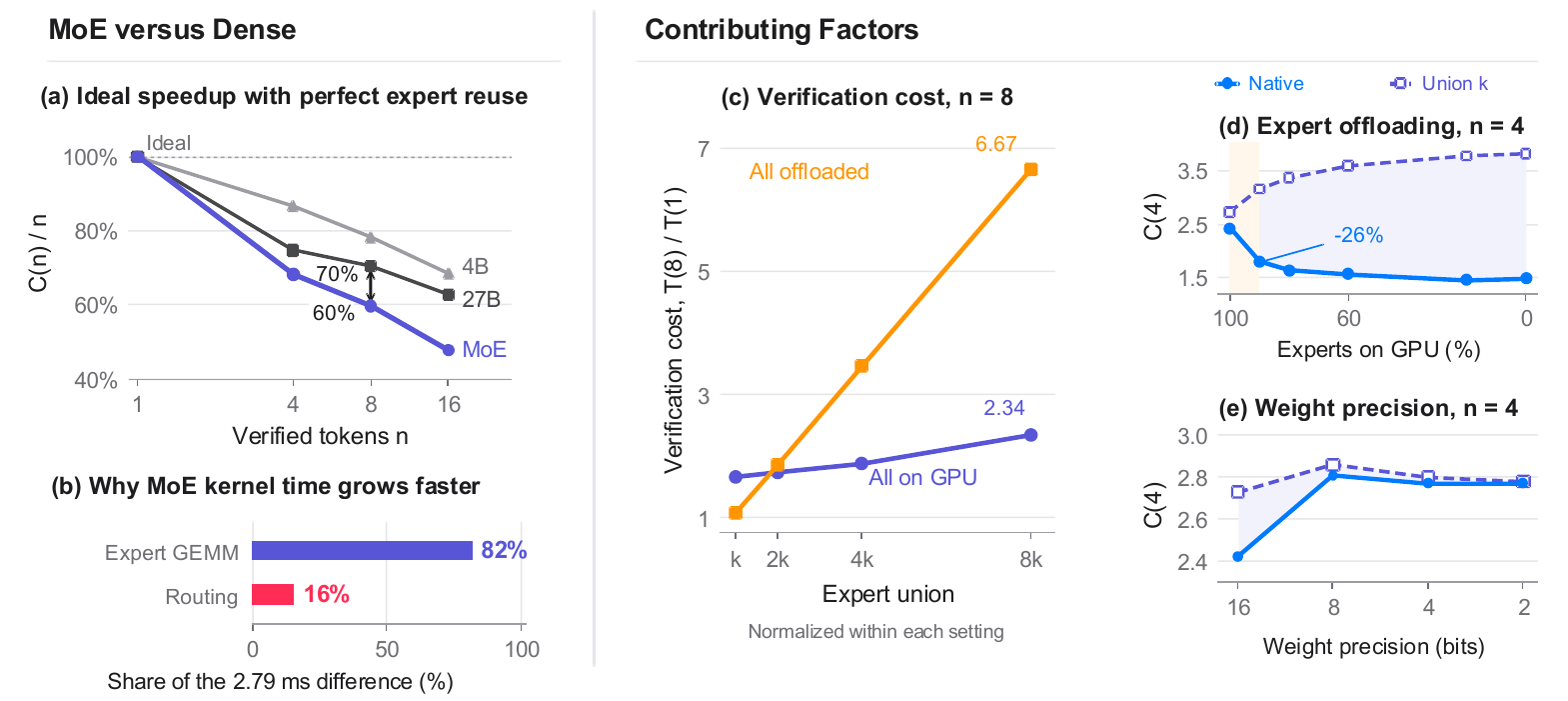}
    \caption{\textbf{Ideal Speedup.}
    \textbf{(a)} When all tokens select the same experts, the MoE reaches a smaller fraction of the speedup limit than dense target.
    \textbf{(b)} As more tokens are verified per round, GPU kernel time grows faster on the MoE than on the 4B dense target, mainly because of expert matrix multiplication.
    \textbf{(c)} Verification cost rises more sharply with the number of distinct experts per layer when all experts are offloaded than all on the GPU.
    \textbf{(d)} Offloading raises ideal speedup with perfect expert reuse but lowers it under the model's own routing.
    \textbf{(e)} With four tokens verified per round and weights quantized to 8, 4, or 2 bits, the two routing settings yield nearly the same ideal speedup.
    }

    \label{fig:bound}
\end{figure*}

\section{Ideal Speedup across Factors}
\label{sec:ceiling}

We first compare an MoE target with two dense targets to measure how much
of the gap in ideal speedup remains under perfect expert reuse
(Sec.~\ref{sec:ceiling_moe}, Fig.~\ref{fig:bound}(a,b)).
We then vary MoE architecture, expert residency, weight precision, context
length, and hardware one at a time, comparing the model's own routing
with perfect expert reuse in each setting
(Sec.~\ref{sec:ceiling_factors}).
Figure~\ref{fig:bound}(c--e) shows the effects of offloading and weight
precision.

\subsection{MoE Versus Dense}
\label{sec:ceiling_moe}

We compare Qwen3.6-35B-A3B with two dense targets in \texttt{llama.cpp},
with all weights on the GPU. Qwen3.5-4B is close to the MoE target in
active parameter count, and Qwen3.6-27B is close in total parameter count.
At $n=8$, the MoE target reaches $50\%$ of the limit under its own
routing and $60\%$ when all tokens select the same experts at each layer.
The 4B and 27B dense targets reach $78\%$ and $70\%$, respectively
(Fig.~\ref{fig:bound}(a)).

To explain the remaining gap, we measure how much time the MoE and 4B
dense targets spend on each type of GPU operation. On the MoE target,
all tokens select the same $k$ experts within each layer.
From one to eight tokens, total GPU kernel time increases by
$4.42$\,ms on the MoE and $1.63$\,ms on the 4B dense.
Expert matrix multiplication accounts for $82\%$ of the $2.79$\,ms
difference in these increases, and routing accounts for another $16\%$
(Fig.~\ref{fig:bound}(b)).
The scaling also depends on the kernel implementation. 
In single-layer, increasing the block from one to sixteen tokens
raises matrix multiplication time by a factor of $3.32$ for the
\texttt{llama.cpp} expert kernel, $1.35$ for the vLLM kernel, and $1.63$ for a dense multiplication of the same shape.

\subsection{Contributing Factors}
\label{sec:ceiling_factors}

Here, we examine two factors that influence the gain from expert reuse
observed in Sec.~\ref{sec:ceiling_moe}. Expert offloading determines which
expert weights must be loaded, and weight precision can
change the calculation and route.

\paragraph{Expert offloading.}
To measure how offloading changes the cost of accessing additional experts,
we fix $n=8$ and vary the number of distinct experts selected per layer.
We repeat the measurement with all experts on the GPU and with all experts
offloaded, using the ordinary decoding time $T(1)$ in each setting as the
reference. Each additional expert per layer increases verification time
by about $1.2\%$ of $T(1)$ on average when all experts are on the GPU and
by about $10\%$ when all experts are offloaded (Fig.~\ref{fig:bound}(c)).

We then test how this additional cost affects ideal speedup. At $n=4$,
we vary the fraction of experts on the GPU and compare perfect expert
reuse with the model's own routing. With perfect reuse, the target loads
the weights of each selected offloaded expert once for all four tokens.
Under the model's own routing, different tokens can require additional
expert weights. Offloading $10\%$ of the experts therefore has opposite
effects in the two settings: $C_k$ rises from $2.73\times$ to $3.16\times$,
while $C(4)$ under the model's own routing falls from $2.42\times$ to
$1.80\times$ (Fig.~\ref{fig:bound}(d)).

\paragraph{Weight precision.}
To measure how weight precision changes the benefit of expert reuse, we
keep all experts on the GPU, fix $n=4$, and compare the model's own routing
with perfect expert reuse at each weight precision (Fig.~\ref{fig:bound}(e)).
With 16-bit weights, perfect reuse raises ideal speedup from $2.42\times$
to $2.73\times$. With 8-, 4-, and 2-bit weights, the gain is less than
$2\%$ in each case. At this block length, the quantized GPU kernels in
\texttt{llama.cpp} process tokens individually, so verification time
depends little on how many distinct experts they select.
\section{Realized Speedup}
\label{sec:real}

With a real drafter, realized speedup depends on acceptance length $\tau$, and cost per round in ordinary decoding $\kappa$ (Eq.~\eqref{eq:speedup}). We first
measure what accounts for the gap between ideal and realized speedup
in \texttt{llama.cpp}. We then examine how the drafter, block length,
expert offloading, and batch size affect this gap, evaluate in vLLM, and measure end-to-end speedup on image tasks.

\subsection{From Ideal to Realized Speedup}
\label{sec:real_speedup}

\begin{figure}[t]
    \centering
    \includegraphics[width=1.05\linewidth]{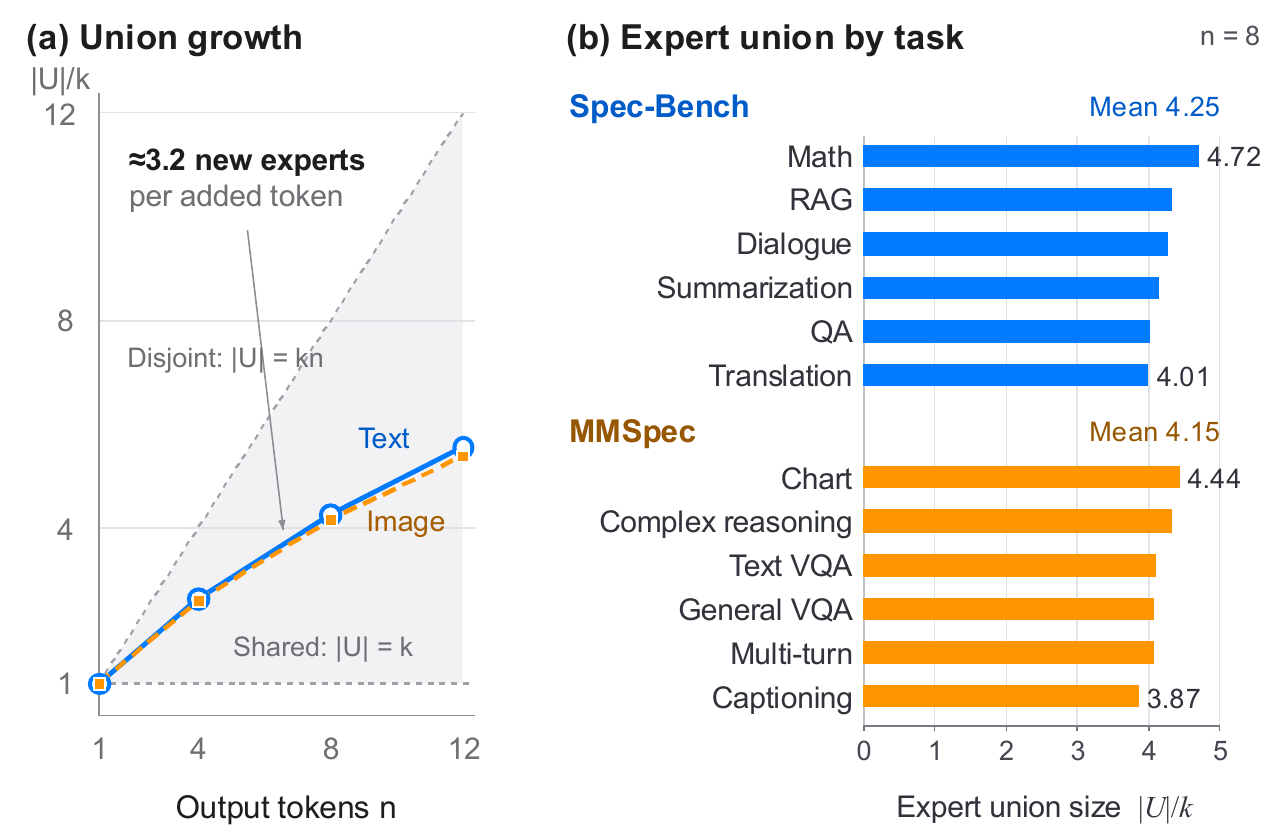}
    \caption{\textbf{Expert union.}
        \textbf{(a)} The mean expert union size $|\mathcal{U}|/k$ grows with
        the number of consecutive output tokens $n$ on both text and image tasks.
        \textbf{(b)} At $n=8$, the means are similar for text and image tasks
        ($4.25$ and $4.15$), while task values within the same modality differ
        by up to $18\%$.}
    \label{fig:expert-stat}
\end{figure}

\paragraph{Expert union.}
\label{sec:real_union}
To measure how much expert reuse occurs in generated text, we record
the experts selected by Qwen3.6-35B-A3B on six text-to-text tasks from
Spec-Bench~\cite{xia2024unlocking} and six image-to-text tasks from
MMSpec~\cite{shen2026mmspec}. For each window of $n$ consecutive
output tokens, we count the distinct experts selected at each layer,
excluding shared experts. On text tasks, increasing the window from
four to eight tokens adds about three distinct experts per layer for
each additional token (Fig.~\ref{fig:expert-stat}(a)). At $n=8$, the
mean $|\mathcal{U}|/k$ is $4.25$ on text tasks and $4.15$ on image
tasks, a difference of about $2\%$. Tasks within the same modality
differ by up to $18\%$ (Fig.~\ref{fig:expert-stat}(b)).

\paragraph{Gap between ideal and realized speedup.}
To measure what these additional experts cost during verification, we
run MTP at $n=4$ and record the actual verification passes, including
rejected draft tokens. We replay each pass at its original context
length under the model's own routing and with perfect expert reuse.
The two measurements give $C(n)$ and $C_k$, respectively.
Table~\ref{tab:realized-factors} shows how accessing additional experts,
producing fewer than $n$ output tokens per round, drafting, and engine
overhead reduce speedup from $C_k$ to $S$.
For five of the eight settings in the table, Fig.~\ref{fig:teaser}(b)
shows both the gap from the $4\times$ limit to $C_k$ and the breakdown from $C_k$ to $S$.

\begin{table*}[t]
\centering
\caption{\textbf{From ideal to realized speedup.}
For Qwen3.6-35B-A3B with MTP ($n=4$), multiplying the ideal speedup under perfect expert reuse ($C_k$) by the four factors gives the realized speedup ($S$).
Parentheses show each factor's percentage share of the gap $\log(C_k/S)$, with the largest share in each column in bold.
For example, 0.91 (13\%) means that additional experts reduces $C_k$ by 9\% and accounts for 13\% of that gap.
$R$ is the fraction of routed experts on the GPU. The last two columns offload layers with the smallest expert unions first.}
\label{tab:realized-factors}
\newcommand{\shareg}[2]{#1\,{\scriptsize\textcolor{gray}{(#2\%)}}}
\newcommand{\shareb}[2]{#1\,{\scriptsize\textbf{(#2\%)}}}
\small
\setlength{\tabcolsep}{2pt}
\begin{tabular*}{\textwidth}{@{\extracolsep{\fill}} l *{8}{c} @{}}
\toprule
& \multicolumn{4}{c}{\shortstack{Text\\default placement}} & \multicolumn{2}{c}{\shortstack{Image\\default placement}} & \multicolumn{2}{c}{\shortstack{Text\\smallest union first}} \\
\cmidrule(lr){2-5} \cmidrule(lr){6-7} \cmidrule(lr){8-9}
Experts on GPU $R$ & 100\% & 90\% & 60\% & 0\% & 100\% & 0\% & 90\% & 60\% \\
\midrule
Ideal speedup $C_k$ & 2.78 & 3.18 & 3.61 & 3.83 & 2.77 & 3.82 & 3.17 & 3.60 \\
\quad $\times$ Additional experts $C(n)/C_k$ & \shareg{0.91}{13} & \shareb{0.57}{57} & \shareb{0.47}{69} & \shareb{0.44}{73} & \shareg{0.91}{12} & \shareb{0.45}{69} & \shareb{0.69}{44} & \shareb{0.54}{64} \\
\quad $\times$ Acceptance $\tau/n$ & \shareb{0.76}{38} & \shareg{0.76}{27} & \shareg{0.76}{24} & \shareg{0.76}{24} & \shareb{0.72}{43} & \shareg{0.72}{28} & \shareg{0.76}{32} & \shareg{0.76}{28} \\
\quad $\times$ Drafting $(v(n)+o)/\kappa$ & \shareg{0.79}{33} & \shareg{0.89}{11} & \shareg{0.95}{5}  & \shareg{0.98}{2}  & \shareg{0.79}{31} & \shareg{0.97}{2}  & \shareg{0.87}{16} & \shareg{0.94}{6} \\
\quad $\times$ Engine overhead $v(n)/(v(n)+o)$ & \shareg{0.89}{16} & \shareg{0.95}{5}  & \shareg{0.98}{2}  & \shareg{0.99}{1}  & \shareg{0.89}{15} & \shareg{0.99}{1}  & \shareg{0.94}{7}  & \shareg{0.97}{3} \\
\midrule
Realized speedup $S$ & 1.37 & 1.16 & 1.19 & 1.24 & 1.29 & 1.19 & 1.38 & 1.36 \\
\bottomrule
\end{tabular*}
\end{table*}

On text tasks with all experts on the GPU, accessing additional experts
accounts for $13\%$ of the gap $\log(C_k/S)$, while acceptance and
drafting together account for $71\%$. With all experts offloaded,
accessing additional experts accounts for $73\%$ of the gap. Under
partial offloading, the choice of layers matters even at the same GPU
memory budget. With room for $90\%$ of the experts, keeping the layers
that activate the most distinct experts per round on the GPU raises
realized speedup from $1.16\times$ under the default placement to
$1.38\times$ (Table~\ref{tab:realized-factors}).

\subsection{Contributing Factors}
\label{sec:real_factors}

A longer block gives the drafter more opportunities to produce accepted
tokens, but it can also make each round more expensive. We vary the
drafter and block length to measure this trade-off, then test how it
changes with expert offloading and batch size.

\paragraph{Drafter and block length.}
\label{sec:real_drafters}
We compare Qwen3.6-35B-A3B and the 27B dense target on text tasks,
with all weights on the GPU and one sequence at a time. With MTP,
verifying eight tokens instead of four yields about one more output
token per round on each target. Acceptance length rises from $3.06$
to $4.06$ on the MoE and from $3.13$ to $4.22$ on the dense target.
The cost per round rises from $2.26$ to $3.31$ ordinary decoding steps
on the MoE, but only from $1.57$ to $1.97$ on the dense target.
Realized speedup therefore falls by $10\%$ on the MoE and rises by
$7\%$ on the dense target (Fig.~\ref{fig:teaser}(c), top right).
Across the four drafters tested, increasing $n$ from four to eight
improves speedup on the dense target. On the MoE, DFlash stays near
$1.45\times$, while MTP, EAGLE-3, and DSpark all lose speedup.

\paragraph{Expert offloading.}
We then test whether shortening a draft saves enough verification time
to offset the loss of output tokens. On the MoE, we compare
DFlash at fixed $n=8$ with the same drafter using adaptively shortened
drafts~\cite{pan2026making}. With all experts on the GPU, shortening
the drafts reduces throughput by $5\%$ relative to fixed-length DFlash.
With all experts offloaded, verifying fewer tokens saves enough time
loading expert weights to increase throughput by $45\%$ over the same
fixed-length baseline in that setting.

\begin{figure}[t]
    \centering
    \includegraphics[width=0.95\linewidth]{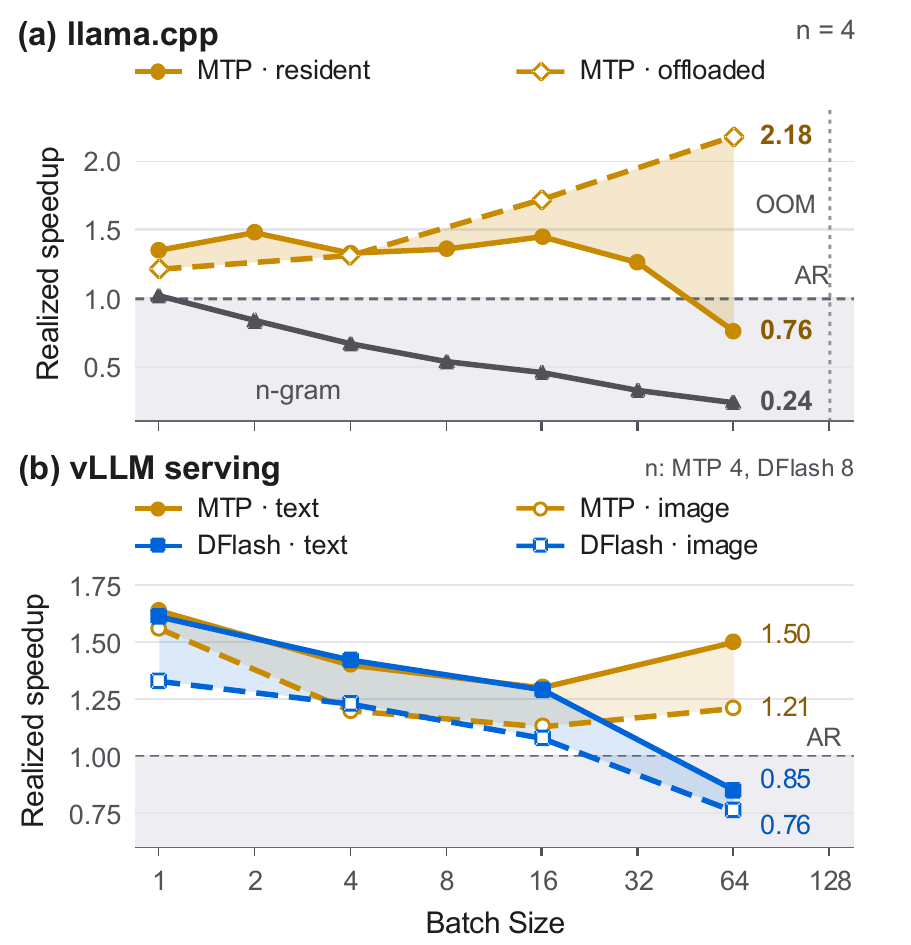}
    \caption{Realized speedup under \texttt{llama.cpp} and vLLM.}
    \label{fig:batch}
\end{figure}

\paragraph{Batch size.}
To measure the effect of batch size $B$, we fix $n=4$ and give each
sequence its own prompt. With all experts on the GPU, MTP speedup stays
between $1.32\times$ and $1.48\times$ through $B=16$. Over the same
range, the $n$-gram drafter falls from $1.02\times$ to $0.46\times$.
At $B=64$, MTP also falls below ordinary decoding, to $0.76\times$.
With all experts offloaded, increasing $B$ from one to 64 instead
raises MTP speedup from $1.21\times$ to $2.18\times$
(Fig.~\ref{fig:batch}(a)).

\subsection{Results on vLLM}
\label{sec:real_engine}

To test whether the effect of block length holds in a second engine, we
repeat the comparison in vLLM with the same drafter weights, prompts,
and decoding settings. Increasing $n$ from four to eight with MTP again
yields about one more output token per round on each target. Realized
speedup falls from $1.84\times$ to $1.61\times$ on the MoE and rises
from $2.59\times$ to $2.78\times$ on the 27B dense target. The ranking
of drafters does change across engines. On the MoE at $n=4$, DFlash is
faster than MTP in \texttt{llama.cpp}, while MTP is faster in vLLM.

In the vLLM serving experiment, each \emph{request} asks the model to generate one output sequence from one prompt.
With all experts on the GPU, vLLM processes up to $B$ requests at a time and starts the next queued request as soon as one finishes.
We measure output tokens per second across all requests, including the time spent on prompt prefill.
On text tasks at $B=64$, MTP at $n=4$ delivers $1.50\times$ the throughput of
ordinary decoding, while DFlash at $n=8$ delivers $0.85\times$
(Fig.~\ref{fig:batch}(b)).

\subsection{Image-to-Text Generation}
\label{sec:real_e2e}

\paragraph{Acceptance length.}
With all experts on the GPU and MTP at $n=4$, the MoE reaches
$1.29\times$ realized speedup on image tasks and $1.37\times$ on text
tasks. The largest difference in Table~\ref{tab:realized-factors} is
in the acceptance factor $\tau/n$, which is $0.72$ on image tasks and
$0.76$ on text tasks. To separate the effect of the image from that of
the answer, we fix each MMSpec reference answer and let the drafter
predict its continuation at the same positions with and without the
image. Including the image raises acceptance length by $3$--$6\%$
across the tested MTP and DFlash settings. Even with no image in
either context, acceptance length is $11$--$24\%$ lower for MMSpec
reference answers than for Spec-Bench reference answers.

\begin{figure}[t]
    \centering
    \includegraphics[width=\linewidth]{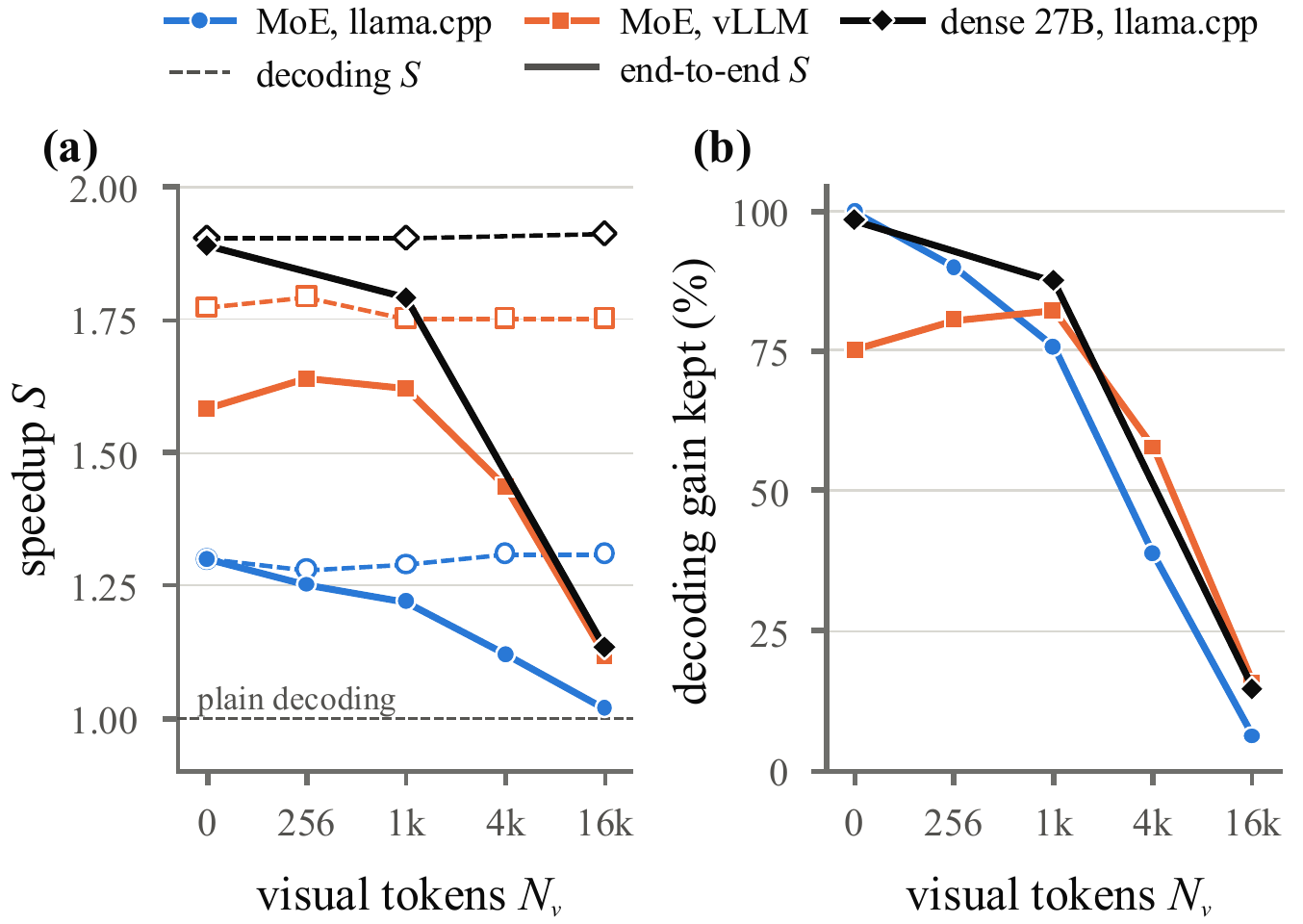}
    \caption{Decoding and end-to-end speedup as the image grows, $B{=}1$,
    MTP head at $n{=}4$; $N_v{=}0$ removes the image from the same prompts.
    (a) The decoding speedup (dashed) stays flat in $N_v$, while
    the end-to-end speedup (solid) falls towards $1$.
    (b) The fraction of the decoding gain, $(S_{\text{e2e}}{-}1)/(S{-}1)$, that
    survives end to end: the MoE keeps less of it than the dense target.}
    \label{fig:e2e}
\end{figure}

\paragraph{End-to-end speedup.}
To measure how much of the decoding gain survives image encoding and
prefill, we vary the number of visual tokens $N_v$ on the same prompts.
With MTP at $n=4$ in \texttt{llama.cpp}, MoE decoding speedup stays
between $1.28\times$ and $1.31\times$ as $N_v$ grows from zero to 16k
(Fig.~\ref{fig:e2e}(a)). Under ordinary decoding at 16k visual tokens, the MoE spends $90\%$
of its end-to-end inference time before the first output token. Accelerating
the remaining decoding time by $1.31\times$ gives just $1.02\times$
end-to-end speedup (Eq.~\eqref{eq:e2e}). On the 27B dense target, the
fraction spent before the first output token is smaller ($74\%$), and
a $1.91\times$ decoding speedup yields an end-to-end speedup of
$1.13\times$ (Fig.~\ref{fig:e2e}(b)).

\section{Revisiting Prior Claims and Implications}
\label{sec:reconcile}

Studies of SD on MoE targets report both speedups and slowdowns, even within vLLM~\cite{liu2026speculative,saxena2025utility}.
To understand when their findings apply, we examine the settings and baselines used in 20 studies, then compare seven reimplemented methods with ordinary decoding.

\subsection{Why Published Claims Disagree}
\label{sec:reconcile_disagree}

\paragraph{Reported speedups.}
Even with all experts on the GPU, one study finds that decoding speedup peaks at an intermediate batch size~\cite{huang2026moesd}, while another finds that it falls as $B$ increases from one to eight~\cite{xie2026less}.
The two studies use different drafters and frameworks.
We use \emph{reported speedup} for the ratio a study gives relative to its chosen baseline.
Grouping the 20 studies by what they compare against gives 15 categories, including one for studies that report no baseline.
For example, one study~\cite{pan2026making} lets the target verify fewer of the tokens proposed by the EAGLE-3 drafter~\cite{li2026eagle}.
Its $1.21\times$ speedup is relative to verifying all the proposed tokens with the same drafter.
We use $S$ for realized decoding speedup relative to ordinary decoding in the same setting (Eq.~\eqref{eq:speedup}).

\begin{figure*}[tbp]
    \centering
    \includegraphics[width=0.8\linewidth]{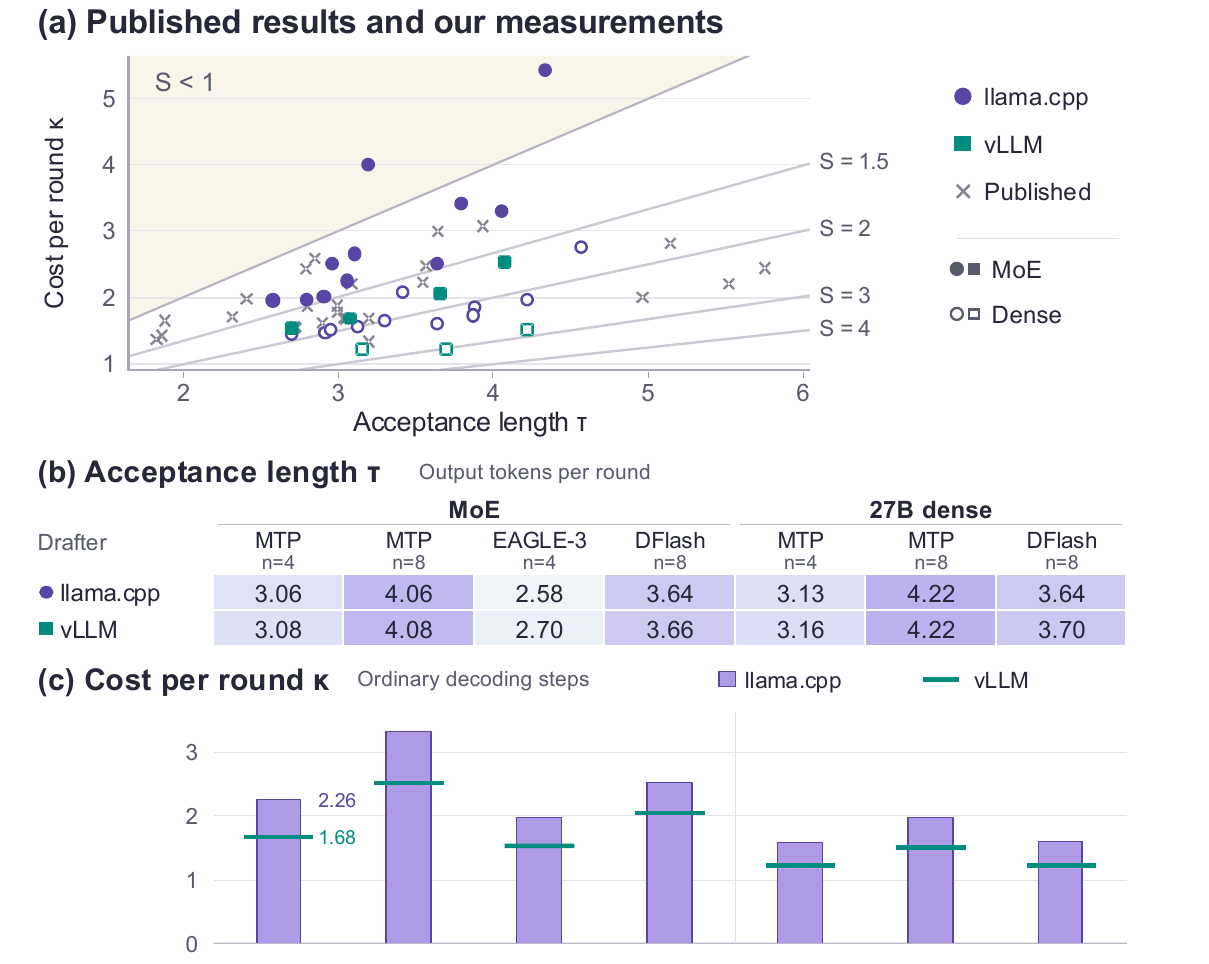}
    \caption{\textbf{Comparing decoding speedups across studies.}
    \textbf{(a)} We compare our measurements with 24 published results that
    report both acceptance length $\tau$ and speedup $S$ over ordinary
    decoding. Each diagonal line marks a fixed speedup $S=\tau/\kappa$.
    \textbf{(b, c)} For the same seven configurations, \texttt{llama.cpp}
    and vLLM have similar acceptance lengths \textbf{(b)} but differ in
    cost per round \textbf{(c)}, measured in each framework's own ordinary
    decoding steps.}
    
    \label{fig:tau-kappa}
\end{figure*}

\paragraph{Acceptance length and cost per round.}
Acceptance length $\tau$ is the mean number of output tokens per round, including the token supplied by the target (Sec.~\ref{sec:prelim_sd}).
When a study reports both $\tau$ and $S$, their ratio $\kappa=\tau/S$ gives the mean cost per round in ordinary decoding steps.
Figure~\ref{fig:tau-kappa}(a) compares our measurements with 24 published results that report speedup over ordinary decoding and an acceptance length.
We use the lengths as reported. For 12 results, the authors do not specify whether they count the token supplied by the target.
If they omit it, matching our definition adds one to the reported length and $1/S$ to the inferred cost per round.
On Qwen3.6-35B-A3B with MTP at $n=4$, both \texttt{llama.cpp} and vLLM produce about 3.1 output tokens per round, but a round costs 2.26 ordinary decoding steps in \texttt{llama.cpp} and 1.68 in vLLM (Fig.~\ref{fig:tau-kappa}(b)).
A reported speedup alone leaves these two quantities undetermined (Fig.~\ref{fig:tau-kappa}(c)). To support this comparison, studies should report acceptance length alongside speedup and state the baseline and whether timing includes prefill.

\paragraph{Comparison with ordinary decoding.}
To test whether the ranking of methods holds across settings, we evaluate seven reimplemented methods across three MoE targets at batch size $B=1$.
For each target and setting, we measure ordinary decoding in the same session and use it as the baseline for all methods.
On Qwen3.6-35B-A3B, EAGLE-3~\cite{li2026eagle} ranks first among the methods tested when all experts fit on two GPUs.
MoE-Spec limits the number of distinct experts used at each layer during verification~\cite{mcdanel2026moe}.
With one GPU and all experts offloaded, it has the highest measured decoding speedup at $1.15\times$, ahead of EAGLE-3 at $1.09\times$.

\subsection{Implications for Deployment and Design}
\label{sec:reconcile_insights}

\paragraph{When all experts fit on the GPU.}
We recommend tuning the drafter and block length at the intended batch size.
At block length $n=4$ on our MoE target, MTP stays above $1.3\times$ from $B=1$ through $B=16$, while speedup with the n-gram drafter falls from $1.02\times$ to $0.46\times$ (Fig.~\ref{fig:batch}(a)).
At $B=1$, increasing the number of tokens verified per round with MTP from four to eight raises acceptance length by one output token and $\kappa$ from 2.26 to 3.31 ordinary decoding steps.
Realized speedup falls by $10\%$ (Sec.~\ref{sec:real_drafters}).

\paragraph{Under partial offloading.}
We recommend first deciding which layers to keep on the GPU. Give priority to the layers that activate the most distinct experts per round.
This reduces the cost of loading expert weights during verification at the same GPU memory budget.
The default placement offloads experts from the first layers. With room for $90\%$ of the experts, changing which layers stay on the GPU raises realized speedup from $1.16\times$ to $1.38\times$ on Qwen3.6-35B-A3B with MTP. On a second MoE target, Qwen3-30B-A3B with EAGLE-3, speedup rises from $0.88\times$ to $1.09\times$ (Fig.~\ref{fig:teaser}(c), bottom right).
We also compare this choice with lossless methods, which preserve the target's output distribution by design. On both targets, choosing which layers stay on the GPU gives a larger speedup than any of these methods under the default placement.
We measured this effect at $B=1$. Whether the same layers should stay on the GPU at larger batch sizes remains open.

\section{Conclusion}
\label{sec:conclusion}

The wide range of speedups reported for speculative decoding on MoE models makes it difficult to tell whether a given deployment would benefit more from producing more output tokens per round or from reducing verification cost.
We measured ideal speedup to isolate verification cost, then examined acceptance length and cost per round to explain the speedup realized with real drafters.
Our text experiments with MTP show why the distinction matters.
With all experts on the GPU, drafting time and limited acceptance accounted for most of the gap between ideal speedup under perfect expert reuse and realized speedup.
With all experts offloaded, most of that gap came from loading additional expert weights during verification.
These results suggest where to focus optimization.
For example, when all experts fit on the GPU, our results favor tuning the drafter and block length at the intended batch size.
We hope this work helps researchers design drafters and inference engines together and evaluate them by their end-to-end speedup.

\section*{LLM Usage Statement}
We used Claude Opus 5.5 as a writing aid.
For the paper, it edited the text for grammar and clarity and helped with the typesetting and the layout.
For the research, it helped plot the figures.

\newpage
\nocite{Chen2024AnII,Zhang2024SparseVLMVT,abramovich2026speed,
  ajjanagadde2026nemotron,amankulov2026limits,bai2025qwen3,bang2026specmoe,
  berenbaum2026cascadia,cai2024medusa,cao2026specfit,chen2023accelerating,
  chen2025sp,chen2026dflash,cheng2026dspark,dai2024deepseekmoe,
  fedus2022switch,gagrani2024speculative,garcia2026jina,huang2026moesd,
  huang2026prefetch,huang2026s2,hwang2024pre,jhunjhunwala2026nemotron,
  jiang2024mixtral,kang2026vispec,kaplan2020scaling,kong2026interpretable,
  lan2026speculative,lee2026target,lee2026understanding,lee2026vision,
  leviathan2023fast,li2024eagle,li2026eagle,li2026multimodal,
  liang2026acceptmoe,lin2025speculative,liu2023visual,liu2024deepseek,
  liu2026speculative,long2026does,ma2026only,mcdanel2026moe,
  meng2026speculative,nie2026d3treelearningpruneblockdiffusion,nie2026seeing,
  nishu2026efficient,pan2026making,pope2023efficiently,
  rajbhandari2022deepspeed,ranjan2026speculative,saxena2025utility,
  shams2026paging,shazeer2017outrageously,shen2026mmspec,vo2026tiger,
  wang2025accelerating,wang2026acceptance,wang2026hybridspec,wang2026smart,
  wang2027specter,wu2024deepseek,xia2024unlocking,xie2026hivis,xie2026less,
  xue2024moe,yan2025decoding,yang2025qwen3,yang2026hawk,yemets2026evaluating,
  zhang2025speculative,zhu2026recap,zorel2026speculative}

{
    \small
    \bibliographystyle{ieeenat_fullname}
    \bibliography{main}

\begin{thebibliography}{73}
\providecommand{\natexlab}[1]{#1}
\providecommand{\url}[1]{\texttt{#1}}
\expandafter\ifx\csname urlstyle\endcsname\relax
  \providecommand{\doi}[1]{doi: #1}\else
  \providecommand{\doi}{doi: \begingroup \urlstyle{rm}\Url}\fi

\bibitem[Abramovich et~al.(2026)Abramovich, Ashkenazi, Putterman, Chislett, Mitra, Rouhani, Zilberstein, and Geifman]{abramovich2026speed}
Talor Abramovich, Maor Ashkenazi, Izzy Putterman, Benjamin Chislett, Tiyasa Mitra, Bita~Darvish Rouhani, Ran Zilberstein, and Yonatan Geifman.
\newblock {Speed-Bench}: A unified and diverse benchmark for speculative decoding.
\newblock \emph{arXiv preprint arXiv:2604.09557}, 2026.

\bibitem[Ajjanagadde et~al.(2026)Ajjanagadde, Alexiuk, Alonso, Anshuman, Ashkenazi, Assaf, Batmaz, Belhasin, Nun, Bercovich, et~al.]{ajjanagadde2026nemotron}
Ganesh Ajjanagadde, Chris Alexiuk, Luke Alonso, Kumar Anshuman, Maor Ashkenazi, Nave Assaf, Gorkem Batmaz, Omer Belhasin, Shai~Ben Nun, Akhiad Bercovich, et~al.
\newblock {Nemotron} 3.5 {Bolt} {74B-A9B} {24GB}: A hybrid vision-language model for local {AI}.
\newblock \emph{arXiv preprint arXiv:2610.33039}, 2026.

\bibitem[Amankulov and Mamatin(2026)]{amankulov2026limits}
Aidar Amankulov and Denis Mamatin.
\newblock The limits of speculation: Bounding speculative decoding in mixture-of-experts.
\newblock \emph{arXiv preprint arXiv:2609.22156}, 2026.

\bibitem[Bai et~al.(2025)Bai, Cai, Chen, Chen, Chen, Cheng, Deng, Ding, Gao, Ge, et~al.]{bai2025qwen3}
Shuai Bai, Yuxuan Cai, Ruizhe Chen, Keqin Chen, Xionghui Chen, Zesen Cheng, Lianghao Deng, Wei Ding, Chang Gao, Chunjiang Ge, et~al.
\newblock {Qwen3-VL} technical report.
\newblock \emph{arXiv preprint arXiv:2511.21631}, 2025.

\bibitem[Bang et~al.(2026)Bang, Cho, Hwang, Chung, and Rhu]{bang2026specmoe}
Jehyeon Bang, Eunyeong Cho, Ranggi Hwang, Jinha Chung, and Minsoo Rhu.
\newblock {SpecMoE}: A fast and efficient mixture-of-experts inference via self-assisted speculative decoding.
\newblock In \emph{Proceedings of the 63rd ACM/IEEE Design Automation Conference}, pages 1--7, 2026.

\bibitem[Berenbaum et~al.(2026)Berenbaum, Parij, and Venkatachalam]{berenbaum2026cascadia}
Tate Berenbaum, Matias Parij, and Muthaiah Venkatachalam.
\newblock {Cascadia}: Resident {975B} {MoE} inference on eleven {AI} {PCs}.
\newblock \emph{arXiv preprint arXiv:2610.07219}, 2026.

\bibitem[Cai et~al.(2024)Cai, Li, Geng, Peng, Lee, Chen, and Dao]{cai2024medusa}
Tianle Cai, Yuhong Li, Zhengyang Geng, Hongwu Peng, Jason~D Lee, Deming Chen, and Tri Dao.
\newblock {Medusa}: Simple {LLM} inference acceleration framework with multiple decoding heads.
\newblock \emph{arXiv preprint arXiv:2401.10774}, 2024.

\bibitem[Cao et~al.(2026)Cao, Li, Wang, Wang, Zhu, and Yang]{cao2026specfit}
Hongliang Cao, Xiuyu Li, Siqi Wang, Ziming Wang, Jingmin Zhu, and Hailong Yang.
\newblock {SpecFit}: Not all draft tokens cost the same in offloaded {MoE} inference.
\newblock \emph{arXiv preprint arXiv:2610.15417}, 2026.

\bibitem[Chen et~al.(2023)Chen, Borgeaud, Irving, Lespiau, Sifre, and Jumper]{chen2023accelerating}
Charlie Chen, Sebastian Borgeaud, Geoffrey Irving, Jean-Baptiste Lespiau, Laurent Sifre, and John Jumper.
\newblock Accelerating large language model decoding with speculative sampling.
\newblock \emph{arXiv preprint arXiv:2302.01318}, 2023.

\bibitem[Chen et~al.(2026)Chen, Liang, and Liu]{chen2026dflash}
Jian Chen, Yesheng Liang, and Zhijian Liu.
\newblock {DFlash}: Block diffusion for flash speculative decoding.
\newblock \emph{arXiv preprint arXiv:2602.06036}, 2026.

\bibitem[Chen et~al.(2024)Chen, Zhao, Liu, Bai, Lin, Zhou, and Chang]{Chen2024AnII}
Liang Chen, Haozhe Zhao, Tianyu Liu, Shuai Bai, Jun-Yang Lin, Chang Zhou, and Bao-Bao Chang.
\newblock An image is worth 1/2 tokens after layer 2: Plug-and-play inference acceleration for large vision-language models.
\newblock In \emph{European Conference on Computer Vision}, pages 19--35, 2024.

\bibitem[Chen et~al.(2025)Chen, Wen, Wu, Zhang, and Wu]{chen2025sp}
Liangkun Chen, Zijian Wen, Tian Wu, Xiaoxi Zhang, and Chuan Wu.
\newblock {SP-MoE}: Speculative decoding and prefetching for accelerating {MoE-based} model inference.
\newblock \emph{arXiv preprint arXiv:2510.10302}, 2025.

\bibitem[Cheng et~al.(2026)Cheng, Yu, Shao, Li, Xiong, Qian, Zhu, Ma, Zhang, Ye, et~al.]{cheng2026dspark}
Xin Cheng, Xingkai Yu, Chenze Shao, Jiashi Li, Yunfan Xiong, Yi Qian, Jiaqi Zhu, Shirong Ma, Xiaokang Zhang, Jiasheng Ye, et~al.
\newblock {DSpark}: Confidence-scheduled speculative decoding with semi-autoregressive generation.
\newblock \emph{arXiv preprint arXiv:2607.05147}, 2026.

\bibitem[Dai et~al.(2024)Dai, Deng, Zhao, Xu, Gao, Chen, Li, Zeng, Yu, Wu, et~al.]{dai2024deepseekmoe}
Damai Dai, Chengqi Deng, Chenggang Zhao, RX Xu, Huazuo Gao, Deli Chen, Jiashi Li, Wangding Zeng, Xingkai Yu, Yu Wu, et~al.
\newblock {DeepSeekMoE}: Towards ultimate expert specialization in mixture-of-experts language models.
\newblock In \emph{Proceedings of the 62nd annual meeting of the association for computational linguistics (volume 1: Long papers)}, pages 1280--1297, 2024.

\bibitem[Fedus et~al.(2022)Fedus, Zoph, and Shazeer]{fedus2022switch}
William Fedus, Barret Zoph, and Noam Shazeer.
\newblock Switch transformers: Scaling to trillion parameter models with simple and efficient sparsity.
\newblock \emph{Journal of Machine Learning Research}, 23\penalty0 (120):\penalty0 1--39, 2022.

\bibitem[Gagrani et~al.(2024)Gagrani, Goel, Jeon, Park, Lee, and Lott]{gagrani2024speculative}
Mukul Gagrani, Raghavv Goel, Wonseok Jeon, Junyoung Park, Mingu Lee, and Christopher Lott.
\newblock On speculative decoding for multimodal large language models.
\newblock \emph{arXiv preprint arXiv:2404.08856}, 2024.

\bibitem[Garc{\'\i}a et~al.(2026)Garc{\'\i}a, Wang, Casademont, and Xiao]{garcia2026jina}
Alejandro~Bar{\'o}n Garc{\'\i}a, Feng Wang, Emilia~Garcia Casademont, and Han Xiao.
\newblock {Jina-OCR-v1}: Efficient document parsing with speculative decoding and dense verifiable rewards.
\newblock \emph{arXiv preprint arXiv:2609.03181}, 2026.

\bibitem[Huang et~al.(2026)Huang, Qiu, and Li]{huang2026s2}
Haochen Huang, Shengxuan Qiu, and Meng Li.
\newblock {S2-MoE}: Enabling efficient self-speculative decoding for mixture-of-experts on edge devices.
\newblock \emph{arXiv preprint arXiv:2608.15018}, 2026.

\bibitem[Huang(2026)]{huang2026prefetch}
Siming Huang.
\newblock Prefetch-steered routing: Deterministic cache-aware expert selection for offloaded mixture-of-experts decoding.
\newblock \emph{arXiv preprint arXiv:2610.34721}, 2026.

\bibitem[Huang et~al.(2025)Huang, Zhu, Zhan, Hu, Mao, Yu, Liu, and Zhang]{huang2026moesd}
Zongle Huang, Lei Zhu, Zongyuan Zhan, Ting Hu, Weikai Mao, Xianzhi Yu, Yongpan Liu, and Tianyu Zhang.
\newblock {MoESD}: Unveil speculative decoding's potential for accelerating sparse {MoE}.
\newblock \emph{Advances in Neural Information Processing Systems}, 38:\penalty0 125276--125311, 2025.

\bibitem[Hwang et~al.(2024)Hwang, Wei, Cao, Hwang, Tang, Cao, and Yang]{hwang2024pre}
Ranggi Hwang, Jianyu Wei, Shijie Cao, Changho Hwang, Xiaohu Tang, Ting Cao, and Mao Yang.
\newblock Pre-gated {MoE}: An algorithm-system co-design for fast and scalable mixture-of-expert inference.
\newblock In \emph{2024 ACM/IEEE 51st Annual International Symposium on Computer Architecture (ISCA)}, pages 1018--1031. IEEE, 2024.

\bibitem[Jhunjhunwala et~al.(2026)Jhunjhunwala, Srivastava, Gupta, Garg, Khattar, Wildish, Rajfer, Renduchintala, Asif, Miranda, et~al.]{jhunjhunwala2026nemotron}
Aastha Jhunjhunwala, Aayushi~Ashokkumar Srivastava, Abhibha Gupta, Abhinav Garg, Abhinav Khattar, Achsah Wildish, Adam Rajfer, Adi Renduchintala, Adil Asif, Adriana~Flores Miranda, et~al.
\newblock {Nemotron} 3.5 {Super} and {Lightning}: Open, efficient mixture-of-experts hybrid {Mamba-Transformer} models for agentic {AI}.
\newblock \emph{arXiv preprint arXiv:2610.38095}, 2026.

\bibitem[Jiang et~al.(2024)Jiang, Sablayrolles, Roux, Mensch, Savary, Bamford, Chaplot, Casas, Hanna, Bressand, et~al.]{jiang2024mixtral}
Albert~Q Jiang, Alexandre Sablayrolles, Antoine Roux, Arthur Mensch, Blanche Savary, Chris Bamford, Devendra~Singh Chaplot, Diego de~las Casas, Emma~Bou Hanna, Florian Bressand, et~al.
\newblock {Mixtral} of experts.
\newblock \emph{arXiv preprint arXiv:2401.04088}, 2024.

\bibitem[Kang et~al.(2025)Kang, Shu, Li, Zhai, and Chen]{kang2026vispec}
Jialiang Kang, Han Shu, Wenshuo Li, Yingjie Zhai, and Xinghao Chen.
\newblock {ViSpec}: Accelerating vision-language models with vision-aware speculative decoding.
\newblock \emph{Advances in Neural Information Processing Systems}, 38:\penalty0 115511--115532, 2025.

\bibitem[Kaplan et~al.(2020)Kaplan, McCandlish, Henighan, Brown, Chess, Child, Gray, Radford, Wu, and Amodei]{kaplan2020scaling}
Jared Kaplan, Sam McCandlish, Tom Henighan, Tom~B Brown, Benjamin Chess, Rewon Child, Scott Gray, Alec Radford, Jeffrey Wu, and Dario Amodei.
\newblock Scaling laws for neural language models.
\newblock \emph{arXiv preprint arXiv:2001.08361}, 2020.

\bibitem[Kong et~al.(2026)Kong, Flynn, Peng, Shavit, Kurtz, and Marques]{kong2026interpretable}
Linghao Kong, Megan Flynn, Michael Peng, Nir Shavit, Mark Kurtz, and Alexandre Marques.
\newblock An interpretable latency model for speculative decoding in {LLM} serving.
\newblock \emph{arXiv preprint arXiv:2605.15051}, 2026.

\bibitem[Lan(2026)]{lan2026speculative}
Yuzheng Lan.
\newblock Speculative decoding for mixture-of-experts models: Expert bytes, kernel bandwidth and the best draft length.
\newblock \emph{arXiv preprint arXiv:2610.34440}, 2026.

\bibitem[Lee et~al.(2026{\natexlab{a}})Lee, Hong, Lee, Park, Seo, Eo, and Lim]{lee2026vision}
Jungseob Lee, Seongtae Hong, Dongyub~Jude Lee, Chanjun Park, Jaehyung Seo, Sugyeong Eo, and Heuiseok Lim.
\newblock Vision is not overhead: One-pass block drafting for lossless speculative decoding in vision-language models.
\newblock \emph{arXiv preprint arXiv:2609.00355}, 2026{\natexlab{a}}.

\bibitem[Lee et~al.(2026{\natexlab{b}})Lee, Jang, Nam, Kum, Lee, Choo, Song, Song, and Park]{lee2026understanding}
Jungseob Lee, Giyoon Jang, Chailin Nam, Jiwoo Kum, Sihyeon Lee, Kyojun Choo, Jihun Song, Eunseo Song, and Chanjun Park.
\newblock Understanding target probability reuse in speculative decoding.
\newblock \emph{arXiv preprint arXiv:2610.29210}, 2026{\natexlab{b}}.

\bibitem[Lee et~al.(2026{\natexlab{c}})Lee, Seong, Choi, and Eo]{lee2026target}
Jungseob Lee, Hogun Seong, Euijun Choi, and Sugyeong Eo.
\newblock Target regeneration shrinks the gains of draft-training objectives in speculative decoding.
\newblock \emph{arXiv preprint arXiv:2610.29013}, 2026{\natexlab{c}}.

\bibitem[Leviathan et~al.(2023)Leviathan, Kalman, and Matias]{leviathan2023fast}
Yaniv Leviathan, Matan Kalman, and Yossi Matias.
\newblock Fast inference from transformers via speculative decoding.
\newblock In \emph{International conference on machine learning}, pages 19274--19286. PMLR, 2023.

\bibitem[Li et~al.(2024)Li, Wei, Zhang, and Zhang]{li2024eagle}
Yuhui Li, Fangyun Wei, Chao Zhang, and Hongyang Zhang.
\newblock {EAGLE}: Speculative sampling requires rethinking feature uncertainty.
\newblock \emph{arXiv preprint arXiv:2401.15077}, 2024.

\bibitem[Li et~al.(2025)Li, Wei, Zhang, and Zhang]{li2026eagle}
Yuhui Li, Fangyun Wei, Chao Zhang, and Hongyang Zhang.
\newblock {EAGLE-3}: Scaling up inference acceleration of large language models via training-time test.
\newblock \emph{Advances in Neural Information Processing Systems}, 38:\penalty0 136737--136756, 2025.

\bibitem[Li et~al.(2026)Li, Gao, Zhao, Tan, Hui, Liu, Shi, Lu, Zhao, Guo, et~al.]{li2026multimodal}
Yantao Li, Huanlin Gao, Fang Zhao, Chao Tan, Qiang Hui, Shuting Liu, Fuyuan Shi, Ting Lu, Shaoan Zhao, Xueqiang Guo, et~al.
\newblock Is multimodal speculative decoding ready for diffusion-based parallel drafting? a survey and empirical diagnosis.
\newblock \emph{arXiv preprint arXiv:2608.20743}, 2026.

\bibitem[Liang et~al.(2026)Liang, Chen, Mo, Wang, Li, Ma, and Luk]{liang2026acceptmoe}
Shuang Liang, Hao~Mark Chen, Zhiwen Mo, Qianzhou Wang, Guoyu Li, Lingxiao Ma, and Wayne Luk.
\newblock {AcceptMoE}: Commitment-weighted self-sizing verifier expert sets for efficient {MoE} speculative decoding.
\newblock \emph{arXiv preprint arXiv:2608.02989}, 2026.

\bibitem[Lin et~al.(2025)Lin, Lin, Zeng, and Ji]{lin2025speculative}
Luxi Lin, Zhihang Lin, Zhanpeng Zeng, and Rongrong Ji.
\newblock Speculative decoding reimagined for multimodal large language models.
\newblock \emph{arXiv preprint arXiv:2505.14260}, 2025.

\bibitem[Liu et~al.(2024)Liu, Feng, Xue, Wang, Wu, Lu, Zhao, Deng, Zhang, Ruan, et~al.]{liu2024deepseek}
Aixin Liu, Bei Feng, Bing Xue, Bingxuan Wang, Bochao Wu, Chengda Lu, Chenggang Zhao, Chengqi Deng, Chenyu Zhang, Chong Ruan, et~al.
\newblock {DeepSeek-V3} technical report.
\newblock \emph{arXiv preprint arXiv:2412.19437}, 2024.

\bibitem[Liu et~al.(2023)Liu, Li, Wu, and Lee]{liu2023visual}
Haotian Liu, Chunyuan Li, Qingyang Wu, and Yong~Jae Lee.
\newblock Visual instruction tuning.
\newblock \emph{Advances in neural information processing systems}, 36:\penalty0 34892--34916, 2023.

\bibitem[Liu et~al.(2026)Liu, Yu, Park, Stoica, and Cheung]{liu2026speculative}
Xiaoxuan Liu, Jiaxiang Yu, Jongseok Park, Ion Stoica, and Alvin Cheung.
\newblock Speculative decoding: Performance or illusion?
\newblock \emph{Proceedings of Machine Learning and Systems}, 8:\penalty0 1719--1741, 2026.

\bibitem[Long et~al.(2026)Long, Zheng, Zhou, Nie, Ma, Pang, Wang, Ding, Wen, Yu, et~al.]{long2026does}
Yongchao Long, Chunrui Zheng, Yuxuan Zhou, Guangkun Nie, Tian-Chi Ma, Chao Pang, Shuohuan Wang, Yuchen Ding, Xianbin Wen, Dianhai Yu, et~al.
\newblock When does better acceptance pay? a controlled study of speculative decoding.
\newblock \emph{arXiv preprint arXiv:2610.24993}, 2026.

\bibitem[Ma et~al.(2026)Ma, Afzal, Eitzinger, Koestler, and Wellein]{ma2026only}
Bole Ma, Ayesha Afzal, Jan Eitzinger, Harald Koestler, and Gerhard Wellein.
\newblock Only accepted tokens count: An energy accounting of speculative decoding under latency targets.
\newblock \emph{arXiv preprint arXiv:2610.40287}, 2026.

\bibitem[McDanel et~al.(2026)McDanel, Li, Surineni, and Khaitan]{mcdanel2026moe}
Bradley McDanel, Steven Li, Sruthikesh Surineni, and Harshit Khaitan.
\newblock {MoE-Spec}: Expert budgeting for efficient speculative decoding.
\newblock \emph{arXiv preprint arXiv:2602.16052}, 2026.

\bibitem[Meng(2026)]{meng2026speculative}
Zhiming Meng.
\newblock Speculative acceptance does not decay with position: A full-length diagnostic on long chain-of-thought with independent drafts.
\newblock \emph{arXiv preprint arXiv:2610.30644}, 2026.

\bibitem[Nie et~al.(2026{\natexlab{a}})Nie, Gao, Liang, Yu, Wang, Sun, and Liu]{nie2026seeing}
Hong Nie, Zhangchi Gao, Yuqian Liang, Jun Yu, Bo Wang, Jianqing Sun, and Shengping Liu.
\newblock Seeing what matters, verifying what pays: Load-adaptive speculative decoding for vision-language models.
\newblock \emph{arXiv preprint arXiv:2611.01617}, 2026{\natexlab{a}}.

\bibitem[Nie et~al.(2026{\natexlab{b}})Nie, Gao, Yu, Wang, Sun, and Liu]{nie2026d3treelearningpruneblockdiffusion}
Hong Nie, Zhangchi Gao, Jun Yu, Bo Wang, Jianqing Sun, and Shengping Liu.
\newblock {D3Tree}: Learning to prune block-diffusion draft trees for efficient verification.
\newblock \emph{arXiv preprint arXiv:2611.11371}, 2026{\natexlab{b}}.

\bibitem[Nishu et~al.(2026)Nishu, Kim, Chilkunda, Horton, Kundu, Samragh, Hannah, Sekhavat, Bhendawade, Ciosici, et~al.]{nishu2026efficient}
Kumari Nishu, Han-Byul Kim, Santosh Chilkunda, Maxwell Horton, Arnav Kundu, Mohammad Samragh, Lauren Hannah, Mohammad Sekhavat, Nikhil Bhendawade, Manuel Ciosici, et~al.
\newblock Efficient mixture-of-experts with speculative decoding via expert coactivation.
\newblock \emph{arXiv preprint arXiv:2609.22471}, 2026.

\bibitem[Pan et~al.(2026)Pan, Tao, Wang, Zhao, Wang, and Zhang]{pan2026making}
Lehan Pan, Ziyang Tao, Xiao Wang, Zhimeng Zhao, Meng Wang, and Yanyong Zhang.
\newblock Making every verified token count: Adaptive verification for {MoE} speculative decoding.
\newblock In \emph{Findings of the Association for Computational Linguistics: EMNLP 2026}, pages 8025--8040, 2026.

\bibitem[Pope et~al.(2023)Pope, Douglas, Chowdhery, Devlin, Bradbury, Heek, Xiao, Agrawal, and Dean]{pope2023efficiently}
Reiner Pope, Sholto Douglas, Aakanksha Chowdhery, Jacob Devlin, James Bradbury, Jonathan Heek, Kefan Xiao, Shivani Agrawal, and Jeff Dean.
\newblock Efficiently scaling transformer inference.
\newblock \emph{Proceedings of machine learning and systems}, 5:\penalty0 606--624, 2023.

\bibitem[Rajbhandari et~al.(2022)Rajbhandari, Li, Yao, Zhang, Aminabadi, Awan, Rasley, and He]{rajbhandari2022deepspeed}
Samyam Rajbhandari, Conglong Li, Zhewei Yao, Minjia Zhang, Reza~Yazdani Aminabadi, Ammar~Ahmad Awan, Jeff Rasley, and Yuxiong He.
\newblock {DeepSpeed-MoE}: Advancing mixture-of-experts inference and training to power next-generation {AI} scale.
\newblock In \emph{International conference on machine learning}, pages 18332--18346. PMLR, 2022.

\bibitem[Ranjan et~al.(2026)Ranjan, Teru, Venkitesh, and Locatelli]{ranjan2026speculative}
Ekagra Ranjan, Komal~K Teru, Bharat Venkitesh, and Acyr Locatelli.
\newblock Why speculative decoding works better than predicted on sparse {MoE} models.
\newblock \emph{arXiv preprint arXiv:2610.38981}, 2026.

\bibitem[Saxena et~al.(2025)Saxena, Tsai, Taneja, Jaleel, and Qureshi]{saxena2025utility}
Anish Saxena, Po-An Tsai, Hritvik Taneja, Aamer Jaleel, and Moinuddin Qureshi.
\newblock Utility-driven speculative decoding for mixture-of-experts.
\newblock \emph{arXiv preprint arXiv:2506.20675}, 2025.

\bibitem[Shams(2026)]{shams2026paging}
Musa Shams.
\newblock Paging the experts: A reproducible characterization of flash-backed {MoE} inference on {iPhone}.
\newblock \emph{arXiv preprint arXiv:2609.29032}, 2026.

\bibitem[Shazeer et~al.(2017)Shazeer, Mirhoseini, Maziarz, Davis, Le, Hinton, and Dean]{shazeer2017outrageously}
Noam Shazeer, Azalia Mirhoseini, Krzysztof Maziarz, Andy Davis, Quoc Le, Geoffrey Hinton, and Jeff Dean.
\newblock Outrageously large neural networks: The sparsely-gated mixture-of-experts layer.
\newblock \emph{arXiv preprint arXiv:1701.06538}, 2017.

\bibitem[Shen et~al.(2026)Shen, Wang, Zhang, Hsieh, Han, Wan, Zhang, Zhang, Xiong, Liu, et~al.]{shen2026mmspec}
Hui Shen, Xin Wang, Ping Zhang, Yunta Hsieh, Qi Han, Zhongwei Wan, Ziheng Zhang, Jingxuan Zhang, Jing Xiong, Ziyuan Liu, et~al.
\newblock {MMSpec}: Benchmarking speculative decoding for vision-language models.
\newblock \emph{arXiv preprint arXiv:2603.14989}, 2026.

\bibitem[Vo et~al.(2026)Vo, Nguyen, Srey, Tuan, and Nguyen]{vo2026tiger}
Quynh Vo, Cong-Duy Nguyen, Ponhvoan Srey, Luu~Anh Tuan, and Thong Nguyen.
\newblock {TIGER}: Text-conditioned visual gated routing with acceptance alignment for multimodal speculative decoding.
\newblock \emph{arXiv preprint arXiv:2607.11131}, 2026.

\bibitem[Wang et~al.(2026{\natexlab{a}})Wang, Xu, Gu, and Zhang]{wang2026acceptance}
Chiatzen Wang, Bill Xu, Haochen Gu, and Hongyang Zhang.
\newblock Acceptance is not speed: Length inflation in training-free lossy speculative decoding.
\newblock \emph{arXiv preprint arXiv:2610.23818}, 2026{\natexlab{a}}.

\bibitem[Wang et~al.(2026{\natexlab{b}})Wang, Zhang, Liu, and Li]{wang2026hybridspec}
Haiyu Wang, Sai~Qian Zhang, Zechun Liu, and Steven Li.
\newblock {HybridSpec}: Throughput-aware speculative decoding for hybrid {GDN-MoE} models.
\newblock \emph{arXiv preprint arXiv:2611.04055}, 2026{\natexlab{b}}.

\bibitem[Wang and Zhou(2026)]{wang2026smart}
Lifu Wang and Pan Zhou.
\newblock {SMART}: When is it actually worth expanding a speculative tree?
\newblock In \emph{European Conference on Computer Vision}, pages 228--244. Springer, 2026.

\bibitem[Wang et~al.(2027)Wang, Hou, Xia, Wang, Zhang, Tang, Liu, and Li]{wang2027specter}
Wenfeng Wang, Xiaofeng Hou, Xinfeng Xia, Xinkai Wang, Mingxuan Zhang, Peng Tang, Jiacheng Liu, and Chao Li.
\newblock {Specter}: Fast {MoE} inference via quantization-enabled multi-step speculative offloading.
\newblock In \emph{Proceedings of the 32nd ACM International Conference on Architectural Support for Programming Languages and Operating Systems, Volume 1}, pages 921--938, 2027.

\bibitem[Wang et~al.(2025)Wang, Zhang, Zhou, Wang, Zhou, Jiang, Cai, Huan, Gu, Zhong, et~al.]{wang2025accelerating}
Zhibin Wang, Zhonghui Zhang, Yuhang Zhou, Zibo Wang, Mo Zhou, Peng Jiang, Weilin Cai, Chengying Huan, Rong Gu, Sheng Zhong, et~al.
\newblock Accelerating mixture-of-experts inference by hiding offloading latency with speculative decoding.
\newblock \emph{arXiv preprint arXiv:2508.21706}, 2025.

\bibitem[Wu et~al.(2024)Wu, Chen, Pan, Liu, Liu, Dai, Gao, Ma, Wu, Wang, et~al.]{wu2024deepseek}
Zhiyu Wu, Xiaokang Chen, Zizheng Pan, Xingchao Liu, Wen Liu, Damai Dai, Huazuo Gao, Yiyang Ma, Chengyue Wu, Bingxuan Wang, et~al.
\newblock {DeepSeek-VL2}: Mixture-of-experts vision-language models for advanced multimodal understanding.
\newblock \emph{arXiv preprint arXiv:2412.10302}, 2024.

\bibitem[Xia et~al.(2024)Xia, Yang, Dong, Wang, Li, Ge, Liu, Li, and Sui]{xia2024unlocking}
Heming Xia, Zhe Yang, Qingxiu Dong, Peiyi Wang, Yongqi Li, Tao Ge, Tianyu Liu, Wenjie Li, and Zhifang Sui.
\newblock Unlocking efficiency in large language model inference: A comprehensive survey of speculative decoding.
\newblock In \emph{Findings of the Association for Computational Linguistics: ACL 2024}, 2024.

\bibitem[Xie et~al.(2026{\natexlab{a}})Xie, Liu, Huang, Ling, Dai, Zheng, and Hu]{xie2026less}
Jincheng Xie, Runheng Liu, Heyan Huang, Yawen Ling, Hanbin Dai, Yu Zheng, and Wen Hu.
\newblock Less experts, faster decoding: Cost-aware speculative decoding for mixture-of-experts.
\newblock \emph{arXiv preprint arXiv:2607.12696}, 2026{\natexlab{a}}.

\bibitem[Xie et~al.(2026{\natexlab{b}})Xie, Wang, Qiu, and Cheng]{xie2026hivis}
Zhinan Xie, Peisong Wang, Shuang Qiu, and Jian Cheng.
\newblock {HiViS}: Hiding visual tokens from the drafter for speculative decoding in vision-language models.
\newblock In \emph{Proceedings of the IEEE/CVF Conference on Computer Vision and Pattern Recognition}, pages 8952--8961, 2026{\natexlab{b}}.

\bibitem[Xue et~al.(2024)Xue, Fu, Lu, Mai, and Marina]{xue2024moe}
Leyang Xue, Yao Fu, Zhan Lu, Luo Mai, and Mahesh Marina.
\newblock {MoE-Infinity}: Efficient {MoE} inference on personal machines with sparsity-aware expert cache.
\newblock \emph{arXiv preprint arXiv:2401.14361}, 2024.

\bibitem[Yan et~al.(2025)Yan, Agarwal, and Venkataraman]{yan2025decoding}
Minghao Yan, Saurabh Agarwal, and Shivaram Venkataraman.
\newblock Decoding speculative decoding.
\newblock In \emph{Proceedings of the 2025 Conference of the Nations of the Americas Chapter of the Association for Computational Linguistics: Human Language Technologies (Volume 1: Long Papers)}, pages 6460--6473, 2025.

\bibitem[Yang et~al.(2025)Yang, Li, Yang, Zhang, Hui, Zheng, Yu, Gao, Huang, Lv, et~al.]{yang2025qwen3}
An Yang, Anfeng Li, Baosong Yang, Beichen Zhang, Binyuan Hui, Bo Zheng, Bowen Yu, Chang Gao, Chengen Huang, Chenxu Lv, et~al.
\newblock {Qwen3} technical report.
\newblock \emph{arXiv preprint arXiv:2505.09388}, 2025.

\bibitem[Yang et~al.(2026)Yang, Rao, and Chandra]{yang2026hawk}
Wenhan Yang, Anirudh Rao, and Ashwin Chandra.
\newblock {HAWK}: Rethinking multimodal drafting for speculative decoding.
\newblock \emph{arXiv preprint arXiv:2610.00623}, 2026.

\bibitem[Yemets et~al.(2026)Yemets, Yaroshevych, Muryn, Khomenko, Kryven, Kmet, Shamrai, and Hirna]{yemets2026evaluating}
Kyrylo Yemets, Andrii Yaroshevych, Victor Muryn, Ostap Khomenko, Pavlo Kryven, Maksym Kmet, Maksym Shamrai, and Mariya Hirna.
\newblock Evaluating the applicability of {LLM} inference optimizations on {Apple Silicon}.
\newblock \emph{arXiv preprint arXiv:2610.31479}, 2026.

\bibitem[Zhang et~al.(2025{\natexlab{a}})Zhang, Fan, Ma, Zheng, Huang, Cheng, Gudovskiy, Okuno, Nakata, Keutzer, and Zhang]{Zhang2024SparseVLMVT}
Yuan Zhang, Chun-Kai Fan, Jun-Peng Ma, Wen-Zhao Zheng, Tao Huang, Kuan Cheng, Denis Gudovskiy, Tomoyuki Okuno, Yohei Nakata, Kurt Keutzer, and Shang-Hang Zhang.
\newblock {SparseVLM}: Visual token sparsification for efficient vision-language model inference.
\newblock In \emph{International Conference on Machine Learning}, 2025{\natexlab{a}}.

\bibitem[Zhang et~al.(2025{\natexlab{b}})Zhang, Zhao, Han, Zhao, Xu, Cao, and Zhu]{zhang2025speculative}
Yudi Zhang, Weilin Zhao, Xu Han, Tiejun Zhao, Wang Xu, Hailong Cao, and Conghui Zhu.
\newblock Speculative decoding meets quantization: Compatibility evaluation and hierarchical framework design.
\newblock \emph{arXiv preprint arXiv:2505.22179}, 2025{\natexlab{b}}.

\bibitem[Zhu et~al.(2026)Zhu, Wu, Liu, Fu, Lin, and Wang]{zhu2026recap}
Hengjie Zhu, Dayan Wu, Xinze Liu, Peng Fu, Zheng Lin, and Weiping Wang.
\newblock {RECAP}: Context-aware prediction recycling with request-local and persistent memories for multimodal speculative decoding.
\newblock \emph{arXiv preprint arXiv:2611.05894}, 2026.

\bibitem[Zorel et~al.(2026)Zorel, Broeck, Grover, and Israel]{zorel2026speculative}
Aaron Zorel, Guy Van~den Broeck, Aditya Grover, and Daniel Israel.
\newblock Speculative diffusion is a tale of two tradeoffs.
\newblock \emph{arXiv preprint arXiv:2610.31819}, 2026.

\end{thebibliography}
}

\clearpage
\maketitlesupplementary
\appendix
\setcounter{tocdepth}{2}
\tableofcontents
\clearpage

\section{Experimental Setup and Measurement}
\label{sec:app-setup}

\subsection{Targets, drafters, and prompts}

The comparison in Sec.~\ref{sec:ceiling_moe} asks whether the MoE can reuse its weights across tokens as effectively as a dense target.
We compare Qwen3.6-35B-A3B with Qwen3.5-4B, which is close in active parameter count, and Qwen3.6-27B, which is close in total parameter count.
Table~\ref{tab:models} identifies the additional targets used to test whether a result holds for other architectures.
For an MoE layer, $E$ counts its routed experts, $k$ counts the experts selected per token, and the expert union $\mathcal{U}$ is the set of routed experts selected at that layer in one pass (Sec.~\ref{sec:prelim}).
The expert union size $|\mathcal{U}|$ counts distinct routed experts. All three counts exclude shared experts.

\begin{table}[tbp]
\centering
\caption{Six MoE and four dense targets. Each MoE entry lists the number of routed experts per layer ($E$) followed by the number selected per token ($k$).}
\label{tab:models}
\footnotesize
\setlength{\tabcolsep}{3pt}
\begin{tabular}{@{}l c l@{}}
\toprule
{Target} & {$E$ / $k$} & {Used in} \\
\midrule
Qwen3.6-35B-A3B   & 256/8 & Primary target \\
Qwen3.5-4B        & dense & Sec.~\ref{sec:ceiling} \\
Qwen3.6-27B       & dense & Secs.~\ref{sec:ceiling}, \ref{sec:real} \\
Qwen3-4B          & dense & Table~\ref{tab:ceiling-second} \\
Qwen3-32B         & dense & Table~\ref{tab:ceiling-second} \\
Mixtral-8x7B      & 8/2   & Table~\ref{tab:factors}, App.~\ref{sec:app-batch} \\
OLMoE-1B-7B       & 64/8  & Table~\ref{tab:factors}, App.~\ref{sec:app-batch} \\
DeepSeek-V2-Lite  & 64/6  & Table~\ref{tab:factors} \\
Qwen3-VL-30B-A3B  & 128/8 & Tables~\ref{tab:union-scale}, \ref{tab:methods-grid} \\
Qwen3-30B-A3B     & 128/8 & Apps.~\ref{sec:app-ceiling}, \ref{sec:app-resid},
                             \ref{sec:app-methods} \\
\bottomrule
\end{tabular}
\end{table}

To compare speculative decoding (SD) drafters in Sec.~\ref{sec:real_drafters}, we fix the target and vary how the draft is produced.
Multi-token prediction (MTP) uses the target's own prediction head.
MTP and EAGLE-3~\cite{li2026eagle} propose tokens sequentially.
DFlash~\cite{chen2026dflash} and DSpark~\cite{cheng2026dspark} propose several tokens in one pass.
The n-gram drafter copies a continuation previously seen in the context and needs no additional weights.
Following Sec.~\ref{sec:prelim_sd}, block length $n$ counts the tokens verified per sequence per round, including the previous output token.
A chain therefore contains $n-1$ draft tokens.
The tests of real drafters in Sec.~\ref{sec:real} use chains.
Some reimplemented methods in Sec.~\ref{sec:app-methods} instead verify a tree, which offers several possible continuations of the same prefix.

We use the same prompts when varying the drafter or target so that differences in acceptance length $\tau$ (mean output tokens per round, including the token supplied by the target) are measured on the same workload.
The default timing sets contain 60 text prompts from Spec-Bench~\cite{xia2024unlocking} and 60 image prompts from MMSpec~\cite{shen2026mmspec}, ten per task in each case.
Unless otherwise specified, we use greedy decoding, disable thinking, generate up to 256 output tokens, and process one sequence at a time.
Batch size $B$ counts sequences processed at a time.
Tables~\ref{tab:union} and~\ref{tab:union-scale} use the full benchmarks to estimate expert use across tasks.
Table~\ref{tab:config} distinguishes these measurements from the timing runs.

\subsection{Expert offloading and timing}

To vary the cost of loading expert weights at a fixed model size, we keep a fraction $R$ of the routed experts on the GPU and store the rest in host memory.
We offload the routed experts of entire layers.
When a pass selects an offloaded expert, its weights are copied to GPU memory for computation.
Attention, routers, and shared experts stay on the GPU. Default placement offloads the first layers.
Changing which layers are offloaded at the same $R$ lets us test the placement recommendation in Sec.~\ref{sec:reconcile_insights}.

Realized decoding speedup $S$ divides SD output throughput during decoding by ordinary decoding output throughput on the same build and deployment.
Our main measurements use a modified \texttt{llama.cpp} that can record verification passes, control which experts are selected, and fix the answer when measuring acceptance length.
Some routing and drafter measurements were collected on earlier revisions.
We compare paired measurements within each revision.
The second engine is vLLM~0.33 with asynchronous scheduling and CUDA graphs.
The seven-method comparison uses a separate build and machine as described in Sec.~\ref{sec:app-methods}. Most GPU experiments use 16-bit weights and fit the target on one GPU. The comparison on smaller GPUs and the single-socket CPU timings specify their own hardware settings.

For offloading experiments, we reserve the CPU socket attached to the GPU and run one job at a time on each PCIe host bridge.
Measured host-to-GPU bandwidth is $55.0$--$57.6$\,GB/s with pinned host memory and $21.8$--$23.5$\,GB/s with pageable memory.
These measurements describe the cost of loading expert weights on the tested machine.
For ideal speedup $C(n)=nT(1)/T(n)$, we use median ordinary decoding and verification times over 30 repetitions unless stated otherwise (Sec.~\ref{sec:prelim_ideal}).
When reporting variation across repeated runs, we give the largest $S$ minus the smallest $S$ at the same setting.
A bootstrap confidence interval over prompts measures variation across prompts. For paired comparisons, we resample each prompt together with its measurements under both conditions.

\begin{table*}[tbp]
\centering
\caption{Measurement settings. $B$ is batch size and $R$ is the fraction of routed experts on the GPU. In the Prompts column, text60 and mm60 denote the default sets of 60 text and 60 image prompts, respectively. Token limits apply to output tokens unless the row specifies the tokens in a pass. Rep.\ gives the number of timing repetitions where available. CI denotes a bootstrap confidence interval over prompts. In chain experiments, $n$ includes the previous output token.}
\label{tab:config}
\footnotesize
\setlength{\tabcolsep}{3pt}
\resizebox{\textwidth}{!}{\begin{tabular}{@{} l l l l l l l l @{}}
\toprule
{Result} & {Targets} & {Tool} & {$n$} & {$B$} & {$R$} & {Prompts, tokens} & {Rep.} \\
\midrule
Fig.~\ref{fig:bound}(a,c), Table~\ref{tab:ceiling-dense-moe} & Qwen3.6, 4B, 27B & \texttt{llama-bench} & 1--16 & 1 & 100\%, 0\% & random tokens & 30 \\
Fig.~\ref{fig:bound}(b), Table~\ref{tab:profile} & Qwen3.6, 4B, 27B & Nsight Compute & 1, 8 & 1 & 100\% & random tokens & 1 profile, 30 timings \\
Fig.~\ref{fig:bound}(d,e), Table~\ref{tab:factors} & Qwen3.6, Mixtral, OLMoE, DS-V2-Lite & \texttt{llama-bench} & 4--12 & 1 & 0--100\% & random tokens & 30 \\
Fig.~\ref{fig:expert-stat}, Table~\ref{tab:union} & Qwen3.6 & \texttt{llama.cpp} & 4--12 & 1, 4, 16 & 100\% & full Spec-Bench, full MMSpec, 512/turn & 1 \\
Table~\ref{tab:realized-factors} & Qwen3.6, MTP & \texttt{llama.cpp} & 4 & 1 & 0--100\% & text60, mm60, 256 & 3 \\
Fig.~\ref{fig:batch}(a), Fig.~\ref{fig:batch-arch} & Qwen3.6, OLMoE, Mixtral & \texttt{llama.cpp} & 4 & 1--128 & 100\%, 0\% & distinct per sequence & 3 (MTP) \\
Fig.~\ref{fig:batch}(b), Table~\ref{tab:serve} & Qwen3.6 & vLLM & 4, 8 & 1--64 & 100\% & $4B$ distinct prompts & 1 \\
Table~\ref{tab:drafters}, Fig.~\ref{fig:drafters} & Qwen3.6, 27B & \texttt{llama.cpp} & 4--16 & 1 & 100\% & text60, mm60, 256 & 3 \\
Table~\ref{tab:engines}, \ref{tab:engines-n} & Qwen3.6, 27B & both & 4--16 & 1 & 100\% & text60, mm60, 256 & 1 (+CI) \\
Fig.~\ref{fig:e2e}, Table~\ref{tab:e2e-full} & Qwen3.6, 27B & both & 4, 8 & 1 & 100\% & mm60 resized, $\le$1024 & 1 \\
Table~\ref{tab:realized-extra}, \ref{tab:quality} & Qwen3.6, 16 to 2 bits & \texttt{llama.cpp} & 4 & 1 & 100\% & text60, GSM8K & 3 (MTP) \\
Table~\ref{tab:m0} & Qwen3.6 & \texttt{llama.cpp} & 4, 8 & 1 & 100\% & text60, mm60, fixed answers & bootstrap \\
\midrule
\multicolumn{8}{@{}l}{\emph{Additional measurements}} \\
Table~\ref{tab:batch-vs-draft} & Qwen3.6 & \texttt{llama.cpp} & 1--16 & 1--16 & 100\% & text60, 256 & 1 \\
Table~\ref{tab:ceiling-second} & Qwen3-30B, 4B, 32B, Qwen3.6, 4B, 27B & \texttt{llama-bench} & 4--16 & 1 & 100\% & random tokens & 30 \\
Table~\ref{tab:union-scale} & Qwen3.6 (MTP), Qwen3-VL (EAGLE-3) & \texttt{llama.cpp} & 4--12 & 1 & 100\% & full Spec-Bench, full MMSpec, 256 & 1 (+CI) \\
Table~\ref{tab:placement} & Qwen3.6, MTP & \texttt{llama.cpp} & 4 & 1 & 90\%, 60\% & text60, 256 & 3 \\
Table~\ref{tab:realized-second} & Qwen3-30B, EAGLE-3 & \texttt{llama.cpp} & 4 & 1 & 0--100\% & text60, 256 & 3 \\
Table~\ref{tab:tasks} & Qwen3.6, MTP & \texttt{llama.cpp} & 4 & 1 & 100\% & text60, mm60, 256 & 3 \\
Table~\ref{tab:temp} & Qwen3.6, MTP & \texttt{llama.cpp} & 4 & 1 & 100\%, 0\% & text60, mm60, 256 & 1 \\
Table~\ref{tab:e2e-fit}, Fig.~\ref{fig:e2e-fit} & Qwen3.6, 27B & both & 4 & 1 & 100\% & mm60 resized, $\le$1024 & 1 \\
Table~\ref{tab:e2e-text} & Qwen3.6 & \texttt{llama.cpp} & 4 & 1 & 100\% & WikiText-2, mm60 resized, $\le$1024 & 1 \\
Table~\ref{tab:kernel} & one expert layer, 3 shapes & both & {--} & 1 & 100\% & synthetic, 1--16 per pass & median \\
Table~\ref{tab:cost-model} & Qwen3.6, MTP & \texttt{llama.cpp} & 4 & 1 & 0--90\% & text60, 256 & replay \\
Table~\ref{tab:batch-drafters} & Qwen3.6 & \texttt{llama.cpp} & 4, 8 & 1--64 & 100\%, 0\% & 64 distinct & 1 \\
Table~\ref{tab:methods-grid}, \ref{tab:methods-tree} & Qwen3-30B, Qwen3.6, Qwen3-VL & \texttt{llama.cpp}, separate fork & chain and tree & 1 & 100\%, 0\% & 70 text, 60 image, 64 & 1 \\
Table~\ref{tab:methods-build}, \ref{tab:methods-partial}, \ref{tab:methods-quality} & Qwen3.6, Qwen3-30B & \texttt{llama.cpp}, methods branch & 4, 8 & 1 & 0--100\% & text60, 256, GSM8K & 3 (+CI) \\
\bottomrule
\end{tabular}}
\end{table*}

\subsection{From verification time to realized decoding speedup}
\label{sec:app-factor}

To interpret the four factors in Table~\ref{tab:realized-factors}, we start with the costs in Sec.~\ref{sec:prelim_sd}.
In units of the time for one ordinary decoding step $T(1)$, $v(n)=T(n)/T(1)$ is verification cost, $d$ is drafting cost, $o$ is engine overhead, and $\kappa=v(n)+d+o$ is the mean cost per round.
Acceptance length $\tau$ is the mean number of output tokens per round including the token supplied by the target.
The ideal speedup is $C(n)=n/v(n)$. Under perfect expert reuse, all tokens in a pass select the same $k$ experts at each layer and the ideal speedup is $C_k$.
At a given $n$, the product
\begin{equation*}
\begin{aligned}
 C_k \cdot \frac{C(n)}{C_k} \cdot \frac{\tau}{n}
     \cdot \frac{v(n)+o}{\kappa}\cdot\frac{v(n)}{v(n)+o}
 &= \frac{\tau}{\kappa}=S
\end{aligned}
\end{equation*}
follows by cancellation. The four ratios following $C_k$ are the additional-experts factor $C(n)/C_k$, the acceptance factor $\tau/n$, the drafting factor $(v(n)+o)/\kappa$, and the engine overhead factor $v(n)/(v(n)+o)$. For a factor of value $f$, its percentage share of the gap is $-100\log f/\log(C_k/S)$ when $C_k>S$. The shares sum to $100\%$ before rounding. In Table~\ref{tab:realized-factors} all four factors are at most one. In particular, whether perfect expert reuse reduces verification time is an empirical comparison. Assigning drafting cost before engine overhead gives the convention in the main table. Reversing their order moves at most four percentage points between these two shares in the measured settings.

\paragraph{Replaying verification.}
To measure the cost of accessing additional experts on the tokens a drafter actually proposes, we record each verification pass, including rejected draft tokens.
We replay the same tokens at their original positions and context lengths, first with the model's own routing and then with perfect expert reuse.
These timings give $C(n)$ and $C_k$ on matched inputs.
Two replays differ by at most $0.2\%$.
On the primary target with all experts on the GPU and $n=4$, the replay gives $C_k=2.78$, compared with $2.73$ in the fixed-context benchmark.
On Qwen3-30B-A3B the corresponding values are $2.944$ and $2.79$.
We use the replay from the same experiment when attributing a gap.

\paragraph{Controlling expert selection.}
To test whether controlling the number of distinct experts reproduces the cost of the model's own routing, we also replay passes with the expert union size at each layer fixed to the value measured on generated text.
Each token still selects $k$ experts.
On the primary target with all experts on the GPU, the additional-experts factor is $0.914$ under the model's own routing and $0.919$ with the recorded profile.
We also vary the input tokens.
At $n=4$, ideal speedup is $2.42$ under the model's own routing on random tokens, $2.52$ with expert union sizes measured on generated text, and $2.73$ under perfect expert reuse ($C_k$).
The random-token runs isolate differences among settings in Sec.~\ref{sec:ceiling}.
The replays measure what happened during generation in Sec.~\ref{sec:real_speedup}.

\section{Ideal Speedup}
\label{sec:app-sec3}

\subsection{Expert reuse on MoE and dense targets}
\label{sec:app-ceiling}

To determine how much of the MoE--dense difference in Fig.~\ref{fig:bound}(a) remains under perfect expert reuse, we vary the expert union size at a fixed block length.
Table~\ref{tab:ceiling-dense-moe} holds the number of experts selected per token at $k$ and changes which experts the tokens share.
With all experts on the GPU at $n=8$, ideal speedup rises from $3.98$ to $4.78$ under perfect expert reuse, while the dense targets reach $6.27$ and $5.63$.
With all experts offloaded, the corresponding MoE values are $2.04$ and $7.46$.
The same change in routing therefore has a larger effect when the selected weights must be loaded from host memory.

\begin{table*}[tbp]
\centering
\caption{Ideal speedup in \texttt{llama.cpp}. The 4B and 27B dense targets approximately match the active and total parameter counts of the MoE. The MoE is measured on random tokens under the model's own routing, then at fixed fractions $|\mathcal{U}|/E$ of routed experts per layer. The first fixed fraction, $1/32$, gives perfect expert reuse ($|\mathcal{U}|=k$) and ideal speedup $C_k$. Dashes mark infeasible expert union sizes or dense targets outside the offloading experiment.}
\label{tab:ceiling-dense-moe}
\sisetup{table-format=2.2}
\begin{tabular*}{\textwidth}{@{\extracolsep{\fill}} c c S S S S S S S S @{}}
\toprule
& & \multicolumn{2}{c}{Dense} & \multicolumn{6}{c}{MoE} \\
\cmidrule(lr){3-4} \cmidrule(lr){5-10}
& & & & & \multicolumn{5}{c}{Fraction of routed experts selected, $|\mathcal{U}|/E$} \\
\cmidrule(lr){6-10}
& {$n$} & {4B} & {27B} & {Own routing}
& {$\tfrac{1}{32}$ ($k$)} & {$\tfrac{1}{16}$} & {$\tfrac{1}{8}$} & {$\tfrac{1}{4}$} & {$\tfrac{1}{2}$} \\
\midrule
\multirow{3}{*}{\emph{\shortstack{Experts\\on GPU}}}
& 4  & 3.47  & 2.99  & 2.42 & 2.73  & 2.61 & 2.38 & {-}  & {-}  \\
& 8  & 6.27  & 5.63  & 3.98 & 4.78  & 4.58 & 4.25 & 3.42 & {-}  \\
& 16 & 10.96 & 10.02 & 5.79 & 7.64  & 7.36 & 6.82 & 5.50 & 4.04 \\
\midrule
\multirow{3}{*}{\emph{\shortstack{Experts\\offloaded}}}
& 4  & {--}  & {--}  & 1.49 & 3.82  & 2.18 & 1.16 & {-}  & {-}  \\
& 8  & {--}  & {--}  & 2.04 & 7.46  & 4.31 & 2.31 & 1.20 & {-}  \\
& 16 & {--}  & {--}  & 2.88 & 14.23 & 8.38 & 4.54 & 2.38 & 1.23 \\
\bottomrule
\end{tabular*}
\end{table*}

A second model family tests whether the gap under perfect expert reuse is specific to Qwen3.6. We repeat the comparison on Qwen3-30B-A3B, Qwen3-4B, and Qwen3-32B in the same session (Table~\ref{tab:ceiling-second}).
At $n=8$, the MoE target reaches $61\%$ of the limit under perfect expert reuse, compared with $74\%$ and $69\%$ for the two dense targets.
At $n=16$ the corresponding values are $47\%$, $64\%$, and $60\%$.
This check supports the direction of the comparison in \texttt{llama.cpp} for both model families.

\begin{table}[tbp]
\centering
\caption{Ideal speedup at three block lengths in two model families, measured in one session. $T(1)$ is the ordinary decoding time per step. MoE rows give $C(n)$ under the model's own routing on random tokens and $C_k$ under perfect expert reuse. Dense rows give $C(n)$.}
\label{tab:ceiling-second}
\footnotesize
\setlength{\tabcolsep}{3pt}
\resizebox{\linewidth}{!}{\begin{tabular}{@{}l S[table-format=2.2] l l l@{}}
\toprule
{Target} & {$T(1)$\,ms} & {$n=4$} & {$n=8$} & {$n=16$} \\
\midrule
\multicolumn{5}{@{}l}{\emph{Second family}} \\
\quad Qwen3-30B-A3B, own routing  & 5.71  & 2.22 & 3.50 & 4.89 \\
\quad Qwen3-30B-A3B, perfect expert reuse & 5.60 & 2.79 & 4.91 & 7.59 \\
\quad Qwen3-4B (dense)       & 4.91  & 3.19 & 5.90 & 10.26 \\
\quad Qwen3-32B (dense)      & 25.33 & 2.87 & 5.49 & 9.65 \\
\midrule
\multicolumn{5}{@{}l}{\emph{Primary family, same session}} \\
\quad Qwen3.6-35B-A3B, own routing & 5.94 & 2.42 & 3.97 & 5.80 \\
\quad Qwen3.6-35B-A3B, perfect expert reuse & 5.98 & 2.73 & 4.78 & 7.65 \\
\quad Qwen3.5-4B (dense)     & 5.66  & 3.46 & 6.26 & 10.97 \\
\quad Qwen3.6-27B (dense)    & 22.49 & 3.02 & 5.68 & 10.12 \\
\bottomrule
\end{tabular}}
\end{table}

\subsection{GPU time under perfect expert reuse}

To locate the remaining difference in Fig.~\ref{fig:bound}(b), we profile the change in time for each GPU operation between one and eight tokens with perfect expert reuse (Table~\ref{tab:profile}).
Nsight Compute runs the GPU kernels separately, so we compare increases within the profiler and check them against elapsed time.
The summed increases are $4.42$\,ms on the MoE and $1.63$\,ms on the 4B dense target.
Of the $2.79$\,ms difference, expert matrix multiplication accounts for $2.28$\,ms and routing for $0.44$\,ms.
These times describe the tested implementation.

\begin{table}[tbp]
\centering
\caption{Increase in GPU time in milliseconds from $n=1$ to $n=8$. All weights are on the GPU and the MoE uses perfect expert reuse. The Sum row adds the kernel times from Nsight Compute. Wall time is the independently measured change in elapsed time.}
\label{tab:profile}
\footnotesize
\sisetup{table-format=1.2}
\begin{tabular}{@{}l S S S[table-format=2.2]@{}}
\toprule
{Kernel group} & {MoE} & {Dense 4B} & {Dense 27B} \\
\midrule
Expert matrix multiplication   & 2.28 & {--} & {--} \\
Other matrix multiplication    & 0.92 & 0.88 & 8.60 \\
Routing (router, top-$k$)      & 0.44 & {--} & {--} \\
Gated DeltaNet                 & 0.17 & 0.14 & 0.30 \\
Attention                      & 0.09 & 0.09 & 0.14 \\
Other kernels                  & 0.53 & 0.52 & 1.11 \\
\midrule
Sum                            & 4.42 & 1.63 & 10.15 \\
Wall time                      & 4.00 & 1.57 & 9.38 \\
\bottomrule
\end{tabular}
\end{table}

To test how much that result depends on the expert kernel, we measure a single layer with the same expert matrix dimensions and the same number of tokens on both engines (Table~\ref{tab:kernel}).
From one to sixteen tokens, the time for the Qwen3.6 expert multiplication grows by a factor of $3.32$ in \texttt{llama.cpp} and $1.35$ in vLLM. A dense multiplication of the same shape grows by $1.63$.
The single-layer test isolates the implementation of this operation.
It cannot by itself give the speedup of a full target.

\begin{table}[tbp]
\centering
\caption{Median time in microseconds for one 16-bit layer with perfect expert reuse. The expert kernels are \texttt{mul\_mat\_id} in \texttt{llama.cpp} and \texttt{fused\_experts} in vLLM. The dense row uses the same matrix dimensions. Parentheses give the expert intermediate dimension. The last column gives the ratio of the times at sixteen tokens and one token.}
\label{tab:kernel}
\footnotesize
\setlength{\tabcolsep}{3pt}
\resizebox{\linewidth}{!}{\begin{tabular}{@{}l l S[table-format=3.1] S[table-format=3.1] S[table-format=3.1] S[table-format=3.1] S[table-format=1.2]@{}}
\toprule
& & \multicolumn{4}{c}{Tokens in the pass} & \\
\cmidrule(lr){3-6}
{Shape} & {Kernel} & {1} & {4} & {8} & {16} & {$16/1$} \\
\midrule
\multirow{3}{*}{Qwen3.6 ($512$)}
 & \texttt{mul\_mat\_id}   & 40.6 & 74.4 & 90.3 & 134.7 & 3.32 \\
 & dense, same shape       & 26.4 & 35.6 & 36.9 & 43.1  & 1.63 \\
 & \texttt{fused\_experts} & 29.9 & 58.5 & 102.0 & 40.4 & 1.35 \\
\midrule
\multirow{2}{*}{OLMoE ($1024$)}
 & \texttt{mul\_mat\_id}   & 54.2 & 76.7 & 98.3 & 149.8 & 2.77 \\
 & \texttt{fused\_experts} & 53.4 & 62.1 & 62.5 & 63.6  & 1.19 \\
\midrule
\multirow{2}{*}{Mixtral ($14336$)}
 & \texttt{mul\_mat\_id}   & 248.7 & 386.9 & 592.2 & 995.1 & 4.00 \\
 & \texttt{fused\_experts} & 222.5 & 237.1 & 232.9 & 260.2 & 1.17 \\
\bottomrule
\end{tabular}}
\end{table}

\subsection{Offloading, weight precision, context length, and hardware}
\label{sec:app-sweep}

To test when reusing experts changes ideal speedup in Sec.~\ref{sec:ceiling_factors}, we vary one setting at a time and repeat both routing measurements at each block length (Table~\ref{tab:factors}).
At $n=8$, moving from all experts on the GPU to all experts offloaded raises $C_k$ from $4.79$ to $7.48$ and lowers $C(n)$ under the model's own routing from $3.98$ to $2.03$.
With perfect expert reuse, the same offloaded expert weights are loaded once for the block.
Under the model's own routing, additional selected experts require additional weights.

\begin{table}[tbp]
\centering
\caption{Ideal speedup at block lengths $n=4,8,12$ under the model's own routing on random tokens ($C(n)$) and under perfect expert reuse ($C_k$). Each group varies one setting from its reference measurement. The default is Qwen3.6-35B-A3B with 16-bit weights, all experts on the GPU, and a short context. Architecture entries list $E$ followed by $k$.}
\label{tab:factors}
\footnotesize
\setlength{\tabcolsep}{2.4pt}
\sisetup{table-format=1.2}
\begin{tabular}{@{}l S S S S S S[table-format=2.2]@{}}
\toprule
 & \multicolumn{3}{c}{$C(n)$} & \multicolumn{3}{c}{$C_k$} \\
\cmidrule(lr){2-4} \cmidrule(lr){5-7}
{Setting} & {4} & {8} & {12} & {4} & {8} & {12} \\
\midrule
\multicolumn{7}{@{}l}{\emph{MoE architecture} ($E$ / $k$)} \\
\quad Mixtral-8x7B (8/2)            & 1.67 & 2.48 & 2.94 & 2.58 & 3.65 & 4.14 \\
\quad OLMoE-1B-7B (64/8)               & 2.12 & 3.39 & 4.22 & 2.66 & 4.59 & 6.10 \\
\quad DeepSeek-V2-Lite (64/6)       & 2.69 & 4.23 & 5.14 & 3.38 & 5.71 & 7.71 \\
\quad Qwen3.6-35B-A3B (256/8)       & 2.42 & 3.98 & 4.84 & 2.73 & 4.79 & 6.18 \\
\midrule
\multicolumn{7}{@{}l}{\emph{Experts on GPU} $R$} \\
\quad $100\%$ (all on GPU)          & 2.42 & 3.98 & 4.84 & 2.73 & 4.79 & 6.18 \\
\quad $90\%$                        & 1.80 & 2.49 & 2.95 & 3.16 & 5.76 & 7.75 \\
\quad $80\%$                        & 1.64 & 2.25 & 2.68 & 3.37 & 6.29 & 8.67 \\
\quad $60\%$                        & 1.56 & 2.12 & 2.59 & 3.60 & 6.85 & 9.68 \\
\quad $20\%$                        & 1.45 & 2.07 & 2.54 & 3.79 & 7.36 & 10.63 \\
\quad $0\%$ (all offloaded)         & 1.48 & 2.03 & 2.49 & 3.83 & 7.48 & 10.86 \\
\midrule
\multicolumn{7}{@{}l}{\emph{Context length} (tokens)} \\
\quad $512$                         & 2.48 & 4.07 & 4.94 & 2.71 & 4.75 & 6.12 \\
\quad $4$k                          & 2.47 & 4.05 & 4.90 & 2.72 & 4.75 & 6.10 \\
\quad $16$k                         & 2.49 & 4.04 & 4.85 & 2.74 & 4.76 & 6.03 \\
\midrule
\multicolumn{7}{@{}l}{\emph{Weight precision}} \\
\quad 16-bit                        & 2.42 & 3.98 & 4.84 & 2.73 & 4.79 & 6.18 \\
\quad 8-bit                         & 2.81 & 3.86 & 4.50 & 2.86 & 3.93 & 5.68 \\
\quad 4-bit                         & 2.77 & 3.85 & 3.98 & 2.80 & 3.85 & 4.98 \\
\quad 2-bit                         & 2.77 & 3.80 & 4.04 & 2.78 & 3.76 & 4.82 \\
\midrule
\multicolumn{7}{@{}l}{\emph{Hardware}} \\
\quad GPU                           & 2.42 & 3.98 & 4.84 & 2.73 & 4.79 & 6.18 \\
\quad CPU, 1 socket                 & 3.07 & 5.23 & 6.67 & 3.65 & 6.81 & 9.06 \\
\bottomrule
\end{tabular}
\end{table}

To check the scope of the short-block result in Fig.~\ref{fig:bound}(e), we compare the two routing settings as both weight precision and block length change.
At $n=4$ with 8-, 4-, or 2-bit weights, the relative difference in ideal speedup is below $2\%$.
At $n=12$ all three formats show a larger difference.
The quantized \texttt{llama.cpp} path used for up to eight tokens processes tokens individually.
The measured benefit of reuse therefore depends on which kernel the engine selects for the block length.

A longer context increases the time to decode one token, which also changes the baseline for ideal speedup. We repeat the timings at fixed weight precision to measure both effects within each model.
In the 512-to-16k context sweep, Qwen3.6-35B-A3B gives $C(8)$ between $4.04$ and $4.07$ under its own routing.
In a separate ten-repetition sweep from an empty context to 128k, the same target gives $3.95$ and $3.90$ at the two endpoints, even as $T(1)$ rises from $5.93$ to $7.00$\,ms.
Table~\ref{tab:factors} also gives the single-socket CPU result and the architecture comparisons.
Each ideal speedup uses the ordinary decoding time in its own setting.

To check whether the routing effect is similar across MoE architectures, we compare the four targets in the first group of Table~\ref{tab:factors} at $n=8$. Perfect expert reuse raises ideal speedup from $2.48$ to $3.65$ on Mixtral and from $4.23$ to $5.71$ on DeepSeek-V2-Lite. These models differ in their expert sizes and counts, so the comparison measures their combined effect. On the primary target, changing hardware increases ideal speedup under the model's own routing from $3.98$ on the GPU to $5.23$ on a single CPU socket. This last ratio compares SD with ordinary decoding on each device. It does not compare the devices' absolute throughput.

\section{Realized Speedup}
\label{sec:app-sec4}
\subsection{Expert use during generation}
\label{sec:app-union}

To interpret Fig.~\ref{fig:expert-stat}, we compare variation in expert use across tasks with variation between text and image prompts.
We first count distinct experts over windows of $n$ consecutive output tokens.
We use all turns in 480 Spec-Bench and 600 MMSpec conversations, allow up to 512 output tokens per turn (2048 with thinking enabled), and average the six task means equally within each modality.
On text, increasing $n$ from four to eight raises the mean expert union size from $2.64k$ to $4.25k$, or about three additional experts per layer for each additional token (Table~\ref{tab:union}).

\begin{table}[tbp]
\centering
\caption{Mean expert union size divided by $k$ over consecutive output tokens on Qwen3.6-35B-A3B. Default settings are $B=1$, 16-bit weights, greedy decoding, and thinking disabled. Thinking and batch-size rows use text prompts. At $B>1$ the union covers all sequences in the pass. Task abbreviations denote question answering (QA), retrieval-augmented generation (RAG), and visual question answering (VQA).}
\label{tab:union}
\sisetup{table-format=2.2}
\begin{tabular}{@{}l *{3}{S}@{}}
\toprule
& \multicolumn{3}{c}{$|\mathcal{U}|/k$ at $n$} \\
\cmidrule(lr){2-4}
{Setting} & {4} & {8} & {12} \\
\midrule
\multicolumn{4}{@{}l}{\emph{Modality} \quad\footnotesize(reference rows)} \\
\quad Text-to-text    & 2.64 & 4.25 & 5.55 \\
\quad Image-to-text   & 2.59 & 4.15 & 5.38 \\
\midrule
\multicolumn{4}{@{}l}{\emph{Text-to-text task} \quad\footnotesize(Spec-Bench)} \\
\quad Dialogue        & 2.66 & 4.27 & 5.56 \\
\quad Translation     & 2.53 & 4.01 & 5.20 \\
\quad Summarization   & 2.59 & 4.14 & 5.37 \\
\quad QA              & 2.53 & 4.03 & 5.24 \\
\quad Math            & 2.85 & 4.72 & 6.23 \\
\quad RAG             & 2.68 & 4.34 & 5.68 \\
\midrule
\multicolumn{4}{@{}l}{\emph{Image-to-text task} \quad\footnotesize(MMSpec)} \\
\quad Captioning      & 2.47 & 3.87 & 4.96 \\
\quad General VQA     & 2.57 & 4.08 & 5.25 \\
\quad Text VQA        & 2.58 & 4.11 & 5.31 \\
\quad Chart           & 2.72 & 4.44 & 5.81 \\
\quad Complex reasoning & 2.68 & 4.34 & 5.65 \\
\quad Multi-turn      & 2.56 & 4.08 & 5.27 \\
\midrule
\multicolumn{4}{@{}l}{\emph{Thinking}} \\
\quad On              & 2.74 & 4.48 & 5.88 \\
\midrule
\multicolumn{4}{@{}l}{\emph{Batch size}} \\
\quad $B{=}4$         & 8.52  & 12.27 & 14.70 \\
\quad $B{=}16$        & 17.67 & 21.62 & 23.71 \\
\bottomrule
\end{tabular}
\end{table}

A window of consecutive output tokens omits draft tokens that the target rejected. To check whether that changes the measured expert union size, we also count experts in actual verification passes.
Table~\ref{tab:union-scale} uses the first turn and up to 256 output tokens with MTP on Qwen3.6-35B-A3B and EAGLE-3 on Qwen3-VL-30B-A3B.
At $n=8$ the mean expert union size is $3.1\%$ smaller on image tasks than on text tasks for the primary target, while the spread across all twelve tasks is $21.5\%$.
On matched recorded runs at $n=4$ and $8$, mean expert union size was $0.6$--$1.5\%$ smaller in verification passes than in windows of consecutive output tokens.
The two full-benchmark tables also differ in turns and output length, so their difference does not measure the effect of rejected tokens alone.

\begin{table}[tbp]
\centering
\caption{Mean expert union size divided by $k$ in verification passes at $B=1$. The Text and Image means each give equal weight to six tasks. Image/text divides the image mean by the text mean. Square brackets give the 95\% bootstrap confidence interval for this ratio, from 2,000 resamples of prompts within each task. Task spread is the percentage by which the largest of the twelve task means exceeds the smallest.}
\label{tab:union-scale}
\footnotesize
\setlength{\tabcolsep}{2.5pt}
\resizebox{\linewidth}{!}{\begin{tabular}{@{}l c l l l c@{}}
\toprule
{Target} & {$n$} & {Text $|\mathcal{U}|/k$} & {Image $|\mathcal{U}|/k$} & {Image\,/\,text} & {Task spread} \\
\midrule
\multirow{3}{*}{Qwen3.6-35B-A3B}
 & 4  & 2.640 & 2.586 & 0.980 [0.976,\,0.984] & 15.4\% \\
 & 8  & 4.281 & 4.148 & 0.969 [0.963,\,0.974] & 21.5\% \\
 & 12 & 5.617 & 5.367 & 0.955 [0.950,\,0.962] & 24.3\% \\
\midrule
\multirow{3}{*}{Qwen3-VL-30B-A3B}
 & 4  & 2.492 & 2.471 & 0.992 [0.988,\,0.996] & 15.6\% \\
 & 8  & 3.775 & 3.680 & 0.975 [0.970,\,0.980] & 23.8\% \\
 & 12 & 4.633 & 4.517 & 0.975 [0.970,\,0.980] & 25.3\% \\
\bottomrule
\end{tabular}}
\end{table}

\subsection{Drafter and block length}

To test whether higher acceptance length makes a longer block worthwhile, we measure $\tau$, $d$, and $S$ with four drafters under the same settings as Sec.~\ref{sec:real_drafters}.
With MTP on text, moving from four to eight verified tokens raises $\tau$ by about one on both targets.
On the MoE, $\kappa$ rises from $2.26$ to $3.31$ ordinary decoding steps.
The same change on the dense target raises $\kappa$ from $1.57$ to $1.97$.
The extra output covers the added cost on the dense target only.
Table~\ref{tab:drafters} gives the measurements for the other drafters, including the cases where the effect of block length is small.

\begin{table*}[tbp]
\centering
\caption{Drafters and block lengths with all weights on the GPU. T and I denote text and image tasks. The speedup columns give realized decoding speedup $S$ for real drafters and ideal speedup for rows with $\tau=n$. The two ideal MoE rows use perfect expert reuse and per-layer expert union sizes measured on generated text, respectively. Drafting cost $d$ is measured at $n=4$. EAGLE-3 uses a text-only head, and DSpark supports blocks up to $n=8$. Across three runs at each setting, $S$ varies by at most $0.015$ on the MoE and $0.08$ on the dense target.}
\label{tab:drafters}
\sisetup{table-format=2.2}
\resizebox{\textwidth}{!}{\begin{tabular}{@{} l l S[table-format=1.2] *{9}{S} @{}}
\toprule
& & & \multicolumn{3}{c}{$n{=}4$} & \multicolumn{3}{c}{$n{=}8$}
& \multicolumn{3}{c}{$n{=}16$} \\
\cmidrule(lr){4-6} \cmidrule(lr){7-9} \cmidrule(lr){10-12}
& & & \multicolumn{2}{c}{$\tau$} & {Speedup} & \multicolumn{2}{c}{$\tau$} & {Speedup}
& \multicolumn{2}{c}{$\tau$} & {Speedup} \\
\cmidrule(lr){4-5} \cmidrule(lr){7-8} \cmidrule(lr){10-11}
{Drafter} & {Type} & {$d$}
& {T} & {I} & {T} & {T} & {I} & {T} & {T} & {I} & {T} \\
\midrule
\multicolumn{12}{@{}l}{\emph{MoE target} \quad\footnotesize(Qwen3.6-35B-A3B)} \\
\quad \emph{Perfect expert reuse ($C_k$)}  & {--} & {--} & 4 & 4 & 2.73 & 8 & 8 & 4.80 & 16 & 16 & 7.68 \\
\quad \emph{Measured expert union sizes} & {--} & {--} & 4 & 4 & 2.52 & 8 & 8 & 4.13 & 16 & 16 & 5.99 \\
\quad EAGLE-3      & sequential  & 0.20 & 2.58 & {--} & 1.32 & 3.11 & {--} & 1.17 & 3.20 & {--} & 0.80 \\
\quad DFlash       & single-pass & 0.26 & 2.91 & 2.50 & 1.44 & 3.64 & 2.83 & 1.45 & 3.80 & 2.86 & 1.11 \\
\quad DSpark       & single-pass & 0.23 & 2.80 & 2.50 & 1.43 & 2.96 & 2.48 & 1.18 & {--} & {--} & {--} \\
\quad MTP & sequential  & 0.47 & 3.06 & 2.89 & 1.36 & 4.06 & 3.52 & 1.23 & 4.34 & 3.63 & 0.80 \\
\midrule
\multicolumn{12}{@{}l}{\emph{Dense target} \quad\footnotesize(Qwen3.6-27B)} \\
\quad \emph{Dense ideal speedup}       & {--} & {--} & 4 & 4 & 3.00 & 8 & 8 & 5.63 & 16 & 16 & 10.03 \\
\quad EAGLE-3      & sequential  & 0.08 & 2.70 & {--} & 1.88 & 3.30 & {--} & 2.00 & 3.42 & {--} & 1.65 \\
\quad DFlash       & single-pass & 0.14 & 2.92 & 2.56 & 1.98 & 3.64 & 2.87 & 2.27 & 3.88 & 2.90 & 2.10 \\
\quad DSpark       & single-pass & 0.19 & 2.95 & 2.59 & 1.94 & 3.87 & 2.97 & 2.24 & {--} & {--} & {--} \\
\quad MTP & sequential  & 0.22 & 3.13 & 2.93 & 2.00 & 4.22 & 3.61 & 2.14 & 4.57 & 3.74 & 1.66 \\
\bottomrule
\end{tabular}}
\end{table*}

\begin{figure*}[tbp]
    \centering
    \includegraphics[width=\textwidth]{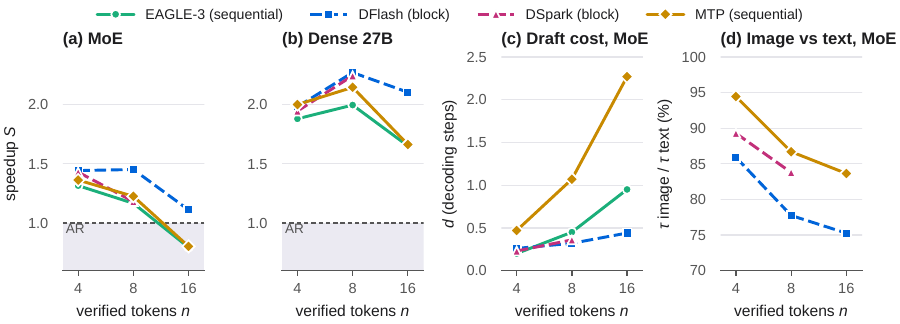}
    \caption{Drafter and block length in \texttt{llama.cpp}. Panels (a) and (b) show realized decoding speedup on text. Panel (c) gives drafting cost in ordinary decoding steps, and panel (d) gives acceptance length on image tasks divided by acceptance length on text tasks, as a percentage. In the legend, \emph{block} denotes a single-pass drafter. The line labeled AR denotes ordinary decoding ($S=1$).}
    \label{fig:drafters}
\end{figure*}

Drafting cost helps explain why drafters respond differently to block length. Figure~\ref{fig:drafters} shows how drafting cost and acceptance length change with block length.
A sequential drafter makes additional predictions as the block grows, whereas DFlash and DSpark produce a block in one pass.
Even with a single-pass drafter the target must verify the proposed tokens.
On the MoE, DFlash's realized decoding speedup stays near $1.45$ from $n=4$ to $8$ and falls to $1.11$ at $n=16$.

\subsection{Batch size and serving}
\label{sec:app-batch}

A pass over eight tokens can contain one sequence of eight tokens or eight sequences of one token. We compare these arrangements under the model's own routing to measure how much the sequence boundaries affect expert reuse.
Each sequence has a different prompt.
For this check alone we divide the time for $Bn$ ordinary single-sequence steps by the measured time for one pass, so both rows of a pair share a baseline.
For eight positions, eight independent sequences select $53.2$ experts per layer on average, compared with $34.5$ for eight consecutive tokens of one sequence (Table~\ref{tab:batch-vs-draft}).
This is why the fixed-batch experiments in Fig.~\ref{fig:batch}(a) use distinct prompts and measure ordinary decoding at the same $B$.

\begin{table}[tbp]
\centering
  \caption{Equal numbers of positions arranged across different prompts or within one sequence. The final column divides the time for $Bn$ ordinary decoding steps at $B=1$ by the measured time for one pass. $|\mathcal{U}|$ is the mean expert union size per layer. The common single-sequence baseline differs from the matched-batch baseline for $C(n)$ in Sec.~\ref{sec:prelim_ideal}.}
\label{tab:batch-vs-draft}
\sisetup{table-format=2.2}
\begin{tabular}{@{}S[table-format=2.0] S[table-format=2.0] S[table-format=2.0] S[table-format=2.1] S@{}}
  \toprule
  {$B$} & {$n$} & {$Bn$} & {$|\mathcal{U}|$} & {Time ratio} \\
  \midrule
   1 &  8 &  8 & 34.5 & 3.76 \\
   8 &  1 &  8 & 53.2 & 3.27 \\
  \midrule
   1 & 16 & 16 & 53.2 & 5.16 \\
  16 &  1 & 16 & 89.3 & 4.11 \\
  \bottomrule
\end{tabular}
\end{table}

\begin{figure*}[tbp]
  \centering
  \includegraphics[width=0.7\linewidth]{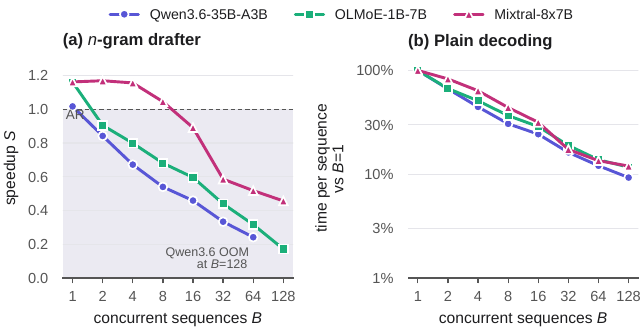}
  \caption{Batch size on three MoE targets with an n-gram drafter, $n=4$, distinct prompts, and all experts on the GPU. (a) Realized decoding speedup, with ordinary decoding (AR) at one. (b) The panel labeled \emph{plain decoding} divides ordinary decoding time for a batch by $B$ times that for one sequence.}
  \label{fig:batch-arch}
\end{figure*}

To see whether the batch-size trend in Fig.~\ref{fig:batch}(a) also occurs with other drafters and architectures, we repeat the sweep with distinct prompts in \texttt{llama.cpp}.
At $B=16$ with all experts on the GPU, $S$ is $1.476$ for MTP and $0.984$ for DFlash on Qwen3.6-35B-A3B (Table~\ref{tab:batch-drafters}).
With all experts offloaded, all three drafters in the table gain speedup between $B=1$ and $64$.
Using the same n-gram drafter on three architectures shows that it falls below ordinary decoding at large batches on each one, at different batch sizes (Fig.~\ref{fig:batch-arch}).

\begin{table}[tbp]
\centering
\caption{Fixed-batch decoding in \texttt{llama.cpp} on 64 distinct prompts. The ordinary decoding column gives output throughput in output tokens per second across the batch. The drafter columns give realized decoding speedup $S$ at the indicated block length $n$. OOM means the run exceeded GPU memory.}
\label{tab:batch-drafters}
\footnotesize
\setlength{\tabcolsep}{4pt}
\begin{tabular}{@{}S[table-format=2.0] S[table-format=4.1] S[table-format=1.3] S[table-format=1.3] S[table-format=1.3]@{}}
\toprule
{$B$} & {Ordinary decoding} & {DFlash, $8$} & {EAGLE-3, $4$} & {MTP, $4$} \\
\midrule
\multicolumn{5}{@{}l}{\emph{All experts on the GPU}} \\
1  & 167.8  & 1.433 & 1.299 & 1.372 \\
4  & 375.5  & 1.205 & 1.140 & 1.328 \\
16 & 680.3  & 0.984 & 1.285 & 1.476 \\
32 & 1019.1 & 0.540 & 1.086 & 1.264 \\
64 & 1359.9 & {OOM} & 0.655 & 0.771 \\
\midrule
\multicolumn{5}{@{}l}{\emph{All experts offloaded}} \\
1  & 21.5 & 0.952 & 1.043 & 1.231 \\
4  & 26.6 & 1.184 & 1.113 & 1.326 \\
16 & 36.6 & 1.832 & 1.477 & 1.748 \\
64 & 74.2 & 2.317 & 1.876 & 2.236 \\
\bottomrule
\end{tabular}
\end{table}

In vLLM serving, a request asks the model to generate one output sequence from one prompt. To measure output throughput as new requests enter the batch during generation, we queue $4B$ distinct requests.
The engine admits up to $B$ requests and replaces each finished request with the next queued one.
Figure~\ref{fig:batch}(b) and Table~\ref{tab:serve} compare aggregate output tokens per second with ordinary decoding at the same $B$, including prefill for every request.
On text at $B=64$, MTP reaches $1.50$ times ordinary decoding throughput and DFlash reaches $0.85$ times.
These throughput ratios include work outside the decoding rounds used to measure $S$.

\begin{table}[tbp]
\centering
\caption{Output throughput in vLLM relative to ordinary decoding at the same batch size $B$, on Qwen3.6-35B-A3B with all experts on the GPU. Throughput counts output tokens per second across all requests and includes time spent on prefill.}
\label{tab:serve}
\sisetup{table-format=1.2}
\begin{tabular}{@{}S[table-format=2.0] S S S S@{}}
\toprule
& \multicolumn{2}{c}{MTP, $n{=}4$} & \multicolumn{2}{c}{DFlash, $n{=}8$} \\
\cmidrule(lr){2-3} \cmidrule(lr){4-5}
{$B$} & {Text} & {Image} & {Text} & {Image} \\
\midrule
1  & 1.64 & 1.56 & 1.61 & 1.33 \\
4  & 1.40 & 1.20 & 1.42 & 1.23 \\
16 & 1.30 & 1.13 & 1.29 & 1.08 \\
64 & 1.50 & 1.21 & 0.85 & 0.76 \\
\bottomrule
\end{tabular}
\end{table}

\subsection{Matched measurements across engines}

Section~\ref{sec:real_engine} compares the same configurations across two engines. To isolate differences in execution, we hold the prompts, drafter weights, and decoding settings fixed.
We normalize the cost per round to each engine's own ordinary decoding step.
Figure~\ref{fig:tau-kappa}(b,c) uses the seven text configurations in Table~\ref{tab:engines}.
For MoE MTP at $n=4$, the engines produce $3.06$ and $3.08$ output tokens per round, respectively, while the rounds cost $2.26$ and $1.68$ ordinary decoding steps.
The engines thus have similar acceptance lengths but different costs per round.

\begin{table}[tbp]
\centering
\caption{Matched target, drafter, and block length across engines. All rows use text except the image row (I). Each $\kappa$ uses unrounded $\tau$ and $S$ and is measured in that engine's own ordinary decoding steps. On the MoE an ordinary decoding step takes $6.10$\,ms in \texttt{llama.cpp} and $4.37$\,ms in vLLM.}
\label{tab:engines}
\setlength{\tabcolsep}{3pt}
\sisetup{table-format=1.2}
\begin{tabular}{@{}l c S S S S S S@{}}
\toprule
& & \multicolumn{3}{c}{\texttt{llama.cpp}} & \multicolumn{3}{c}{vLLM} \\
\cmidrule(lr){3-5} \cmidrule(lr){6-8}
{Drafter} & {$n$} & {$\tau$} & {$S$} & {$\kappa$} & {$\tau$} & {$S$} & {$\kappa$} \\
\midrule
\multicolumn{8}{@{}l}{\emph{MoE target} \quad\footnotesize(Qwen3.6-35B-A3B)} \\
\quad MTP          & 4 & 3.06 & 1.36 & 2.26 & 3.08 & 1.84 & 1.68 \\
\quad MTP          & 8 & 4.06 & 1.23 & 3.31 & 4.08 & 1.61 & 2.53 \\
\quad EAGLE-3      & 4 & 2.58 & 1.32 & 1.96 & 2.70 & 1.76 & 1.53 \\
\quad DFlash       & 8 & 3.64 & 1.45 & 2.51 & 3.66 & 1.79 & 2.05 \\
\quad MTP (I)      & 4 & 2.89 & 1.29 & 2.24 & 2.95 & 1.79 & 1.65 \\
\midrule
\multicolumn{8}{@{}l}{\emph{Dense target} \quad\footnotesize(Qwen3.6-27B)} \\
\quad MTP          & 4 & 3.13 & 2.00 & 1.57 & 3.16 & 2.59 & 1.22 \\
\quad MTP          & 8 & 4.22 & 2.14 & 1.97 & 4.22 & 2.78 & 1.52 \\
\quad DFlash       & 8 & 3.64 & 2.27 & 1.60 & 3.70 & 3.03 & 1.22 \\
\bottomrule
\end{tabular}
\end{table}

To check whether the same conclusion applies to longer blocks, we compare $S$ at $n=4$, $8$, and $16$ (Table~\ref{tab:engines-n}).
With MTP, increasing $n$ from four to eight lowers realized decoding speedup on the MoE target and raises it on the dense target in both engines.
At $n=16$, MoE MTP falls below ordinary decoding in \texttt{llama.cpp} and remains faster than ordinary decoding in vLLM. The direction of the four-to-eight comparison carries across engines even though the point at which SD becomes slower changes.

\begin{table}[tbp]
\centering
\caption{Realized decoding speedup on text at three block lengths with matched weights, prompts, and decoding settings across engines.}
\label{tab:engines-n}
\setlength{\tabcolsep}{4pt}
\sisetup{table-format=1.2}
\begin{tabular}{@{}l S S S S S S@{}}
\toprule
& \multicolumn{3}{c}{\texttt{llama.cpp}, $n$} & \multicolumn{3}{c}{vLLM, $n$} \\
\cmidrule(lr){2-4} \cmidrule(lr){5-7}
{Drafter} & {4} & {8} & {16} & {4} & {8} & {16} \\
\midrule
\multicolumn{7}{@{}l}{\emph{MoE target} \quad\footnotesize(Qwen3.6-35B-A3B)} \\
\quad MTP      & 1.36 & 1.23 & 0.80 & 1.84 & 1.61 & 1.20 \\
\quad EAGLE-3  & 1.32 & 1.17 & 0.80 & 1.76 & 1.52 & 1.15 \\
\quad DFlash   & 1.44 & 1.45 & 1.11 & 1.78 & 1.79 & 1.64 \\
\midrule
\multicolumn{7}{@{}l}{\emph{Dense target} \quad\footnotesize(Qwen3.6-27B)} \\
\quad MTP      & 2.00 & 2.14 & 1.66 & 2.59 & 2.78 & 2.16 \\
\quad EAGLE-3  & 1.88 & 2.00 & 1.65 & 2.47 & 2.73 & 2.28 \\
\quad DFlash   & 1.98 & 2.27 & 2.10 & 2.52 & 3.03 & 2.97 \\
\bottomrule
\end{tabular}
\end{table}

\subsection{Weight precision and sampling}

To test whether the small gain from expert reuse at low precision in Sec.~\ref{sec:ceiling_factors} persists with real drafters, we quantize the target and its MTP head together and separately test a 16-bit EAGLE-3 head on the same targets.
At $n=4$ with all experts on the GPU, the additional-experts factor increases from $0.91$ at 16 bits to $0.99$--$1.00$ at the lower precisions (Table~\ref{tab:realized-extra}).
From 4 to 2 bits, MTP acceptance length falls from $3.00$ to $2.61$ and EAGLE-3 acceptance length from $2.54$ to $2.49$.
The comparison shows how $\tau$ can change even when perfect expert reuse offers little further gain.

\begin{table*}[tbp]
\centering
\caption{Realized decoding speedup on text at $n=4$ with all experts on the GPU. The MTP head uses the target's weight format. EAGLE-3 uses a 16-bit head for all targets. The additional-experts factor is $C(n)/C_k$. Each MTP value of $S$ is a three-run mean. At each precision, the three runs differed by at most $0.015$.}
\label{tab:realized-extra}
\sisetup{table-format=1.2}
\begin{tabular*}{\textwidth}{@{\extracolsep{\fill}} l l S S S S S S S S S @{}}
\toprule
& & \multicolumn{2}{c}{Target} & \multicolumn{4}{c}{MTP head, quantized} & \multicolumn{3}{c}{EAGLE-3 head, $16$-bit} \\
\cmidrule(lr){3-4} \cmidrule(lr){5-8} \cmidrule(lr){9-11}
{Precision} & {Type} & {$C_k$} & {$C(n)/C_k$} & {$\tau$} & {$d$} & {$\kappa$} & {$S$} & {$\tau$} & {$\kappa$} & {$S$} \\
\midrule
16-bit & BF16     & 2.77 & 0.91 & 3.06 & 0.47 & 2.25 & 1.36 & 2.58 & 1.98 & 1.31 \\
8-bit  & Q8\_0    & 2.88 & 0.99 & 3.08 & 0.48 & 2.08 & 1.48 & 2.57 & 1.81 & 1.42 \\
4-bit  & Q4\_K\_M & 2.72 & 1.00 & 3.00 & 0.42 & 2.11 & 1.42 & 2.54 & 1.94 & 1.31 \\
2-bit  & Q2\_K    & 2.73 & 1.00 & 2.61 & 0.41 & 2.09 & 1.25 & 2.49 & 1.93 & 1.29 \\
\bottomrule
\end{tabular*}
\end{table*}

To distinguish a change in the target's accuracy from one introduced during SD, we compare ordinary decoding with MTP at each weight precision on the same 80 GSM8K problems.
With 2-bit weights, both runs answer $86.3\%$ correctly, compared with $96.3\%$ at 16 bits.
At 4 bits the runs differ by one correct answer (Table~\ref{tab:quality}).
Equal scores on this sample can coexist with different output tokens, so we report exact sequence and final-answer agreement separately.

\begin{table}[tbp]
\centering
\caption{Greedy decoding on 80 GSM8K problems with ordinary decoding and MTP at $n=4$, up to 1024 output tokens. Baseline and MTP give the fraction of problems answered correctly with ordinary decoding and MTP, respectively. The two agreement columns count problems for which the runs produced identical output sequences or identical final answers, respectively.}
\label{tab:quality}
\setlength{\tabcolsep}{4pt}
\begin{tabular}{@{}l c c c c c@{}}
\toprule
{Format} & {Baseline} & {MTP} & {Sequence} & {Answer} & {$S$} \\
\midrule
BF16     & 0.963 & 0.963 & 53/80 & 80/80 & 1.57 \\
Q8\_0    & 0.950 & 0.950 & 34/80 & 79/80 & 1.72 \\
Q4\_K\_M & 0.950 & 0.938 & 44/80 & 79/80 & 1.67 \\
Q2\_K    & 0.863 & 0.863 & 22/80 & 73/80 & 1.45 \\
\bottomrule
\end{tabular}
\end{table}

To test whether the attribution in Table~\ref{tab:realized-factors} depends on greedy decoding, we repeat the MTP measurements at sampling temperatures $0.7$ and $1.0$.
In \texttt{llama.cpp} the sampler retains up to 40 candidates, applies a cumulative probability threshold of $0.95$, and a minimum probability relative to the most likely token of $0.05$.
The acceptance factor $\tau/n$ on text falls from $0.764$ to $0.725$ between greedy decoding and temperature $1.0$.
Accessing additional experts still accounts for a larger share of the gap with all experts offloaded than with all experts on the GPU (Table~\ref{tab:temp}).
This check covers the specified sampler.

\begin{table}[tbp]
\centering
\caption{MTP on Qwen3.6-35B-A3B at $n=4$ and $B=1$. Columns give realized decoding speedup $S$ and acceptance factor $\tau/n$ at each sampling temperature (zero denotes greedy decoding). Share is the percentage of $\log(C_k/S)$ attributable to additional experts. A range gives the smallest and largest shares across the three temperatures at the displayed precision.}
\label{tab:temp}
\footnotesize
\setlength{\tabcolsep}{4pt}
\resizebox{\linewidth}{!}{\begin{tabular}{@{}l c c c c c c c@{}}
\toprule
& \multicolumn{3}{c}{$S$ at temperature} & \multicolumn{3}{c}{$\tau/n$ at temperature} & \\
\cmidrule(lr){2-4} \cmidrule(lr){5-7}
{Setting} & {0} & {0.7} & {1.0} & {0} & {0.7} & {1.0} & {Share} \\
\midrule
Text, $R{=}100\%$  & 1.368 & 1.307 & 1.295 & 0.764 & 0.731 & 0.725 & 13\% \\
Image, $R{=}100\%$ & 1.292 & 1.251 & 1.243 & 0.723 & 0.694 & 0.697 & 10--11\% \\
Text, $R{=}0\%$    & 1.240 & 1.190 & 1.181 & 0.764 & 0.731 & 0.725 & 70--73\% \\
Image, $R{=}0\%$   & 1.196 & 1.148 & 1.157 & 0.723 & 0.694 & 0.697 & 66--69\% \\
\bottomrule
\end{tabular}}
\end{table}

\subsection{Image inputs, acceptance length, and end-to-end speedup}

To distinguish the effect of an image from the effect of the output text in Sec.~\ref{sec:real_e2e}, we first compare tasks at fixed $n=4$ and then fix the answer itself.
Across the twelve tasks, the additional-experts factor ranges from $0.905$ to $0.922$, while MTP acceptance length ranges from $2.598$ to $3.470$ output tokens per round (Table~\ref{tab:tasks}).
For the fixed-answer test, we give the drafter the same reference prefix at each position and vary the image input.
With the original image, acceptance lengths measured on fixed reference answers and during SD generation differ by at most $0.02$ output tokens per round.
Including the image raises acceptance length by $3$--$6\%$.
With the images removed, acceptance length remains $11$--$24\%$ lower on MMSpec answers than on Spec-Bench answers (Table~\ref{tab:m0}).

\begin{table}[tbp]
\centering
\caption{Acceptance length and the additional-experts factor $C(n)/C_k$ by task, with MTP at $n=4$, all experts on the GPU, and ten prompts per task.}
\label{tab:tasks}
\footnotesize
\setlength{\tabcolsep}{4pt}
\sisetup{table-format=1.3}
\resizebox{\linewidth}{!}{\begin{tabular}{@{}l S S l S S@{}}
\toprule
{Text task} & {$\tau$} & {$C(n)/C_k$} & {Image task} & {$\tau$} & {$C(n)/C_k$} \\
\midrule
Dialogue       & 2.923 & 0.916 & Captioning        & 2.819 & 0.922 \\
Translation    & 3.122 & 0.913 & General VQA       & 2.705 & 0.911 \\
Summarization  & 2.779 & 0.913 & Text VQA          & 2.598 & 0.917 \\
QA             & 2.876 & 0.921 & Chart             & 3.218 & 0.907 \\
Math           & 3.470 & 0.905 & Complex reasoning & 2.942 & 0.912 \\
RAG            & 3.352 & 0.912 & Multi-turn        & 2.916 & 0.914 \\
\bottomrule
\end{tabular}}
\end{table}
\begin{table}[tbp]
\centering
\caption{Acceptance length $\tau$ on fixed reference answers. Each ratio divides $\tau$ in the first condition by $\tau$ in the second. In the first three comparisons, each prompt has the same reference answer in both conditions. Square brackets below each ratio give its 95\% bootstrap confidence interval from 2,000 resamples of paired prompts. The final comparison uses different prompt sets and reports only the ratios.}
\label{tab:m0}
\footnotesize
\setlength{\tabcolsep}{3pt}
\resizebox{\linewidth}{!}{\begin{tabular}{@{}l c c c@{}}
\toprule
{Comparison} & {MTP, $n{=}4$} & {MTP, $n{=}8$} & {DFlash, $n{=}8$} \\
\midrule
Image vs.\ image removed     & 1.056 & 1.060 & 1.033 \\
\quad (MMSpec answers)       & {\scriptsize[1.039, 1.074]} & {\scriptsize[1.032, 1.089]} & {\scriptsize[1.012, 1.055]} \\
Image vs.\ its caption       & 0.950 & 0.878 & 0.783 \\
\quad (MMSpec answers)       & {\scriptsize[0.914, 0.984]} & {\scriptsize[0.814, 0.940]} & {\scriptsize[0.708, 0.859]} \\
Unrelated image vs.\ none    & 0.977 & 0.956 & 0.955 \\
\quad (Spec-Bench answers)   & {\scriptsize[0.965, 0.990]} & {\scriptsize[0.937, 0.974]} & {\scriptsize[0.934, 0.976]} \\
MMSpec vs.\ Spec-Bench answers, & 0.889 & 0.820 & 0.758 \\
\quad no image in either     & & & \\
\bottomrule
\end{tabular}}
\end{table}

To measure how much realized decoding speedup survives image encoding and prefill, we vary the number of visual tokens $N_v$ for the same prompts in Fig.~\ref{fig:e2e}.
We resize each image or remove it for $N_v=0$, let each sequence stop naturally, and measure both $S$ and end-to-end speedup $S_{\mathrm{e2e}}$ (Table~\ref{tab:e2e-full}).
At 16k visual tokens on the MoE, about $90\%$ of end-to-end inference time under ordinary decoding elapses before the first output token.
An MTP realized decoding speedup of $1.31$ then yields an end-to-end speedup of $1.02$.

\begin{table}[tbp]
\centering
\caption{Realized decoding speedup $S$ (left) and end-to-end speedup $S_{\mathrm{e2e}}$ (right) in each cell, on 60 resized MMSpec prompts at $B=1$ with greedy decoding and up to 1024 output tokens. $N_v=0$ removes the image. For $S_{\mathrm{e2e}}$, \texttt{llama.cpp} timings are adjusted to the ordinary decoding output length. vLLM uses the raw ratio of end-to-end inference times under ordinary decoding and SD, in that order. Dashes mark settings not measured.}
\label{tab:e2e-full}
\setlength{\tabcolsep}{2.5pt}
\begin{tabular}{@{}l c c c c@{}}
\toprule
& \multicolumn{3}{c}{MoE} & {Dense 27B} \\
\cmidrule(lr){2-4} \cmidrule(lr){5-5}
& \multicolumn{2}{c}{\texttt{llama.cpp}} & {vLLM} & {\texttt{llama.cpp}} \\
\cmidrule(lr){2-3} \cmidrule(lr){4-4} \cmidrule(lr){5-5}
{$N_v$} & {MTP, $n{=}4$} & {DFlash, $n{=}8$} & {MTP, $n{=}4$} & {MTP, $n{=}4$} \\
\midrule
$0$    & 1.30\,/\,1.30 & 1.31\,/\,1.30 & 1.77\,/\,1.58 & 1.90\,/\,1.89 \\
$256$  & 1.28\,/\,1.25 & 1.18\,/\,1.16 & 1.79\,/\,1.64 & {--} \\
$1$k   & 1.29\,/\,1.22 & 1.20\,/\,1.16 & 1.75\,/\,1.62 & 1.90\,/\,1.79 \\
$4$k   & 1.31\,/\,1.12 & 1.18\,/\,1.08 & 1.75\,/\,1.44 & {--} \\
$16$k  & 1.31\,/\,1.02 & 1.20\,/\,1.01 & 1.75\,/\,1.12 & 1.91\,/\,1.13 \\
\bottomrule
\end{tabular}
\end{table}

Equation~\eqref{eq:e2e} assumes equal output lengths. We use two measurements to check how much this assumption affects the comparison.
Raw end-to-end speedup divides total end-to-end inference time under ordinary decoding by that under SD over the same prompts.
For adjusted end-to-end speedup, we first scale the SD time to the number of output tokens generated under ordinary decoding.
Natural stopping can give different lengths even under greedy decoding.
Table~\ref{tab:e2e-fit} gives both measurements alongside the prediction from the observed $S$ and $p$, the fraction of end-to-end inference time under ordinary decoding spent before the first output token.
For the MoE at 16k visual tokens in \texttt{llama.cpp}, the raw, adjusted, and predicted values are $1.014$, $1.015$, and $1.024$, respectively.

\begin{table}[tbp]
\centering
\caption{End-to-end speedup with MTP at $n=4$ and $B=1$. Raw divides total end-to-end inference time under ordinary decoding by that under SD. Adjusted scales SD time to the ordinary decoding output length first. Pred.\ uses measured $p$ and $S$ in Eq.~\eqref{eq:e2e}. Err.\ is predicted minus adjusted speedup, computed before rounding. Draft.\ is the fraction of time before the first output token spent on drafter prefill under SD.}
\label{tab:e2e-fit}
\scriptsize
\setlength{\tabcolsep}{3pt}
\begin{tabular}{@{}l S[table-format=1.3] S[table-format=1.3] S[table-format=1.3] S[table-format=1.3] S[table-format=1.3] r r@{}}
\toprule
& & & \multicolumn{2}{c}{$S_{\mathrm{e2e}}$} & & & \\
\cmidrule(lr){4-5}
{$N_v$} & {$p$} & {$S$} & {Raw} & {Adjusted} & {Pred.} & {Err.} & {Draft.} \\
\midrule
\multicolumn{8}{@{}l}{\emph{\texttt{llama.cpp}, MoE target}} \\
\quad 0    & 0.012 & 1.304 & 1.354 & 1.298 & 1.299 & $+0.002$ & 7.3\% \\
\quad 256  & 0.066 & 1.282 & 1.229 & 1.254 & 1.259 & $+0.004$ & 4.1\% \\
\quad 1k   & 0.155 & 1.294 & 1.185 & 1.224 & 1.237 & $+0.014$ & 5.5\% \\
\quad 4k   & 0.514 & 1.307 & 1.107 & 1.120 & 1.129 & $+0.009$ & 1.4\% \\
\quad 16k  & 0.899 & 1.305 & 1.014 & 1.015 & 1.024 & $+0.009$ & 1.0\% \\
\midrule
\multicolumn{8}{@{}l}{\emph{\texttt{llama.cpp}, dense 27B target}} \\
\quad 0    & 0.005 & 1.899 & 1.920 & 1.890 & 1.890 & $-0.000$ & {$\approx$0} \\
\quad 1k   & 0.065 & 1.902 & 1.785 & 1.793 & 1.797 & $+0.004$ & 1.9\% \\
\quad 16k  & 0.737 & 1.908 & 1.134 & 1.133 & 1.143 & $+0.010$ & 1.1\% \\
\midrule
\multicolumn{8}{@{}l}{\emph{vLLM, MoE target}} \\
\quad 0    & 0.096 & 1.773 & 1.580 & 1.628 & 1.651 & $+0.023$ & 6.9\% \\
\quad 256  & 0.064 & 1.790 & 1.644 & 1.695 & 1.704 & $+0.010$ & 5.8\% \\
\quad 1k   & 0.084 & 1.750 & 1.622 & 1.648 & 1.646 & $-0.001$ & 0.2\% \\
\quad 4k   & 0.271 & 1.750 & 1.437 & 1.463 & 1.455 & $-0.008$ & {$\approx$0} \\
\quad 16k  & 0.756 & 1.753 & 1.121 & 1.118 & 1.117 & $-0.001$ & 0.1\% \\
\bottomrule
\end{tabular}
\end{table}

\begin{figure*}[tbp]
  \centering
  \includegraphics[width=0.85\textwidth]{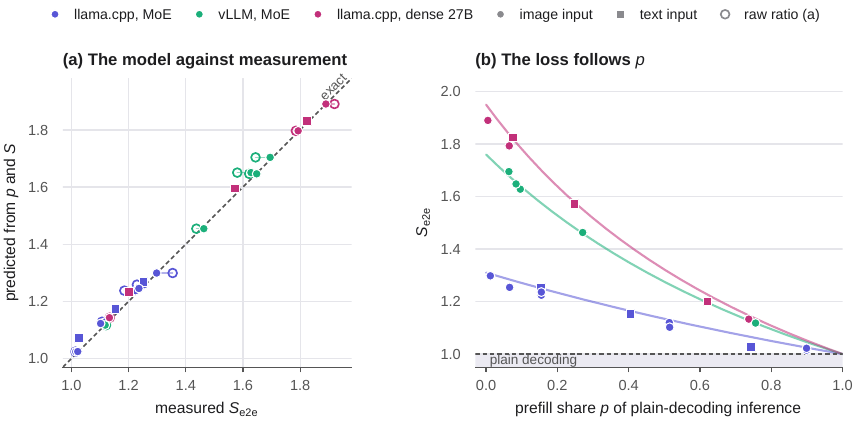}
  \caption{End-to-end speedup predicted by Eq.~\eqref{eq:e2e} and measured on the prompts in Tables~\ref{tab:e2e-fit} and~\ref{tab:e2e-text}. (a) Filled markers show adjusted end-to-end speedup and hollow markers show raw end-to-end speedup. (b) The horizontal axis is $p$, the fraction of end-to-end inference time under ordinary decoding before the first output token. The line labeled \emph{plain decoding} denotes ordinary decoding.}
  \label{fig:e2e-fit}
\end{figure*}

To test whether a long text context has the same effect as an image, we replace the image with a passage from WikiText-2 of similar token count and repeat the timings in one session (Table~\ref{tab:e2e-text}).
At 16k on the MoE, the measured $p$ is $0.899$ with the image and $0.744$ with text.
On the long text input the drafter also prefills the passage.
This cost is omitted from Eq.~\eqref{eq:e2e}, which overestimates the adjusted end-to-end speedup by $0.046$ in that setting.
Figure~\ref{fig:e2e-fit} compares both timing conventions across input sizes.

\begin{table}[tbp]
\centering
\caption{Image and text prompts of similar lengths, measured in one session in \texttt{llama.cpp} with MTP at $n=4$ and $B=1$. Input gives the number of input tokens. $S_{\mathrm{e2e}}$ is adjusted to the ordinary decoding output length. Err.\ and Draft.\ denote prediction error and drafter prefill share as defined in Table~\ref{tab:e2e-fit}. Blank entries have no reported drafter prefill share.}
\label{tab:e2e-text}
\footnotesize
\setlength{\tabcolsep}{3pt}
\resizebox{\linewidth}{!}{\begin{tabular}{@{}l l S[table-format=5.0] S[table-format=1.3] S[table-format=1.3] S[table-format=1.3] r r@{}}
\toprule
{Target} & {Context} & {Input} & {$p$} & {$S$} & {$S_{\mathrm{e2e}}$} & {Err.} & {Draft.} \\
\midrule
\multirow{6}{*}{MoE}
 & text, 1k  & 1117  & 0.155 & 1.335 & 1.252 & $+0.017$ & \\
 & image, 1k & 1076  & 0.155 & 1.304 & 1.236 & $+0.009$ & \\
 & text, 4k  & 4242  & 0.405 & 1.329 & 1.154 & $+0.018$ & 3.3\% \\
 & image, 4k & 4139  & 0.515 & 1.291 & 1.102 & $+0.020$ & 3.1\% \\
 & text, 16k & 16800 & 0.744 & 1.351 & 1.026 & $+0.046$ & 5.3\% \\
 & image, 16k& 16448 & 0.899 & 1.312 & 1.022 & $+0.003$ & 0.3\% \\
\midrule
\multirow{3}{*}{Dense 27B}
 & text, 1k  & 1117  & 0.075 & 1.962 & 1.825 & $+0.005$ & \\
 & text, 4k  & 4242  & 0.248 & 1.984 & 1.573 & $+0.022$ & \\
 & text, 16k & 16800 & 0.621 & 1.998 & 1.200 & $+0.034$ & 3.5\% \\
\bottomrule
\end{tabular}}
\end{table}

\section{Published Results and Reimplemented Methods}
\label{sec:app-methods}
\subsection{Study selection and baselines}

\begin{table*}[!t]
\centering
\scriptsize
\setlength{\tabcolsep}{2.5pt}
\caption{Settings reported by the 20 studies. Draft gives the number of draft tokens in a chain or the reported tree size. SD denotes speculative decoding and n.s.\ means unspecified. TP and EP denote tensor and expert parallelism. CPU denotes weights in host memory. Other entries describe accelerator memory, solid-state storage (SSD), or simulations as reported.}
\label{tab:extraction}
\resizebox{\textwidth}{!}{\begin{tabular}{@{} l l l l l l l l @{}}
\toprule
{Study} & {$E$ / $k$} & {Expert location} & {Hardware} & {$B$} & {Draft} & {Drafter} & {Baseline} \\
\midrule
\multicolumn{8}{@{}l}{\emph{Analyses and benchmarks}} \\
\quad \cite{huang2026moesd}   & $k$ only          & GPU     & 2--4 GPUs, \emph{n.s.} & 1--100 & chain 2--4 & 0.5B model, EAGLE & ordinary decoding, vLLM \\
\quad \cite{saxena2025utility} & 8/2 to 66/6      & GPU     & RTX 6000 Ada & 1 & chain $\le$3 & n-gram, EAGLE & ordinary decoding, vLLM \\
\quad \cite{liu2026speculative} & \emph{n.s.}     & GPU     & H100, TP 4 & 1--512 & 3 & five kinds & ordinary decoding, vLLM \\
\quad arXiv 2508.17467        & 128/8             & GPU     & 4$\times$H100 & \emph{n.s.} & 2--15 & 0.6--8B models & none \\
\midrule
\multicolumn{8}{@{}l}{\emph{Methods, all experts on the GPU}} \\
\quad \cite{mcdanel2026moe}   & 64/8, 128/8, 8/2  & GPU     & A100 & 1 & tree 63 & EAGLE-3 & ordinary decoding, EAGLE code \\
\quad \cite{pan2026making}    & 128/8, 256/8      & GPU     & A100, TP 4--8 & 1 & tree & EAGLE-3 & ordinary decoding, SGLang \\
\quad \cite{xie2026less}      & 128/4, $k$ only   & GPU     & 8$\times$H200 & 1--8 & 4 & MTP, EAGLE-3 & ordinary decoding, prototype \\
\quad arXiv 2607.14647        & \emph{n.s.}       & GPU     & 8$\times$H20 & 1--64 & 8, 16 & DFlash & ordinary decoding, vLLM \\
\quad arXiv 2602.07265        & 256/8             & GPU, EP & 8$\times$H100 & 4, 16 & 3 & EAGLE-3 & SD, vLLM \\
\midrule
\multicolumn{8}{@{}l}{\emph{Methods, experts offloaded}} \\
\quad \cite{liang2026acceptmoe} & \emph{n.s.}     & both    & RTX PRO 6000, 5090 & 1 & tree 64 & EAGLE-3 & SD, SGLang \\
\quad \cite{chen2025sp}       & 8/2, 16/2, 64/6   & CPU     & RTX 3090/4090, A100 & 1 & 1 & small model & offloading \\
\quad \cite{wang2025accelerating} & \emph{n.s.}   & CPU     & A30, 4090D & \emph{n.s.} & \emph{n.s.} & EAGLE & offloading \\
\quad arXiv 2511.14102        & 8/2, 60/4, 64/6   & CPU     & A100-40G & \emph{n.s.} & \emph{n.s.} & INT4 self-copy & offloading \\
\quad arXiv 2603.09983        & \emph{n.s.}       & CPU     & RTX 4090 & 1 & chain 8 & 4B model & SD, llama.cpp \\
\quad \cite{bang2026specmoe}  & 128/2, 8/2, 16/1  & CPU     & H100 & 1--256 & 5--10 & self & caching \\
\quad arXiv 2607.24434        & \emph{n.s.}       & CPU, flash & RTX 4090, NPU & 1 & 4 & draft expert & offloaded ordinary decoding, flash \\
\quad \cite{huang2026s2}      & 64/8 to 128/4     & SSD     & Jetson Orin & \emph{n.s.} & 8 & self & ordinary decoding, llama.cpp \\
\quad arXiv 2406.02532        & \emph{n.s.}       & CPU, model & A100, RTX GPUs & 1 & tree 128--256 & 7B model & offloaded ordinary decoding, model \\
\midrule
\multicolumn{8}{@{}l}{\emph{Hardware co-design, simulated}} \\
\quad arXiv 2604.14626        & 128/8 to 32/4     & sim.    & simulator & 1--16 & \emph{n.s.} & four kinds & without SD \\
\quad arXiv 2608.05303        & 32/8 to 128/8     & sim.    & simulator & 1 & tree 64 & EAGLE-3 & SD, prior work \\
\bottomrule
\end{tabular}}
\end{table*}

To interpret the comparisons in Sec.~\ref{sec:reconcile_disagree}, we record which baseline each study used and which settings the authors reported.
The arXiv search closed on November 11, 2026.
About 90 queries combined speculative decoding or multi-token prediction with terms for MoE inference, offloading, multimodal generation, and evaluation.
After deduplication we screened 921 entries and read 34 papers on speculation and MoE inference in full.
Twenty tested acceptance of drafted tokens on an MoE target and reported a timing-based comparison, including evaluations on simulated hardware.
Table~\ref{tab:extraction} lists these 20 studies.
Three papers obtained after the extraction closed~\cite{ranjan2026speculative,lan2026speculative,wang2026hybridspec} inform the discussion but fall outside these counts.
The search was limited to arXiv.

Following Sec.~\ref{sec:reconcile_disagree}, reported speedup is the ratio a study gives relative to its chosen baseline. We record that baseline for each study.
Grouping by baseline gives 15 categories when the engine or offloading system used for the baseline is retained, including one category with no baseline.
Four studies use ordinary decoding in vLLM and three compare with offloading systems.
Each of the remaining 13 categories contains one study.
A comparison against a drafter with its original verification rule measures the benefit of changing that rule.
A comparison against ordinary decoding in the same setting also includes the cost of using the drafter.
This distinction determines which measurements can be used in Fig.~\ref{fig:tau-kappa}(a).

\begin{table*}[!t]
\centering
\footnotesize
\setlength{\tabcolsep}{4pt}
\caption{Selected claims about batch size and MoE decoding, with the setup used for each. $n$ counts verified tokens for chain measurements. Precision is the reported expert weight format. A baseline named by engine alone is ordinary decoding in that engine. Slower and faster refer to the listed baseline. Tree denotes verification of a draft tree. The study of~\cite{ranjan2026speculative} was read after the extraction closed. A plus sign indicates that the study also evaluated other drafters or variants.}
\label{tab:prior-settings}
\begin{tabular*}{\textwidth}{@{\extracolsep{\fill}} l l l l l l l l l @{}}
\toprule
{Paper} & {Claim} & {$E$ / $k$} & {Expert location} & {Precision} & {$B$} & {$n$} & {Drafter} & {Baseline} \\
\midrule
\multicolumn{9}{@{}l}{\emph{Speedup as batch size increases}} \\
\quad \cite{huang2026moesd}        & peak at mid $B$      & \emph{n.s.}$/8$ & GPU  & \emph{n.s.} & 1--100 & 3--5  & EAGLE$+$ & vLLM \\
\quad \cite{xie2026less}           & monotone decline     & mixed           & GPU  & \emph{n.s.} & 1--8   & 5     & MTP$+$   & prototype \\
\quad \cite{ranjan2026speculative} & highest at low $B$   & 8--512          & GPU  & \emph{n.s.} & 1--128 & 4     & EAGLE-3$+$ & vLLM \\
\quad \cite{chen2025sp}         & suits $B{=}1$ (cited) & 8/2--64/6      & CPU  & \emph{n.s.} & 1      & 2     & small    & offloading \\
\quad \cite{bang2026specmoe}      & below caching at $B{\le}4$ & 128/2--16/1 & CPU & \emph{n.s.} & 1--256 & 6--11 & self & caching \\
\midrule
\multicolumn{9}{@{}l}{\emph{Speedup over the reported baseline}} \\
\quad \cite{saxena2025utility}     & often slower & mixed           & GPU  & FP8, 3/5    & 1      & $\le4$ & n-gram$+$ & vLLM \\
\quad \cite{liu2026speculative}        & always faster & \emph{n.s.}    & GPU  & \emph{n.s.} & 1--512 & 4      & MTP$+$   & vLLM \\
\quad \cite{liang2026acceptmoe}    & sign differs by prec. & \emph{n.s.}     & both & varied      & 1      & tree   & EAGLE-3  & SD, same \\
\bottomrule
\end{tabular*}
\end{table*}

To check how batch-size claims depend on the experiment, Table~\ref{tab:prior-settings} pairs selected claims with their targets, drafters, and baselines.
One study reports a peak at an intermediate batch size~\cite{huang2026moesd}, while another observes a decline over the batch sizes tested~\cite{xie2026less}.
Both use ordinary decoding as the baseline, but use different drafters and engines.
These observations describe distinct settings.

\subsection{Acceptance length and cost per round}

\begin{table}[!htbp]
\centering
\caption{The 24 published measurements in Fig.~\ref{fig:tau-kappa}(a). We use the reported acceptance length for $\tau$ and compute cost per round as $\kappa=\tau/S$. The last column records whether the study counts the token supplied by the target. A blank repeats the entry above within a study. The convention is either unspecified (n.s.) or implied by the study's tables or equations.}
\label{tab:points}
\scriptsize
\setlength{\tabcolsep}{2.5pt}
\resizebox{\linewidth}{!}{\begin{tabular}{@{}l l l c c c l@{}}
\toprule
{Study} & {Target} & {Drafter} & {$\tau$} & {$S$} & {$\kappa$} & {Target token} \\
\midrule
\cite{mcdanel2026moe} & Mixtral-8x7B & EAGLE-1 & 2.80 & 1.50 & 1.87 & n.s. \\
 & Mixtral-8x7B & EAGLE-1 + its method & 2.90 & 1.80 & 1.61 &  \\
 & OLMoE-1B-7B & EAGLE-3 & 3.00 & 1.60 & 1.88 &  \\
 & OLMoE-1B-7B & EAGLE-3 + its method & 3.00 & 1.70 & 1.76 &  \\
 & Qwen3-30B-A3B & EAGLE-3 & 3.20 & 1.90 & 1.68 &  \\
 & Qwen3-30B-A3B & EAGLE-3 + its method & 3.20 & 2.40 & 1.33 &  \\
\cite{pan2026making} & Qwen3-30B-A3B & EAGLE-3 & 3.65 & 1.22 & 2.99 & n.s. \\
 & Qwen3-30B-A3B & EAGLE-3 + its method & 3.09 & 1.40 & 2.21 &  \\
 & Ling-flash-2.0 & EAGLE-3 & 3.94 & 1.28 & 3.08 &  \\
 & Ling-flash-2.0 & EAGLE-3 + its method & 3.55 & 1.59 & 2.23 &  \\
 & Qwen3-235B-A22B & EAGLE-3 & 3.57 & 1.44 & 2.48 &  \\
 & Qwen3-235B-A22B & EAGLE-3 + its method & 3.04 & 1.80 & 1.69 &  \\
\cite{xie2026less} & Qwen3-235B-A22B & EAGLE-3 & 2.41 & 1.22 & 1.98 & implied \\
 & Qwen3-235B-A22B & EAGLE-3 + its method & 2.32 & 1.36 & 1.71 &  \\
 & GPT-OSS-120B & EAGLE-3 & 1.88 & 1.14 & 1.65 &  \\
 & GPT-OSS-120B & EAGLE-3 + its method & 1.86 & 1.31 & 1.42 &  \\
 & DeepSeek-V3.1 & MTP & 2.85 & 1.10 & 2.59 &  \\
 & DeepSeek-V3.1 & MTP + its method & 2.79 & 1.15 & 2.43 &  \\
arXiv 2607.14647 & Qwen3.5-35B-A3B & MTP & 2.72 & 1.75 & 1.55 & implied \\
 & Qwen3.5-35B-A3B & DFlash & 5.76 & 2.36 & 2.44 &  \\
 & Qwen3.5-35B-A3B & DFlash + its method & 5.53 & 2.50 & 2.21 &  \\
 & Hy3-295B-A21B & MTP & 1.83 & 1.34 & 1.37 &  \\
 & Hy3-295B-A21B & DFlash & 5.15 & 1.83 & 2.81 &  \\
 & Hy3-295B-A21B & DFlash + its method & 4.97 & 2.48 & 2.00 &  \\
\bottomrule
\end{tabular}}
\end{table}

To recover the cost per round from a published speedup, we use entries that give both acceptance length and decoding speedup relative to ordinary decoding in the same setting.
Table~\ref{tab:points} lists the 24 measurements plotted in Fig.~\ref{fig:tau-kappa}(a).
We divide the acceptance length as reported by $S$ to obtain $\kappa$ in units of that system's ordinary decoding step.
The plotted costs per round span $1.33$ to $3.08$. Cascade~\cite{saxena2025utility} also reports a rounded example on code with $\tau=3.2$ (including the target token) and $S=1.4$. It gives $\kappa\approx2.29$ and was not among the 24 plotted entries.
This normalization includes drafting, verification, and engine overhead.
A single ratio cannot determine the three costs separately.

\begin{table*}[!t]
\centering
\caption{Realized decoding speedup $S$ relative to ordinary decoding in the same column and session. Baseline output throughputs, left to right, are $109.1$, $2.26$, $111.4$, $3.90$, $110.7$, and $16.6$ output tokens per second. Each target is measured with all experts on two GPUs ($R=100\%$) and with all experts offloaded ($R=0\%$). The second column gives the setting in the original study. Bold marks the largest value per column. Dashes mark runs with EVICT disabled. The SpecMoE comparison uses unpinned experts in both runs.}
\label{tab:methods-grid}
\footnotesize
\setlength{\tabcolsep}{4pt}
\begin{tabular*}{\textwidth}{@{\extracolsep{\fill}} l l *{6}{S[table-format=1.3]} @{}}
\toprule
& & \multicolumn{2}{c}{Qwen3-30B-A3B} & \multicolumn{2}{c}{Qwen3.6-35B-A3B} & \multicolumn{2}{c}{Qwen3-VL-30B-A3B} \\
\cmidrule(lr){3-4} \cmidrule(lr){5-6} \cmidrule(lr){7-8}
{Method} & {Original study} & {$R=100\%$} & {$R=0\%$} & {$R=100\%$} & {$R=0\%$} & {$R=100\%$} & {$R=0\%$} \\
\midrule
EAGLE-3~\cite{li2026eagle}                  & on GPU     & 1.022 & 0.741 & \bfseries 1.165 & 1.090 & \bfseries 1.137 & 0.986 \\
S\textsuperscript{2}-MoE~\cite{huang2026s2} & offloaded  & 0.536 & 0.949 & 0.287 & 0.601 & 0.369 & 0.526 \\
Cascade~\cite{saxena2025utility}            & on GPU     & 0.975 & 0.892 & 0.973 & 0.927 & 0.997 & \bfseries 1.009 \\
SpecMoE~\cite{bang2026specmoe}              & offloaded  & 0.499 & 0.453 & 0.233 & 0.301 & 0.344 & 0.270 \\
MoE-Spec~\cite{mcdanel2026moe}              & on GPU     & \bfseries 1.168 & \bfseries 1.682 & 1.051 & \bfseries 1.150 & 1.089 & 0.995 \\
EVICT~\cite{pan2026making}                  & on GPU     & 1.082 & 0.905 & {--} & {--} & {--} & {--} \\
Latency hiding~\cite{wang2025accelerating}  & offloaded  & 0.762 & 0.966 & 0.371 & 0.735 & 0.513 & 0.692 \\
\bottomrule
\end{tabular*}
\end{table*}

The published acceptance lengths use different levels of detail. To compare them with $\tau$, we check whether each study counts the token supplied by the target.
For twelve measurements the authors leave this unspecified.
If their counts omit this token, matching the definition in Sec.~\ref{sec:prelim_sd} adds one to $\tau$ and $1/S$ to $\kappa$.
Under that interpretation the range across the 24 measurements becomes $1.37$ to $3.86$.
Reporting the baseline, the token-counting convention, and whether timing includes prefill makes such comparisons possible.

\begin{table*}[!t]
\centering
\caption{Published settings and implementation checks. Percentages and speedups refer to the baseline named in each comparison. Agreement in a matched check need not reproduce a headline result averaged over different settings.}
\label{tab:methods-fid}
\footnotesize
\setlength{\tabcolsep}{4pt}
\begin{tabular}{@{} p{0.155\textwidth} p{0.32\textwidth} p{0.485\textwidth} @{}}
\toprule
{Method} & {Reported by its paper} & {Measured in our implementation} \\
\midrule
EAGLE-3~\cite{li2026eagle} & $2$ to $6\times$ on $7$ to $8$B dense targets & $1.67\times$ on an $8$B dense target. Draft tokens matched the reference implementation \\
S\textsuperscript{2}-MoE~\cite{huang2026s2} & $2.87\times$ on Qwen3 and $2.74\times$ on OLMoE, one HumanEval cell each on an RTX 4090 against ordinary decoding, with its lossy reuse gating on & OLMoE at the same configuration, $219.2$ against $213.7$ output tokens per second for the authors' binary. The mean numbers of draft tokens per round were $2.86$ and $3.62$, respectively \\
Cascade~\cite{saxena2025utility} & about $+29\%$ over ordinary decoding on OLMoE and $-5\%$ at worst, on an RTX 6000 Ada with all experts on the GPU & $0.898$ over seven OLMoE tasks, and $0.87$ to $0.97$ on the two Qwen targets of Table~\ref{tab:methods-build} \\
SpecMoE~\cite{bang2026specmoe} & $4.30\times$ on NLLB at $B{=}256$ against MoE-OnDemand. Throughput falls below expert caching at $B{=}1$ in its own tables & keeping 64 experts in GPU memory gives $5\times$ on its own and speculation adds a further $1.2\times$ \\
MoE-Spec~\cite{mcdanel2026moe} & $+16\%$ on Qwen3-30B-A3B as a mean over two temperatures and $+26\%$ at temperature zero, over EAGLE-3 on a $63$-node tree, A100, all experts on the GPU. On Mixtral-8x7B the mean gain was $+27\%$ over EAGLE-1 & $+14.3\%$ on Qwen3-30B-A3B with all experts on the GPU using the tree in Table~\ref{tab:methods-tree}, $+19.1\%$ on Mixtral-8x7B, $+5.5\%$ in a separate run with the published configuration \\
EVICT~\cite{pan2026making} & $1.21\times$ over an untruncated EAGLE-3 tree as a mean over three targets and two temperatures. The ratio was $1.15\times$ on Qwen3-30B-A3B at temperature zero, A100, all experts on the GPU, $32$-node tree & $1.059$ on Qwen3-30B-A3B with all experts on the GPU, with the mean expert union size of the tree down $11\%$. With all experts offloaded, a setting outside the published comparison, the ratio was $1.221$ \\
Latency hiding~\cite{wang2025accelerating} & $1.45$ to $1.53\times$ on Mixtral with a two-stage pipeline & $1.25$ to $1.28\times$. The two-stage variant preserves the measured output and gives $0.831\times$ in its separate check \\
\bottomrule
\end{tabular}
\end{table*}

\subsection{Seven methods against ordinary decoding}
\label{sec:app-methods-grid}

To test whether methods retain their ranking under a common baseline, we evaluate seven reimplemented methods on three MoE targets at $B=1$ (Table~\ref{tab:methods-grid}).
Each column uses ordinary decoding of the same target on the same machine and in the same session. Following Sec.~\ref{sec:reconcile_insights}, a \emph{lossless} method preserves the target's output distribution by design. A \emph{lossy} method can change that distribution during verification.
The tests cover a learned drafter (EAGLE-3), adaptive block length (Cascade), draft selection (S\textsuperscript{2}-MoE), truncation before verification (EVICT), a cap on the number of distinct experts used per layer during verification (the expert budget in MoE-Spec), and two methods for offloaded inference (SpecMoE and a method that overlaps data movement with computation, labeled latency hiding).
The test uses a separate \texttt{llama.cpp} build, 70 prompts for the text targets and 60 for the vision-language target, with 64 output tokens.
All weights fit on two GPUs in one setting.
In the other setting, one GPU computes on expert weights loaded from host memory.
On Qwen3.6-35B-A3B, the highest measured $S$ is $1.165$ for EAGLE-3 with all experts on two GPUs and $1.150$ for MoE-Spec with all experts offloaded.
These are rankings for the evaluated configurations.

\begin{table}[!htbp]
\centering
\caption{Changes to the EAGLE-3 tree at $B=1$. Mean expert union size $|\mathcal{U}|$ per layer was measured in separate eight-prompt runs. The last two columns divide each method's output throughput by that of the unmodified EAGLE-3 tree at the same $R$. Dashes indicate unavailable EVICT comparisons.}
\label{tab:methods-tree}
\footnotesize
\setlength{\tabcolsep}{3pt}
\resizebox{\linewidth}{!}{\begin{tabular}{@{}l l S[table-format=2.2] S[table-format=2.2] S[table-format=2.2] S[table-format=1.3] S[table-format=1.3]@{}}
\toprule
& & \multicolumn{3}{c}{$|\mathcal{U}|$} & \multicolumn{2}{c}{Ratio to EAGLE-3} \\
\cmidrule(lr){3-5} \cmidrule(lr){6-7}
{Target} & {$R$} & {EAGLE-3} & {MoE-Spec} & {EVICT} & {MoE-Spec} & {EVICT} \\
\midrule
\multirow{2}{*}{Qwen3-30B-A3B}
 & $100\%$   & 24.78 & 15.21 & 22.07 & 1.143 & 1.059 \\
 & $0\%$     & 36.26 & 15.78 & 24.29 & 2.270 & 1.221 \\
\midrule
\multirow{2}{*}{Qwen3.6-35B-A3B}
 & $100\%$   & 12.79 & 11.84 & {--} & 0.902 & {--} \\
 & $0\%$     & 12.79 & 11.84 & {--} & 1.055 & {--} \\
\midrule
\multirow{2}{*}{Qwen3-VL-30B-A3B}
 & $100\%$   & 12.75 & 11.75 & {--} & 0.958 & {--} \\
 & $0\%$     & 12.74 & 11.64 & {--} & 1.009 & {--} \\
\bottomrule
\end{tabular}}
\end{table}

To determine which comparisons the reimplementations support, we record their agreement with the published systems (Table~\ref{tab:methods-fid}).
Some published results average over tasks, targets, or temperatures.
Others use a different batch size or baseline.
The EAGLE-3 implementation produced the same draft tokens as the reference implementation in the check reported here.
For S\textsuperscript{2}-MoE the comparison with the authors' binary gave $219.2$ versus $213.7$ output tokens per second on the same prompts.
Agreement on draft tokens or throughput in a particular check does not establish agreement in other settings.

To distinguish two ways to make verification cheaper, we apply them to the same EAGLE-3 draft tree.
MoE-Spec limits the number of distinct experts per layer to its expert budget.
EVICT shortens the proposed draft before verification.
On Qwen3-30B-A3B with all experts on the GPU, the budget reduces the mean expert union size from $24.78$ to $15.21$ and yields $1.143$ times the throughput of EAGLE-3 alone.
With all experts offloaded, the throughput ratio rises to $2.270$ (Table~\ref{tab:methods-tree}).
Thus the $2.270$ ratio measures the benefit over the unmodified offloaded EAGLE-3 tree.
Its speedup over ordinary decoding is $1.682$ in Table~\ref{tab:methods-grid}.

\begin{table}[!htbp]
\centering
\caption{Expert placement on Qwen3.6-35B-A3B with MTP at $n=4$ on text. $|\mathcal{U}|$ is the mean expert union size per offloaded layer per verification pass. Each $S$ is a three-run mean. For individually listed placements, the largest difference between runs was $0.007$. In the random row, each range gives the minimum and maximum for that metric across three randomly chosen layer sets at the indicated $R$. $C(n)/C_k$ comes from the first run's replay. Rows selecting the same layers share a timing.}
\label{tab:placement}
\footnotesize
\setlength{\tabcolsep}{4pt}
\resizebox{\linewidth}{!}{\begin{tabular}{@{}l c c c c c c@{}}
\toprule
& \multicolumn{3}{c}{$R{=}90\%$} & \multicolumn{3}{c}{$R{=}60\%$} \\
\cmidrule(lr){2-4} \cmidrule(lr){5-7}
{Placement} & {$|\mathcal{U}|$} & {$S$} & {$C(n)/C_k$} & {$|\mathcal{U}|$} & {$S$} & {$C(n)/C_k$} \\
\midrule
\multicolumn{7}{@{}l}{\emph{Smallest union first, by source of the layer profile}} \\
\quad held-out prompts  & 18.4 & 1.378 & 0.692 & 19.0 & 1.358 & 0.537 \\
\quad evaluated prompts & 18.4 & 1.377 & 0.692 & \multicolumn{3}{c}{\emph{same layers}} \\
\quad image prompts     & \multicolumn{3}{c}{\emph{as held-out}} & \multicolumn{3}{c}{\emph{same layers}} \\
\midrule
\multicolumn{7}{@{}l}{\emph{Alternatives}} \\
\quad random, 3 seeds   & 20.7--23.0 & 1.260--1.314 & 0.621--0.654 & 21.1--21.6 & 1.239--1.256 & 0.485--0.495 \\
\quad last layers       & 22.0 & 1.283 & 0.635 & 20.3 & 1.294 & 0.511 \\
\quad first layers (default) & 27.2 & 1.164 & 0.566 & 22.7 & 1.197 & 0.468 \\
\quad largest union first & \multicolumn{3}{c}{\emph{same layers as above}} & 23.4 & 1.165 & 0.456 \\
\bottomrule
\end{tabular}}
\end{table}

\paragraph{Limits of the ranking.}
To gauge how precisely this comparison ranks close results, we examine runs repeated across sessions and check which method settings were applied.
Repeated runs with all experts offloaded differ by up to $11.4\%$, and the ordinary decoding measurement drifted by over $5\%$ in two comparisons.
Four EVICT entries are omitted because the recorded commands did not enable its parameters.
On an eight-prompt subset, an alternative Cascade configuration reached $1.220$ on the offloaded Qwen3.6 target.
It was not tested on the full set and could change that column's ranking.
The broad comparison therefore identifies changes in measured rankings.
The expert placement comparison below uses paired measurements on the build used for the main experiments.

\subsection{Expert placement and the choice of method}
\label{sec:app-resid}

\begin{table}[!htbp]
\centering
\caption{Additional-experts factor $C(n)/C_k$ on text with MTP at $n=4$. The prediction uses a fitted loading cost of 118 microseconds per distinct offloaded expert in the recorded passes. Error is the relative difference from the measured factor.}
\label{tab:cost-model}
\footnotesize
\setlength{\tabcolsep}{4pt}
\begin{tabular}{@{}l S[table-format=1.3] S[table-format=1.3] r@{}}
\toprule
{$R$ and placement} & {Predicted} & {Measured} & {Error} \\
\midrule
$90\%$, default          & 0.558 & 0.565 & $-1.2\%$ \\
$90\%$, smallest union first & 0.681 & 0.694 & $-1.9\%$ \\
$60\%$, default          & 0.451 & 0.467 & $-3.4\%$ \\
$60\%$, smallest union first & 0.519 & 0.537 & $-3.4\%$ \\
$0\%$                    & 0.423 & 0.440 & $-3.9\%$ \\
\bottomrule
\end{tabular}
\end{table}

\begin{table}[!htbp]
\centering
\caption{Speedup factors from Table~\ref{tab:realized-factors} on Qwen3-30B-A3B with EAGLE-3 at $n=4$ on text. Each $S$ is a three-run mean. The largest within-setting difference between runs was $0.019$. $C_k$ times the four factors gives $S$ for the replayed run. At $R=100\%$, this was a separate run with $S=1.083$. Share is the percentage of the replayed run's $\log(C_k/S)$ attributable to additional experts.}
\label{tab:realized-second}
\footnotesize
\setlength{\tabcolsep}{3pt}
\sisetup{table-format=1.3}
\resizebox{\linewidth}{!}{\begin{tabular}{@{}l c S S S S S c@{}}
\toprule
{$R$ and placement} & {$S$} & {$C_k$} & {$C(n)/C_k$} & {Acceptance} & {Drafting} & {Engine overhead} & {Share} \\
\midrule
$100\%$                  & 1.073 & 2.944 & 0.829 & 0.527 & 0.913 & 0.923 & 19\% \\
$90\%$, default          & 0.879 & 3.442 & 0.515 & 0.527 & 0.968 & 0.971 & 49\% \\
$90\%$, smallest union first & 1.085 & 3.457 & 0.644 & 0.527 & 0.960 & 0.961 & 38\% \\
$0\%$                    & 0.923 & 3.892 & 0.456 & 0.527 & 0.994 & 0.994 & 55\% \\
\bottomrule
\end{tabular}}
\end{table}

To test the placement recommendation in Sec.~\ref{sec:reconcile_insights}, we measure the mean expert union size per layer across verification passes.
We rank layers by this mean and offload the layers with the smallest mean expert union sizes first until we reach the specified $R$ (smallest union first).
At fixed $n=4$ and $B=1$ on Qwen3.6-35B-A3B, held-out prompts are disjoint from the text prompts used to time generation.
At $R=90\%$, profiles obtained on held-out text prompts and on image prompts select the same four layers.
The profile obtained on the evaluation prompts differs by one layer and gives essentially the same $S$.
The held-out profile gives $S=1.378$, compared with $1.164$ with the default placement (Table~\ref{tab:placement}).

\begin{figure}[!htbp]
  \centering
  \includegraphics[width=\linewidth]{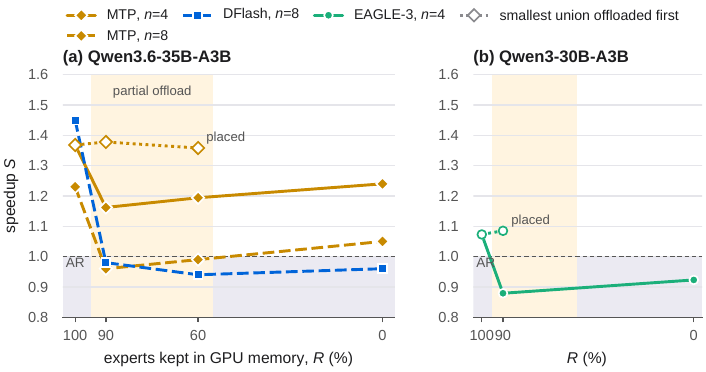}
  \caption{Realized decoding speedup on text as the fraction $R$ of routed experts on the GPU changes. Hollow markers show the placement labeled smallest union first. The horizontal line marks ordinary decoding (AR).}
  \label{fig:resid}
\end{figure}

\begin{table*}[!t]
\centering
\caption{Method comparisons on a branch of the main measurement build using the same text prompts. Drafter alone gives realized decoding speedup $S$ relative to ordinary decoding in the same setting. For fixed-length DFlash at $n=8$ with all experts offloaded, $S=0.956$ with a 95\% paired bootstrap confidence interval of $[0.886,1.037]$ over prompts. Each method column divides its output throughput by that of the fixed-length drafter in its row. Budgets 16 and 12 cap the number of distinct experts per layer. The control uses the same operation with a cap of $E-1$ that never binds here. Dashes mark results not reported.}
\label{tab:methods-build}
\setlength{\tabcolsep}{4pt}
\begin{tabular*}{\textwidth}{@{\extracolsep{\fill}} l c l S S S S S S @{}}
\toprule
{Target and drafter} & {$R$} & {Drafter alone ($S$)} & {EVICT} & {Cascade} & {S\textsuperscript{2}-MoE} & {Budget 16} & {Budget 12} & {Control} \\
\midrule
\multirow{2}{*}{Qwen3.6, MTP $n{=}4$}
 & $100\%$ & 1.360 & 0.959 & 0.932 & 0.946 & 0.919 & 0.934 & 0.902 \\
 & $0\%$   & 1.241 & 1.064 & {--}  & {--}  & 1.282 & 1.524 & 0.984 \\
\midrule
\multirow{2}{*}{Qwen3.6, EAGLE-3 $n{=}4$}
 & $100\%$ & 1.307 & 0.915 & 0.908 & 0.916 & 0.923 & 0.920 & 0.884 \\
 & $0\%$   & 1.059 & 1.157 & {--}  & {--}  & 1.305 & 1.550 & 0.985 \\
\midrule
\multirow{2}{*}{Qwen3.6, DFlash $n{=}8$}
 & $100\%$ & 1.446 & 0.947 & 0.873 & 0.968 & 0.945 & 0.963 & 0.916 \\
 & $0\%$   & 0.956 & 1.453 & {--}  & {--}  & 1.807 & 2.260 & 0.983 \\
\midrule
\multirow{2}{*}{Qwen3-30B, EAGLE-3 $n{=}4$}
 & $100\%$ & 1.072 & 0.954 & 0.972 & 0.976 & 0.918 & 0.949 & 0.875 \\
 & $0\%$   & 0.921 & {--}  & {--}  & {--}  & {--}  & {--}  & {--}  \\
\bottomrule
\end{tabular*}
\end{table*}

Moving layers changes which expert weights a pass loads from host memory. To quantify that change, we count distinct offloaded experts in the recorded verification passes.
Fitting one cost of $118$ microseconds per expert gives predictions within $3.9\%$ of the measured additional-experts factor in the five settings in Table~\ref{tab:cost-model}.
A 16-bit expert occupies about $6.29$\,MB on the primary target.
The fitted cost corresponds to about $53$\,GB/s, close to the measured bandwidth from pinned host memory.
This check applies to the tested link and implementation.

To test whether placement also helps a different target and drafter, we repeat the comparison with EAGLE-3 on Qwen3-30B-A3B. At $R=90\%$, the default placement gives $S=0.879$ and offloading the layers with the smallest mean expert union sizes first gives $1.085$.
With all experts offloaded, additional experts account for $55\%$ of the gap on this target, compared with $73\%$ on the primary target with MTP (Table~\ref{tab:realized-second} and Table~\ref{tab:realized-factors}).
Figure~\ref{fig:resid} shows the range of $R$ tested.
The two targets support the placement recommendation at $B=1$.
These runs leave open which layers should stay on the GPU at larger batch sizes.

\begin{table}[!htbp]
\centering
\caption{Realized decoding speedup at $R=90\%$, relative to ordinary decoding with the same placement. The first two rows change which layers are offloaded. Lossy methods change the target computation during verification.}
\label{tab:methods-partial}
\setlength{\tabcolsep}{4pt}
\resizebox{\linewidth}{!}{\begin{tabular}{@{}l S[table-format=1.3] S[table-format=1.3]@{}}
\toprule
{At $R{=}90\%$} & {Qwen3.6, MTP $n=4$} & {Qwen3-30B, EAGLE-3} \\
\midrule
Default placement            & 1.162 & 0.884 \\
Smallest union first     & \bfseries 1.377 & \bfseries 1.086 \\
\midrule
\multicolumn{3}{@{}l}{\emph{Default placement, plus one method}} \\
\quad best lossless method   & 1.183 & 1.044 \\
\quad expert budget $16$, lossy & 1.371 & 1.048 \\
\quad reuse gating, lossy    & 1.174 & 1.064 \\
\quad expert budget $12$, lossy & 1.506 & 1.214 \\
\midrule
Smallest union first $+$ budget $12$ & 1.511 & 1.221 \\
\bottomrule
\end{tabular}}
\end{table}

To compare changing the draft with changing the deployment, we also evaluate methods on a branch of the main measurement build, using chains, the default text prompts, and up to 256 output tokens.
With method changes disabled, MTP alone at $n=4$ gives $S=1.360$ with all experts on the GPU and $1.241$ with all experts offloaded.
For DFlash at $n=8$, adaptive shortening gives $0.947$ times the fixed-length drafter's throughput with all experts on the GPU and $1.453$ times its throughput with all experts offloaded (Table~\ref{tab:methods-build}).
The $5\%$ decrease and $45\%$ increase reported in Sec.~\ref{sec:real_factors} use fixed-length DFlash in each setting as the baseline.

To compare the two choices at a fixed GPU memory budget, we first change only which layers stay on the GPU, then test each method on the default placement.
We compare realized decoding speedup at the same $R$ using ordinary decoding under each placement as its baseline.
With room for $90\%$ of the experts, changing placement alone gives $1.377$ and $1.086$ on the two targets, respectively.
The best tested lossless methods under default placement reach $1.183$ and $1.044$.
Restricting verification to twelve experts can exceed the placement result, but changes the target computation (Table~\ref{tab:methods-partial}).

\begin{table}[!b]
\centering
\caption{Accuracy (\%) on 80 GSM8K problems with greedy decoding, all experts on the GPU, and up to 1024 output tokens. Drafter alone uses the listed drafter at its fixed block length. Selection and Reuse denote the draft-selection and expert-reuse variants of S$^2$-MoE. Each budget caps the number of distinct experts per layer.}
\label{tab:methods-quality}
\setlength{\tabcolsep}{3pt}
\begin{tabular*}{\linewidth}{@{\extracolsep{\fill}}lcc@{}}
\toprule
& Qwen3.6 & Qwen3-30B \\
Method & MTP $n=4$ & EAGLE-3 \\
\midrule
Ordinary decoding & 96.25 & 95.00 \\
Drafter alone     & 96.25 & 95.00 \\
\midrule
\multicolumn{3}{@{}l}{\emph{Lossless}} \\
\quad EVICT       & 96.25 & 95.00 \\
\quad Cascade     & 95.00 & 95.00 \\
\quad Selection   & 95.00 & 95.00 \\
\midrule
\multicolumn{3}{@{}l}{\emph{Lossy}} \\
\quad Budget 12   & 93.75 & 95.00 \\
\quad Budget 16   & 92.50 & 92.50 \\
\quad Budget 24   & 92.50 & 95.00 \\
\quad Reuse       & 92.50 & 93.75 \\
\bottomrule
\end{tabular*}
\end{table}

To interpret speedups from methods that change the target computation, we also measure final-answer accuracy on 80 GSM8K problems with all experts on the GPU. Table~\ref{tab:methods-quality} separates draft selection from restricting or reusing experts during verification.
On the primary target with MTP, ordinary decoding answers $96.25\%$ correctly and a budget of sixteen experts gives $92.50\%$.
One additional error changes the reported accuracy by $1.25$ percentage points.
This sample shows the size of the observed differences with all experts on the GPU.
It does not measure the accuracy of the offloaded runs.

\end{document}